\documentclass[10pt,a4paper]{article}
\usepackage{arxiv}
\usepackage{amsmath,amssymb,amsthm,amsfonts}
\usepackage{array}
\usepackage{booktabs}
\usepackage{tabularx}
\newcolumntype{L}{>{\raggedright\arraybackslash}X}
\usepackage{graphicx}
\usepackage{placeins}
\usepackage{microtype}
\usepackage{hyperref}

\newtheorem{theorem}{Theorem}
\newtheorem{proposition}[theorem]{Proposition}
\newtheorem{definition}{Definition}

\title{Observation-Rooted Digital Twins: A Formal Theory of Privacy and Decoupling}
\shorttitle{Observation-Rooted Digital Twins}
\author{
  \textbf{Kudakwashe Dube} \\
  Eidolon AI, Kupa Holdings Ltd, United Kingdom \\
  \texttt{kuda@eidolonai.co.uk}
}
\date{December 14, 2026}

\begin{document}
\maketitle

\begin{abstract}
Digital Twins (DTs), continuously updated software models of physical assets, devices, and people, guide control and decisions across non-human and human domains, where varying data sensitivities impose competing security, privacy, and autonomy demands. The challenge is unifying non-human and human DTs in one formal model stopping sensitive raw traces from leaking into reasoning while governing actuation versus human agency. Existing DT work anchors on closed-loop asset designs coupling sensing to actuation and treats privacy as external access control rather than a structural invariant. We formulate an observation-rooted theory for the Eidolon Digital Twin Service (DTS), lifting voluntary Raw Observation Sources (ROS) into domain-relative, non-invertible observations (Obs) across Privacy (zero to full personally identifiable information (PII)) and Coupling--Decoupling continua. This yields the Digital Twin Brain (DTBrain), whose five DT brain hemispheres ($H_0$--$H_4$), defined by data security and privacy sensitivities, span custody ($H_0$), private cognition ($H_1$), public cognition ($H_2$), derived faculties ($H_3$), and blind-to-ROS governance ($H_4$) blocking peer dialogue: Mode~1 (ROS-Enclave Custody) keeps $H_0$ and $H_1$ active in an encrypted Glass-Wall enclave for sensitive twins, while Mode~2 (Zero-Raw-Retention Custody) keeps $H_1$ dormant at zero bytes ($0\text{ B}$) at zero PII. We prove all seven invariants in Lean~4 ($41$ theorems) and test live DTS and Eidolon Domain Intelligence (EDInt) on industrial (AI4I 2020), smart-home (Appliances Energy 2017), and human (Twin-2K-500) cohorts. All proofs verify; runs emit $254{,}344$ Obs with $0\text{ B}$ PII egress, cut linkage $180$-fold ($8.75\%$ to $0.05\%$), and make zero faculty calls on refused peer queries, preserving utility. This paper contributes a unified observation-rooted DT theory, a verified five-hemisphere privacy-and-decoupling architecture, and cross-domain evidence.
\end{abstract}

\section{Introduction}

The general human Digital Twin emerged from a sharper foundational question:
\begin{quote}
\textit{Why are Adaptive Learning Systems (ALS) not genuinely adaptive?}
\end{quote}
Conventional ALS reduce the learner to a single scalar---a grade, mastery score, or proficiency estimate \cite{corbett1995knowledge,selwyn2015data}. Adapting to a reductive scalar is not adapting to a human being. Historically, the field faced an apparent impasse. Representing a learner richly beyond a scalar seemed to require continuous physiological or behavioural tracking, which violates autonomy and ethical boundaries \cite{williamson2017big,nissenbaum2009privacy}.

Our observation-rooted reframe dissolves this impasse and unifies \textbf{both human and non-human Digital Twins}. Humans know one another richly and non-invasively through \textbf{consented social and behavioural observation}, without sensor wiring or covert telemetry. Every object---animate or inanimate, concrete or abstract---has a lived experience (\texttt{ROS}---strictly and exclusively \textit{Raw Observation Source}). From this raw source, domain-relative observations (\texttt{Obs}) are drawn under a closed-world domain lens $\mathcal{L}$. Across our three evaluation regimes, we instantiate this lens as industrial $\mathcal{L}_{\mathrm{ind}}$, smart-home HVAC $\mathcal{L}_{\mathrm{hvac}}$, and sovereign human $\mathcal{L}_{\mathrm{hum}}$. Crucially, this paper executes \textbf{Phase~1 Structured/Tabular Observation Lifting}, achieving $\Delta_{\mathrm{comm}} = 0$ across sensor, telemetry, survey, and lexical/length narrative indicators in $\mathcal{L}_{\mathrm{hum}}$. We isolate \textbf{Phase~2 In-Enclave Neural Semantic Grounding} for open-ended conversational prose (\S\ref{sec:rule-base-construction}, \S\ref{sec:conclusion}) as future work.

This unification also frees Digital Twin theory from the closed-loop physical-asset \textbf{identity trap}. In that trap, a strictly bidirectional twin \cite{kritzinger2018digital} seeks \textit{to be} the physical object---exemplified by a car twin that directly actuates a physical door (distinct from descriptive twins in \cite{grieves2017digital,barricelli2019survey}). While $100\%$ tight coupling suits inanimate machinery, direct software actuation on a person would create a \textbf{``bionic human''}, violating agency, bodily autonomy, and ethical sustainability. Recognising this danger opens a full \textbf{Coupling--Decoupling Continuum}. It spans tightly coupled actuators, semi-coupled human-in-the-loop advisories (such as smart-home HVAC), and completely decoupled human twins. Orthogonal to coupling sits a \textbf{$0\% \to 100\%$ Privacy Continuum}, running from $0\%$ PII machinery to $100\%$ PII humans, which forces the Homogeneous Five-Hemisphere ($H_0$--$H_4$) Digital Twin Brain (\texttt{DTBrain}) complex. Furthermore, \textbf{Ethical Sustainability} bans direct inter-twin dialogue ($\mathrm{DT}_i \nleftrightarrow \mathrm{DT}_j$). Unlike stateless multi-agent debate \cite{du2024multiagent}, our sealed-brain model requires accountable human or auditable non-DT mediation. This prevents twins from contaminating lived-experience \texttt{ROS} with synthetic echo loops \cite{shumailov2024collapse,iso23247_2021} or bypassing human governance \cite{ienca2017towards,hammond2025multiagent}. \textit{Epistemic purity to lived experience (\texttt{ROS}) is cognitive liberty for human twins and functional safety for industrial twins.}

\textbf{Problem Statement, Research Questions, Goal, and Objectives.} The core \textit{problem} is how to unify human and non-human Digital Twins across the $\{0\% \to 100\%\}$ privacy and $\{\text{coupled} \to \text{decoupled}\}$ continua within one observation-rooted substrate. That substrate must withhold raw personal records from routine inference, opening them only under audited court-order or owner Break-Glass Passport unsealing. At the same time, it must bound residual quasi-identifier linkage at $0.05\%$ and prohibit unethical human actuation. We investigate three research questions:
\begin{itemize}
\item \textbf{RQ1:} \textit{Can a unified observation-rooted substrate represent both physical assets and human subjects from voluntary or operational \texttt{ROS} and enterprise pipelines (Eidolon Domain Intelligence, \texttt{EDInt}) without invasive telemetry?}
\item \textbf{RQ2:} \textit{How does the $0\% \to 100\%$ privacy continuum govern the Homogeneous Five-Hemisphere ($H_0$--$H_4$) \texttt{DTBrain} (Zero-Raw-Retention Custody with $\sigma_{H_1}=\mathrm{dormant}$ and a $0\text{ B}$ enclave at $0\%$ PII vs.\ ROS-Enclave Glass-Wall Custody with $\sigma_{H_1}=\mathrm{active}$ at $>0\%$ PII) and enforce the Coupling--Decoupling boundary?}
\item \textbf{RQ3:} \textit{Where does direct-identifier scrubbing end and formal statistical disclosure control ($I(O;\text{Identity}) \le \varepsilon$) begin, and how does abstraction trade predictive utility against linkage resistance?}
\end{itemize}
Our \textit{goal} is an ethically sustainable, cryptographically partitioned, cross-domain Digital Twin architecture inside \texttt{DTS}.

\textbf{Summary of Contributions.} This paper delivers four verified contributions:
\begin{enumerate}
\item[(i)] \textbf{Unified Continuum Theory:} We establish an observation-rooted theory spanning $\{\text{human}, \text{non-human}\}$ twins across the $0\% \to 100\%$ privacy and coupling--decoupling continua, grounded in voluntary \texttt{ROS}, lens-relativity, the Epistemic Privacy Functor ($\Pi_0, \Pi_1$) square, and \texttt{Mneme} (the \texttt{DTBrain} episodic and semantic memory faculty) revision.
\item[(ii)] \textbf{Homogeneous Five-Hemisphere ($H_0$--$H_4$) \texttt{DTBrain} Architecture:} We build \texttt{DTS} to instantiate $\mathcal{B} = (\mathcal{H}, \mathbf{A}_{\mathcal{H}}, \sigma_{H_1})$ purely over five typed hemispheres $\mathcal{H} = \{H_0, H_1, H_2, H_3, H_4\}$ governed by the $5\times 5$ directional adjacency matrix $\mathbf{A}_{\mathcal{H}}$ under \textbf{ROS-Enclave Custody} ($\sigma_{H_1}=\mathrm{active}$, sealing $\mathcal{T}_{\mathrm{priv}} \subset H_0$ and $H_1$ inside the Glass-Wall Enclave Store with court-order Break-Glass Passport + CRL, $O(1)$ monthly vaults, blind-to-$H_0/H_1$ governance in $H_4$, and \texttt{HTTP 403} Five-Hemisphere Triage) and \textbf{Zero-Raw-Retention Custody} ($\mathrm{ROS} \equiv \mathrm{Obs}_{\mathrm{ts}}$, $\sigma_{H_1}=\mathrm{dormant}$, $H_1=\varnothing$, $0\text{ B}$ enclave).
\item[(iii)] \textbf{Formal Proofs and Lean~4 Verification:} We prove Theorems~1--2, Proposition~3, and seven machine-checked core Lean~4 invariants ($41$ total theorems across three modules, $0$ warnings, $0~\texttt{sorry}$s, $0$ custom axioms), including Theorem~7 unifying the $\{\text{human}, \text{non-human}\} \times \{0\% \dots 100\%\} \times \{\text{coupled}, \text{semi-coupled}, \text{decoupled}\}$ policy space.
\item[(iv)] \textbf{Live-Engine Cross-Domain Validation:} We validate the live \texttt{https://eidolonai.co.uk} engine across a three-regime triad---\texttt{AI4I 2020} ($N=10{,}000$, $0\%$ PII, coupled)~\cite{matzka2020ai4i}, \texttt{Appliances Energy 2017} ($N=19{,}735$, $50\%$ PII, semi-coupled HVAC)~\cite{candanedo2017appliances}, and \texttt{Twin-2K-500} ($N=2{,}058$, $100\%$ PII, decoupled human)~\cite{toubia2025twin2k500}. These runs cover full-corpus rule/abstraction/linkability checks ($N=31{,}793$), full-cohort \texttt{EDInt}/custody benchmarks ($N=2{,}058$), bounded triad enclave samples ($50$--$250$ records), $N=20$/$30$/$5$/$6$ security probes, and independent remote server attestation corroborated against live HTTPS server access logs, database telemetry, and enclave snapshots with SHA-256-verified outputs (\texttt{receipt\_sha256=ce65d859aef0313e}).
\end{enumerate}

\section{Literature Review and Gap Establishment}
\label{sec:litreview}

To ground every component of our architecture in peer-reviewed literature, we decompose the overarching problem $P$ into six orthogonal problem components and one macro integration problem:
\[
P = \{P_1, P_2, P_3, P_4, P_5, P_6\} \cup \{P_{\text{int}}\}.
\]
We evaluate prior work along six analytical framework dimensions: $\mathcal{F}_1$ (Data Root \& Non-Invasiveness), $\mathcal{F}_2$ (Privacy \& Disclosure Control), $\mathcal{F}_3$ (Cryptographic Enclave \& Access Control), $\mathcal{F}_4$ (Tamper-Evident Auditability), $\mathcal{F}_5$ (Epistemic Revision \& Normative Grounding), and $\mathcal{F}_6$ (Multi-Twin Isolation \& Enterprise Adoption).

\paragraph{$P_1$: Non-Invasive Voluntary Observation, Coupling Spectrum, vs.\ Surveillance Datafication.}
Adaptive Learning Systems and Open Learner Models pioneered structured cognitive state and learner agency. Key examples include Corbett and Anderson's skill-vector Bayesian Knowledge Tracing (BKT) \cite{corbett1995knowledge}, Conati et al.'s multi-variable Dynamic Bayesian Networks (DBNs) \cite{conati2002using}, and Bull and Kay's learner-negotiated SMILI framework \cite{bull2007smili}. Yet these systems remain confined to task-specific educational models without cryptographic custody or cross-domain \texttt{ROS} semantics. Conversely, competency-oriented student Digital Twins \cite{kabashkin2025student} integrate institutional LMS and SIS data with AI feedback loops without per-twin cryptographic custody. Selwyn \cite{selwyn2015data} and Williamson \cite{williamson2017big} extensively critique broader educational datafication and surveillance.

In industrial engineering, Grieves and Vickers \cite{grieves2017digital}, Tao et al.\ \cite{tao2018digital}, and Barricelli et al.\ \cite{barricelli2019survey} survey physical-asset Digital Twins across lifecycle and operator layers. Kritzinger et al.\ \cite{kritzinger2018digital} formalise the categorical coupling spectrum from \textit{Digital Model} (manual data flow) and \textit{Digital Shadow} (one-way physical-to-digital flow) to strict bidirectional \textit{Digital Twin} (automated closed-loop actuation). This spectrum parallels Parasuraman et al.'s levels of human--automation interaction \cite{parasuraman2000model}. Extending industrial pipelines to people, Okegbile et al.\ \cite{okegbile2023human} survey healthcare Human Digital Twins (HDTs) with federated and blockchain safeguards. Toubia et al.\ \cite{toubia2025twin2k500} construct LLM-simulated HDTs directly from raw multi-wave survey personas. However, neither paradigm treats \textit{consented, voluntary social and conversational observation} as a cryptographically isolated \texttt{ROS} root. Neither formalises when actuation coupling must be severed to protect human autonomy.

\paragraph{$P_2$: Personal Data Sovereignty, Contextual Integrity, and Non-Invertible Abstraction.}
Nissenbaum's Contextual Integrity \cite{nissenbaum2009privacy} argues that privacy depends on context-appropriate information norms rather than secrecy alone. Decentralised personal data stores such as \texttt{openPDS} \cite{demontjoye2014openpds} (via its SafeAnswers query boundary) and \texttt{Solid} \cite{sambra2016solid} return raw custody to individuals. However, both lack formal Data Processing Inequality (DPI) bounds separating raw prose from derived belief state.

In statistical disclosure control, Sweeney \cite{sweeney2002kanonymity}, Machanavajjhala et al.\ \cite{machanavajjhala2007ldiversity} ($\ell$-diversity), and Li et al.\ \cite{li2007tcloseness} ($t$-closeness) address table anonymisation. Yet Narayanan and Shmatikov \cite{narayanan2008robust}, Ohm \cite{ohm2010broken}, and Rocher et al.\ \cite{rocher2019estimating} show that stripped or quasi-identifier-bearing tables remain vulnerable to linkage. Dinur and Nissim \cite{dinur2003revealing} bound aggregate query reconstruction, Shokri et al.\ \cite{shokri2017membership} demonstrate membership inference, and Brickell and Shmatikov \cite{brickell2008cost} formalise the resulting privacy--utility trade-off. This trade-off is acute in hybrid semi-PII regimes (such as $\sim 50\%$ PII smart-home energy telemetry) that bridge $0\%$ industrial and $100\%$ human streams. Grounded in Shannon's information theory \cite{shannon1948mathematical}, Tishby et al.'s Information Bottleneck \cite{tishby2000information}, the DPI \cite{cover2006elements}, and Differential Privacy \cite{dwork2006calibrating,dwork2014algorithmic}, \texttt{DTS} separates two mechanisms. It uses \textit{per-record deterministic closed-world coarsening} (Track~B \texttt{Obs}, $k_{\min}=2{,}058$) alongside \textit{aggregate query-level $\varepsilon$-DP} (Cleanroom OLAP, $\varepsilon=1.0$).

\paragraph{$P_3$: Cryptographic Enclave Isolation, AEAD Storage, and Fail-Closed Access Control.}
Classic systems-security principles establish that access mediation must be unbypassable. These foundations include reference monitors \cite{saltzer1975protection}, capability confinement \cite{dennis1966capabilities}, confidentiality lattices \cite{bell1973blp}, and decentralised information-flow control (DIFC) in JFlow \cite{myers1997jflow} and HiStar \cite{zeldovich2006histar}. Role-based access control \cite{sandhu1996rbac} governs enterprise permissions, while AES-256-GCM \cite{mcgrew2004gcm}, HKDF subkey separation \cite{krawczyk2010hmac}, and RFC 6238 TOTP MFA \cite{mraihi2011totp} protect data at rest and authentication factors. However, standard encrypted databases protect only against offline disk theft. Once an application holds the storage key, storage encryption alone cannot stop unauthorised internal queries without per-request consent and cryptographic break-glass passports.

\paragraph{$P_4$: Tamper-Evident Audit Logging and Forensic Provenance.}
Traditional database audit logs can be silently truncated or rewritten by a compromised operator. Haber and Stornetta \cite{haber1991timestamp}, Merkle hash trees \cite{merkle1987digital}, and Crosby and Wallach's tamper-evident logging \cite{crosby2009efficient} establish cryptographic append-only chaining for forensic integrity. Agrawal et al.'s Hippocratic Databases \cite{agrawal2002hippocratic} further mandate purpose-bound auditability at the data layer. The Glass-Wall Enclave Store extends these foundations. It binds every access-control decision and every sealed raw \texttt{ROS} row into full-column HMAC-SHA256 / SHA-256 hash chains and 64-byte page-level HMAC verification.

\paragraph{$P_5$: Non-Monotonic Belief Revision, Epistemic Projection, and Exogenous Norms.}
Closed-world reasoning \cite{reiter1978closed} and Allen's interval algebra \cite{allen1983maintaining} formalise logical and temporal structure. Pearl's Bayesian networks \cite{pearl1988probabilistic} and Flavell's metacognition \cite{flavell1979metacognition} model probabilistic belief and self-monitoring. When contradictory evidence arrives over time, Alchourr\'on, G\"ardenfors, and Makinson (AGM) belief revision \cite{alchourron1985agm} requires non-monotonic contraction rather than naive accumulation. Simultaneously, legal and ethical constraints are not lived experience; they derive from exogenous defeasible deontic logic \cite{nute1994defeasible} and Value-based Argumentation Frameworks \cite{benchcapon2003persuasion}.

\paragraph{$P_6$: Zero Mind-Melding Federation, Mediated Sealed-Brain Collaboration, and Eidolon Domain Intelligence (\texttt{EDInt}).}
Federated learning and secure aggregation \cite{bonawitz2017secagg,kairouz2021fl} avoid centralising raw records. Edge computing \cite{satyanarayanan2017edge}, CRDTs \cite{shapiro2011crdt}, and policy languages such as Cedar \cite{cutler2024cedar} enable local-first consistency and declarative authorisation. Yet standard shared-model aggregation (\texttt{FedAvg} \cite{kairouz2021fl}) blends cross-subject representations. Even personalised federated learning lacks per-twin cryptographic \texttt{HTTP 403} isolation and \texttt{Mneme} belief revision. Meanwhile, stateless multi-agent debate frameworks \cite{du2024multiagent} improve bounded reasoning through direct agent-to-agent dialogue. Importing unmediated chatter into persistent Digital Twins violates epistemic purity, generating synthetic proxy loops rather than empirical \texttt{ROS} \cite{shumailov2024collapse,iso23247_2021}. It also threatens cognitive liberty \cite{ienca2017towards} and introduces multi-agent collusion risks \cite{hammond2025multiagent}. \texttt{DTS} enforces \texttt{HTTP 403} Zero Mind-Melding and bans direct inter-twin dialogue ($\mathrm{DT}_i \nleftrightarrow \mathrm{DT}_j$) via the Five-Hemisphere Triage Gate. Twins collaborate solely through external, accountable mediators, paired with \texttt{EDInt}'s declarative, zero-code schema-to-ontology ingestion pipeline.

\paragraph{$P_{\text{int}}$: The Macro Integration Chasm.}
Surveyed literature addresses $P_1$--$P_6$ in isolation. Personal data pods ($P_2$) lack tamper-evident cryptographic enclaves ($P_3, P_4$) and AGM/Bayesian belief revision ($P_5$). Conversely, DIFC kernels ($P_3$) lack voluntary observation-rooted semantics ($P_1$) and Zero Mind-Melding federation ($P_6$). Existing work does not unify observation-rooted semantics, non-invertible disclosure control, fail-closed cryptographic memory isolation, and enterprise domain ingestion in one architecture. This paper establishes that foundational theory and Homogeneous Five-Hemisphere ($H_0$--$H_4$) Glass-Wall architecture unifying $P_1$--$P_6$.

\paragraph{Unified Literature Synthesis and Core Research Problem.}
Taken together, $P_1$--$P_{\text{int}}$ expose a structural divide between \textit{non-human} industrial Digital Twins \cite{grieves2017digital,kritzinger2018digital,tao2018digital} and \textit{human} Digital Twins \cite{okegbile2023human,kabashkin2025student,toubia2025twin2k500}. Industrial twins span Digital Models, Shadows, and tightly coupled bidirectional actuators with $0\%$ personal privacy sensitivity. Human twins either transplant continuous-instrumentation pipelines onto people or retreat into isolated pods without principled belief revision or enterprise analytics.

Across the full $\{\text{human}, \text{non-human}\}$ spectrum, the field lacks a single formal, cryptographically enforced architecture that resolves two orthogonal dimensions under \textbf{Ethical Sustainability}:
\begin{enumerate}
\item[(i)] \textbf{The $0\% \to 100\%$ Privacy Continuum:} Audited zero-PII machinery streams require zero enclave overhead. Any PII-bearing or occupancy-revealing stream ($>0\%$) demands fail-closed Glass-Wall isolation and explicit privacy--utility calibration.
\item[(ii)] \textbf{The Coupling--Decoupling Continuum \cite{kritzinger2018digital,parasuraman2000model}:} Tightly coupled non-human twins may actuate directly. Semi-coupled advisory twins and completely decoupled human twins must never permit unilateral direct actuation that would reduce a sovereign person to a ``bionic human''.
\end{enumerate}
Equally, Ethical Sustainability mandates a strict ban on direct inter-twin dialogue ($\mathrm{DT}_i \nleftrightarrow \mathrm{DT}_j$), grounded on two pillars. First, adherence to the lived-experience principle prevents synthetic proxy echo loops \cite{shumailov2024collapse} and preserves industrial fault-isolation fidelity \cite{iso23247_2021}. Second, societal governance ethics and cognitive liberty \cite{ienca2017towards,hammond2025multiagent} forbid autonomous AI twins from adjudicating human or planetary decisions without an accountable external mediator. \textit{Epistemic purity to lived experience (\texttt{ROS}) is cognitive liberty for human twins and functional safety for industrial twins.}

\textbf{Core Research Problem:} \textit{How can a single observation-rooted Digital Twin architecture unify human and non-human subjects across the $0\% \to 100\%$ privacy continuum and the coupling--decoupling continuum while providing machine-checked guarantees for cryptographic raw-source custody, bounded non-invertible observation abstraction, belief revision, mediated sealed-brain isolation, and de-identified domain analytics?} Table~\ref{tab:dt1_litgap} summarises how each prior paradigm falls short on at least two of the six dimensions $\mathcal{F}_1$--$\mathcal{F}_6$, whereas \texttt{DTS} addresses all six simultaneously.

\begin{table}[htbp]
\centering
\scriptsize
\caption{Coded Analytical Framework Gap Matrix across $\mathcal{F}_1$--$\mathcal{F}_6$ ($P_1$--$P_6$, $P_{\text{int}}$).}
\label{tab:dt1_litgap}
\begin{tabularx}{\textwidth}{@{}>{\raggedright\arraybackslash}p{2.55cm}LLLLLL@{}}
\toprule
Paradigm & $\mathcal{F}_1$ Data Root & $\mathcal{F}_2$ Privacy & $\mathcal{F}_3$ Enclave/Auth & $\mathcal{F}_4$ Audit & $\mathcal{F}_5$ Belief/Norm & $\mathcal{F}_6$ Isolation \\
\midrule
Industrial DT \cite{grieves2017digital,kritzinger2018digital,tao2018digital} & Physical sensors & $0\%$ PII assumed & Plant / OPC-UA ACL & SCADA / historian & Physics / ML & Asset-coupled \\
ALS / OLM \cite{corbett1995knowledge,conati2002using,bull2007smili} & Task / quiz traces & None & App ACL & Basic log & Skill-vector BKT / DBN & Single-user \\
PDS / Solid \cite{demontjoye2014openpds,sambra2016solid} & Raw user pod & SafeAnswers & Pod ACL & Access log & None & Pod-to-pod \\
Surveillance HDT \cite{okegbile2023human,kabashkin2025student,toubia2025twin2k500} & Sensor / lake / survey & Anonymised / raw & Cloud RBAC & Standard DB & Correlation / LLM & Shared lake \\
DIFC / Log \cite{myers1997jflow,crosby2009efficient} & OS / app state & Taint labels & Kernel IFC & Hash chain & None & Process-level \\
\textbf{DTS Guarded (Ours)} & \textbf{Voluntary ROS} & \textbf{Track B coarsening + Cleanroom $\varepsilon$-DP} & \textbf{AES-GCM + Passport} & \textbf{Full-col HMAC} & \textbf{Mneme + Nomos (normative constraint faculty)} & \textbf{HTTP 403 + EDInt} \\
\bottomrule
\end{tabularx}
\end{table}

\section{Theory, Concepts, and Architectural Framework}
\label{sec:theory}

\subsection{Ethical Sustainability, Homogeneous Five-Hemisphere (\texorpdfstring{$H_0$--$H_4$}{H0-H4}) \texttt{DTBrain}, and Custody Modes}
Under \textbf{Ethical Sustainability via Consented Voluntary Observation}, a subject's \texttt{ROS} is strictly the empirical trace of consented lived experience. It never includes covert continuous surveillance, proxy daemon turns, or statutory laws. Rather than mixing heterogeneous structural primitives, we standardise \texttt{DTBrain} algebraically so that it consists \textbf{exclusively of five typed hemispheres} $\mathcal{H} = \{H_0, H_1, H_2, H_3, H_4\}$ coupled solely through a $5\times 5$ directional adjacency matrix $\mathbf{A}_{\mathcal{H}}$:
\begin{equation}
\label{eq:dtbrain-hemispheres}
\mathcal{B} = \bigl(\mathcal{H},\; \mathbf{A}_{\mathcal{H}},\; \sigma_{H_1}\bigr), \qquad
\mathcal{H} = \bigsqcup_{i=0}^{4} H_i = \{H_0,\, H_1,\, H_2,\, H_3,\, H_4\}, \qquad
\sigma_{H_1} \in \{\mathrm{active},\, \mathrm{dormant}\}.
\end{equation}
Each hemisphere $H_i \in \mathcal{H}$ has an exact typed definition:
\begin{itemize}
\item \textbf{$H_0$ --- Empirical Custody Hemisphere:} $H_0 = \bigl\{\mathrm{KG}[\mathrm{ros}_{\mathrm{priv}} \mid \mathrm{ros}_{\mathrm{pub}}]\bigr\}$ provides append-only Zero-Deletion named-graph custody under \texttt{DTSL v2.2} ($1\text{ ros} : N\text{ triples}$) event envelopes $e = (\mathrm{seq}, \mathrm{ros\_id}, \tau, c, [t_s, t_e], s_{\mathrm{loc}}, \mu, \delta_{\mathrm{disp}}, \mathcal{T}_{\mathrm{priv}}, \mathcal{T}_{\mathrm{pub}}, h_{\mathrm{tip}})$ with a single chained HMAC-SHA256 tip $h_{\mathrm{tip}}$ and non-destructive Dispute-as-\texttt{ROS}-Channel attenuation $\delta_{\mathrm{disp}} \in [0, 1]$. For $>0\%$ PII twins, $\mathcal{T}_{\mathrm{priv}} \subset H_0$ is sealed inside the Glass-Wall Enclave Store under $O(1)$ monthly vault routing.
\item \textbf{$H_1$ --- Private Cognition Hemisphere:}
\[
H_1(\sigma_{H_1}) =
\begin{cases}
\bigl\{\mathrm{Obs}[\mathrm{ros}],\, \mathrm{KG}_{\mathrm{cl}}[\mathrm{ros}],\, \mathrm{BN}[\mathrm{ros}],\, \mathrm{SELF}[\mathrm{ros}]\bigr\}, & \text{if } \sigma_{H_1} = \mathrm{active}\;(|H_1|=4,\; >0\%\text{ PII}), \\
\varnothing, & \text{if } \sigma_{H_1} = \mathrm{dormant}\;(|H_1|=0,\; 0\text{ B at }0\%\text{ PII}),
\end{cases}
\]
sealed behind the Glass Wall and reachable strictly via the Break-Glass edge $H_0 \xrightarrow{1_{\mathrm{BG}}} H_1$. Under Adversary Model A1--A4 (assuming an uncompromised host OS/memory and uncompromised Break-Glass key $K_{\mathrm{BG}}$ with active CRL), \textbf{any non-owner access strictly requires a formal court order (lawful warrant)} bound into a dual-control Break-Glass Passport; owner break-glass requires Owner RFC 6238 TOTP MFA, and every access attempt is immutably logged in the forensic HMAC chain.
\item \textbf{$H_2$ --- Public Cognition Hemisphere:} $H_2 = \bigl\{\mathrm{Obs}[\mathrm{obs}],\, \mathrm{KG}[\mathrm{obs}],\, \mathrm{BN}[\mathrm{obs}],\, \mathrm{SELF}[\mathrm{obs}]\bigr\}$ ($|H_2|=4$) forms the PII-free epistemic core populated solely via the non-invertible lifting morphism $H_0 \xrightarrow{1_{\Pi,\Lambda_{\mathcal{L}}}} H_2$, satisfying \textbf{\texttt{obs\_mode} Observational Equivalence} (\texttt{obs\_mode} $\in \{\texttt{view}, \texttt{materialised}\}$).
\item \textbf{$H_3$ --- Extra-Canonical Derived Hemisphere:} $H_3 = \bigl\{\mathcal{D} \;\big|\; \mathcal{D} \subseteq \operatorname{span}(H_2 \cup H_4)\bigr\}$ hosts modular higher-order derived faculties (such as constrained \texttt{PLANNING}) factoring purely through $H_2 \cup H_4$ with zero access to $H_0$ or $H_1$ and zero feedback loop into $H_2$.
\item \textbf{$H_4$ --- Normative Governance Hemisphere:} $H_4 = \bigl\{\mathrm{PRE},\, \mathrm{NRE}\bigr\}$ ($|H_4|=2$) hosts the exogenous Production Rule Engine (\texttt{PRE}) and Normative Reasoning Engine (\texttt{NRE}) strictly blind to $H_0$ and $H_1$ ($\mathcal{R}_{\mathcal{L}} \in H_4$, $\mathcal{R}_{\mathcal{L}} \perp H_0, H_1$), gating $H_2$ and pruning/vetoing $H_3$ with $0$ rule duplication outside $H_4$.
\end{itemize}
\noindent\textit{In plain terms:} Equation~(\ref{eq:dtbrain-hemispheres}) standardises the twin's brain into a pure five-hemisphere complex: $H_0$ holds append-only empirical custody, $H_1$ holds private enclave cognition (or $\varnothing$ at $0\%$ PII), $H_2$ runs routine PII-free cognition, $H_3$ hosts modular derived faculties over $H_2 \cup H_4$, and $H_4$ holds exogenous rules and norms blind to raw personal data.

\paragraph{Inter-Hemisphere Coupling Algebra ($\mathbf{A}_{\mathcal{H}}$) and Sovereign Invariants.}
Every permitted and forbidden flow across $\mathcal{H} = (H_0, H_1, H_2, H_3, H_4)$ is governed uniformly by the $5\times 5$ directional adjacency matrix $\mathbf{A}_{\mathcal{H}}(\sigma_{H_1}) \in \{0, 1\}^{5\times 5}$:
\begin{equation}
\label{eq:hemisphere-adj}
\mathbf{A}_{\mathcal{H}}(\sigma_{H_1}) =
\begin{pmatrix}
0 & 1_{\mathrm{BG}}\cdot\mathbb{I}[\sigma_{H_1}=\mathrm{active}] & 1_{\Pi,\Lambda_{\mathcal{L}}} & 0_{\mathrm{DPI}} & 0_{\mathrm{Blind}} \\
0_{\mathrm{Lethe}} & 0 & 0_{\mathrm{Wall}} & 0_{\mathrm{Wall}} & 0_{\mathrm{Wall}} \\
0_{\mathrm{Lethe}} & 0_{\mathrm{Inv}} & 0 & 1_{\mathrm{Span}} & 1_{\mathrm{EDB}} \\
0_{\mathrm{Lethe}} & 0_{\mathrm{Wall}} & 0_{\mathrm{NoLoop}} & 0 & 1_{\mathrm{Veto}} \\
0_{\mathrm{Lethe}} & 0_{\mathrm{Blind}} & 1_{\mathrm{Gate}} & 1_{\mathrm{Prune}} & 0
\end{pmatrix}.
\end{equation}
Equation~(\ref{eq:hemisphere-adj}) permits exactly \textbf{7 directed edges} when $\sigma_{H_1}=\mathrm{active}$---\textbf{6} when $\sigma_{H_1}=\mathrm{dormant}$, since $\mathbf{A}_{\mathcal{H}}[H_0, H_1]=0$---namely $(H_0 \to H_1)$, $(H_0 \to H_2)$, $(H_2 \to H_3)$, $(H_2 \to H_4)$, $(H_3 \to H_4)$, $(H_4 \to H_2)$, and $(H_4 \to H_3)$. The remaining \textbf{18 structural-zero entries} ($19$ when $\sigma_{H_1}=\mathrm{dormant}$) enforce five architectural laws: (1)~\textbf{Provenance \& \texttt{Lethe} Column ($0_{\mathrm{Lethe}}$):} $\forall i,\,\mathbf{A}_{\mathcal{H}}[H_i, H_0]=0$ blocks synthetic feedback into empirical custody $H_0$; (2)~\textbf{Glass-Wall Sink ($0_{\mathrm{Wall}}$):} $\forall j,\,\mathbf{A}_{\mathcal{H}}[H_1, H_j]=0$ and $\mathbf{A}_{\mathcal{H}}[H_3, H_1]=0$ isolate $H_1$ from routine cognition; (3)~\textbf{Hume's Guillotine ($0_{\mathrm{Blind}}$):} $\mathbf{A}_{\mathcal{H}}[H_0, H_4]=\mathbf{A}_{\mathcal{H}}[H_4, H_1]=0$ keeps exogenous governance in $H_4$ blind to raw \texttt{ROS} and private beliefs; (4)~\textbf{Non-Invertibility ($0_{\mathrm{Inv}}$):} $\mathbf{A}_{\mathcal{H}}[H_2, H_1]=0$ enforces the one-way epistemic trapdoor; and (5)~\textbf{DPI \& Acyclicity ($0_{\mathrm{DPI}}, 0_{\mathrm{NoLoop}}$):} $\mathbf{A}_{\mathcal{H}}[H_0, H_3]=\mathbf{A}_{\mathcal{H}}[H_3, H_2]=0$ forces $H_3$ to factor through $H_2 \cup H_4$ without contaminating $H_2$. Across all five hemispheres, four sovereign invariants hold: \textbf{Non-Exposure} ($0\text{ B}$ raw PII egress across $H_0 \to H_2$), \textbf{\texttt{obs\_mode} Observational Equivalence}, \textbf{Zero-Deletion} (append-only custody with cryptographic key shredding for statutory erasure), and \textbf{Dispute-as-\texttt{ROS}-Channel}, while $\{\text{Temporal, Spatial, Object-ID}\}$ grounding is realised as typed \texttt{DTQL} indexing operators over sealed custody views rather than mutable duplicate stores.

This homogeneous five-hemisphere complex supports two sovereign custody modes spanning a unified \textbf{Two-Dimensional Architectural Space} for both human and non-human twins:
\begin{enumerate}
\item[(a)] \textbf{ROS-Enclave Custody (\texttt{full\_ros\_enclave}, $>0\%$ Privacy Continuum, $\sigma_{H_1}=\mathrm{active}$):} Retains voluntarily contributed personal \texttt{ROS} in $\mathcal{T}_{\mathrm{priv}} \subset H_0$ and activates $H_1$ ($|H_1|=4$) behind the Glass-Wall Enclave Store alongside public hemispheres $(H_2, H_3, H_4)$ ($11$ active canonical hemisphere elements across $H_0, H_1, H_2, H_4$ plus $H_3$). It enforces Break-Glass Passports, Owner TOTP MFA, immutable forensic HMAC logging, and $O(1)$ monthly vault sharding, enabling sanitised \texttt{DTQL} temporal, spatial, and object-ID operators while isolating routine inference in $H_2$.
\item[(b)] \textbf{Zero-Raw-Retention Custody (\texttt{ros\_eq\_obs\_public}, $\mathrm{ROS} \equiv \mathrm{Obs}_{\mathrm{ts}}$, $0\%$ Privacy Continuum, $\sigma_{H_1}=\mathrm{dormant}$):} Non-human industrial twins and zero-PII clients set $H_1 = \varnothing$ ($|H_1|=0$, $0\text{ B}$ enclave overhead, $\mathbf{A}_{\mathcal{H}}[H_0, H_1]=0$). Full public cognition and governance across $(H_0^{\mathrm{pub}}, H_2, H_3, H_4)$ ($7$ active canonical hemisphere elements across $H_0^{\mathrm{pub}}, H_2, H_4$ plus $H_3$) are preserved with bounded loss of raw episodic recall, provided ingestion supplies timestamped observations $\mathrm{Obs}_{\mathrm{ts}}$.
\end{enumerate}

\noindent\textbf{Custody-Mode Grain vs.\ Channel-Level PII Classification.} While the privacy continuum spans $0\% \to 100\%$ across datasets and channels (Table~\ref{tab:dt1_channels}), custody mode selection operates at the \textbf{twin / episode-record grain} rather than splitting single records across storage engines. Only strictly $0\%$ PII twins activate Zero-Raw-Retention Custody ($\sigma_{H_1}=\mathrm{dormant}$, $0\text{ B}$ enclave). Any twin with $>0\%$ PII activates ROS-Enclave Custody ($\sigma_{H_1}=\mathrm{active}$) and seals the \textbf{entire raw episode record} inside $\mathcal{T}_{\mathrm{priv}} \subset H_0$ in the Glass-Wall Enclave Store to avoid split-record partial custody. This applies even to mixed-PII twins such as \texttt{Appliances Energy 2017} ($\sim 50\%$ PII, combining PII indoor WSN/energy channels with non-PII outdoor weather channels). Per-channel PII classification then governs the Epistemic Privacy Functor ($H_0 \to H_2$): PII-classified channels are scrubbed before $\mathrm{Lift}_{\mathcal{L}}$, while non-PII attributes project cleanly into Public Cognition Hemisphere $H_2$.

Orthogonal to the $0\% \to 100\%$ privacy continuum sits the \textbf{Coupling--Decoupling Continuum}. At the $100\%$ coupled extreme, a non-human twin mirrors physical telemetry in real time and may trigger direct closed-loop actuation under its governance rules. At the semi-coupled midpoint (e.g., smart-building HVAC, clinical decision support, or adaptive tutoring), the twin emits bounded advisory proposals mediated by a human operator rather than exercising unilateral control. At the completely decoupled extreme, a sovereign human Digital Twin acts purely as an external reflective partner. Direct actuation onto the human subject is structurally prohibited, avoiding the ``bionic human'' agency violation.

\paragraph{Ethical Sustainability: Ban on Direct Inter-Twin Dialogue ($\mathrm{DT}_i \nleftrightarrow \mathrm{DT}_j$).}
Beyond single-twin custody and decoupling, Ethical Sustainability mandates that no two Digital Twins may communicate, query, or persuade one another directly ($\mathrm{DT}_i \nleftrightarrow \mathrm{DT}_j$). The Five-Hemisphere Triage Gate enforces this ban with \texttt{HTTP 403} and $0$ hemisphere/faculty calls. This ban rests on two foundational pillars:
\begin{enumerate}
\item[(1)] \textbf{Adherence to the Lived-Experience Principle (Epistemic Purity \& Safety):} Unmediated twin-to-twin chatter generates synthetic proxy echo loops rather than empirical \texttt{ROS} grounded in lived experience. In AI systems, recursive inference on synthetic outputs induces model collapse \cite{shumailov2024collapse}; in industrial twins under ISO~23247 \cite{iso23247_2021}, unmediated cross-asset coupling compromises fault isolation.
\item[(2)] \textbf{Planetary \& Societal Governance Ethics and Cognitive Liberty:} Autonomous AI twins must never adjudicate human, institutional, or planetary decisions among themselves behind closed doors. Every inter-twin interaction must pass through an accountable external mediator---a human operator (preferred) or an auditable non-DT engine operating under human-ratified norms. This protects cognitive liberty \cite{ienca2017towards} and prevents multi-agent collusion \cite{hammond2025multiagent}.
\end{enumerate}
Crucially, external mediation does not re-introduce indirect proxy echo loops. The \textbf{Provenance \& \texttt{Lethe} (epistemic forgetting and decay faculty) Gate} (\S\ref{sec:results-security}) enforces strict source-provenance tagging on ingestion. It rejects any mediator-relayed or peer-derived output that attempts to enter a receiving twin's primary empirical \texttt{ROS} channel ($30/30$ non-\texttt{ROS} probes blocked). Unlike stateless multi-agent debate \cite{du2024multiagent}, our \textbf{nature-inspired sealed-brain collaboration model} keeps every \texttt{DTBrain} unique and sealed (zero mind-peeping, zero mind-melding) while enabling mediated collaboration. \textit{Epistemic purity to lived experience (\texttt{ROS}) is cognitive liberty for human twins and functional safety for industrial twins.}

\begin{figure}[htbp]
\centering
\includegraphics[width=0.96\textwidth]{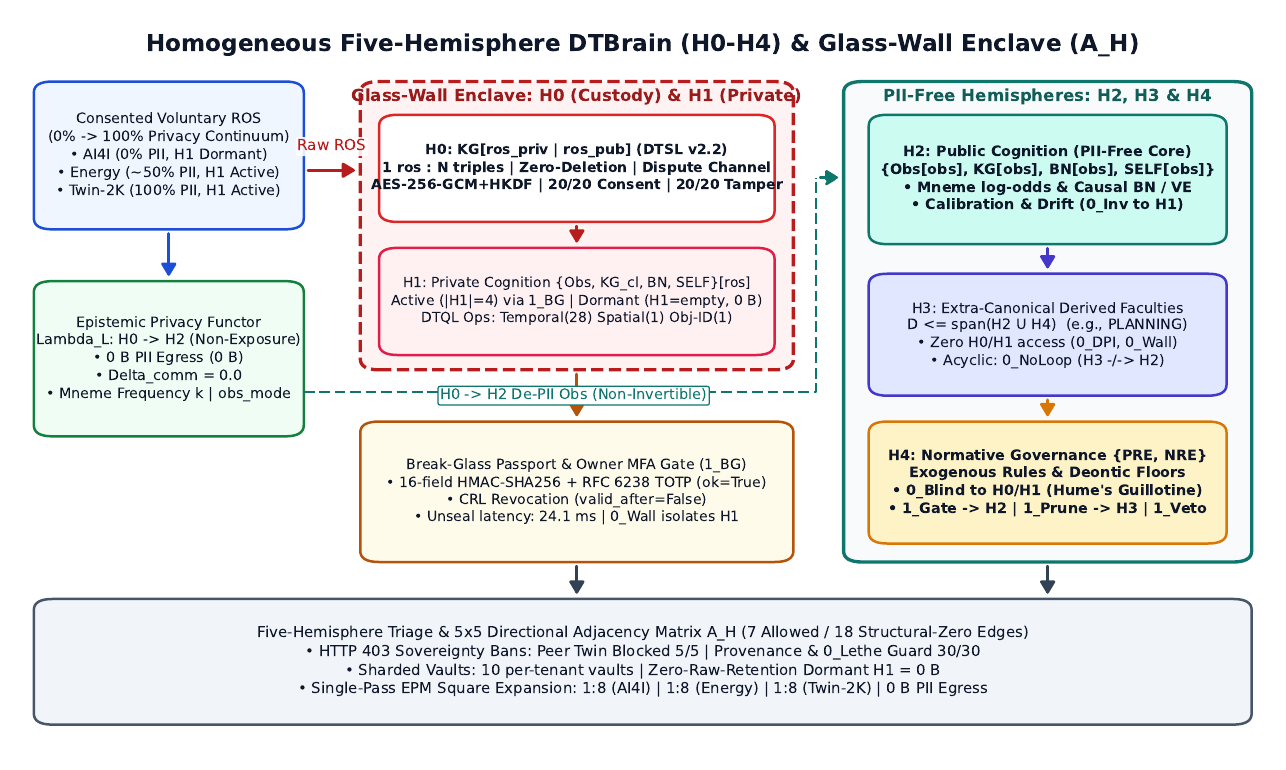}
\caption{Homogeneous Five-Hemisphere ($H_0$--$H_4$) \texttt{DTBrain} across the cryptographically enforced Glass Wall Boundary governed by $\mathbf{A}_{\mathcal{H}}$: Empirical Custody $H_0$ and Private Cognition $H_1$ remain sealed inside the Glass-Wall Enclave Store ($20/20$ consent and tamper lockouts; \texttt{DTQL} operators yielding $28$ temporal relations, $1$ spatial location, $1$ object-ID class), while the Epistemic Privacy Functor ($H_0 \to H_2$) routes de-identified non-PII \texttt{Obs} ($1{:}8$ expansion across all three regimes, $0\text{ B}$ PII egress) to Public Cognition $H_2$, Extra-Canonical Derived $H_3$, and Normative Governance $H_4$.}
\label{fig:glass-wall}
\end{figure}
\noindent\textbf{How to read Figure~\ref{fig:glass-wall}.} The red dashed box in the centre encloses the sealed Glass-Wall hemispheres: \textbf{$H_0$} (Empirical Custody) and \textbf{$H_1$} (Private Cognition, active with $|H_1|=4$ at $>0\%$ PII or dormant $H_1=\varnothing$ with $0\text{ B}$ enclave at $0\%$ PII). Raw personal records stay encrypted at rest and open only through the amber Break-Glass Passport gate ($1_{\mathrm{BG}}$, $24.1\text{ ms}$ unseal, CRL revocation enforced). On the right, the Epistemic Privacy Functor ($\Lambda_{\mathcal{L}} : H_0 \to H_2$) routes de-identified non-PII observations to the PII-free hemispheres \textbf{$H_2$} (Public Cognition), \textbf{$H_3$} (Extra-Canonical Derived, $\mathcal{D} \subseteq \operatorname{span}(H_2 \cup H_4)$), and \textbf{$H_4$} (Normative Governance $\{\mathrm{PRE}, \mathrm{NRE}\}$, blind to $H_0/H_1$). The bottom banner summarises the $5\times 5$ adjacency matrix $\mathbf{A}_{\mathcal{H}}$ ($7$ allowed / $18$ structural-zero edges), live \texttt{HTTP 403} peer-twin ($5/5$) and provenance/$0_{\mathrm{Lethe}}$ ($30/30$) blocks, $10$ sharded vaults, $0\text{ B}$ dormant $H_1$, and $1{:}8$ single-pass expansion.

\subsection{Lens-Relativity, Single-Pass \texttt{EPM} (Epistemic Privacy Mathematics) Commutative Square, and \texttt{Mneme} Revision}
Observations are defined relative to a closed-world domain ontology (lens $\mathcal{L}$) \cite{reiter1978closed}:
\begin{equation}
\label{eq:lens-obs}
O_{\mathcal{L}} = f_v(R, \mathcal{L}) = \bigl\{ o \;\big|\; \mathrm{OfInterest}(o, \mathcal{L}) \land \mathrm{IsObservationDrawnFrom}(o, R, \mathcal{L}) \bigr\}.
\end{equation}
Here, $\mathrm{OfInterest}(o, \mathcal{L}) \iff \mathrm{Type}(o) \in \Sigma_{\mathcal{L}} \land \mathrm{Salience}(o, \mathcal{L}) \ge \tau_{\mathcal{L}}$ types candidate statement $o$ against lens $\mathcal{L}$'s closed-world schema signature $\Sigma_{\mathcal{L}}$ and relevance threshold $\tau_{\mathcal{L}}$. Meanwhile, $\mathrm{IsObservationDrawnFrom}(o, R, \mathcal{L})$ holds when $\exists$ witness $w = \mathcal{T}_{\mathcal{L}}(R)$ with $o \in w$, requiring $o$ to arise from deterministic or silence-gated transduction $\mathcal{T}_{\mathcal{L}}$ over raw episode $R$ without fabricating out-of-evidence claims. \textit{In plain terms:} Equation~(\ref{eq:lens-obs}) ensures that a twin only records an observation if it belongs to the active domain vocabulary and is directly witnessed by the raw episode.

Architecturally, each lens $\mathcal{L} = (\mathcal{O}, H_4, \mathcal{H}_{\Pi_1}, \mathcal{P}_{\mathrm{PII}})$ bundles four components: a closed-world ontology $\mathcal{O}$, a PII classification policy $\mathcal{P}_{\mathrm{PII}}$, a slot-abstraction functor $\mathcal{H}_{\Pi_1}$, and an exogenous domain rule base $\mathcal{R}_{\mathcal{L}} \in H_4$ hosted in \textbf{Normative Governance Hemisphere $H_4$} (\S\ref{sec:rule-base-construction}). Under \textbf{Non-Invertible Epistemic Abstraction}, the \textbf{Epistemic Privacy Functor} ($\Pi_0, \Pi_1$) forms a \textbf{Single-Pass Commutative Square} with the \textbf{Ontology-Anchored Lifter} ($\mathrm{Lift}_{\mathcal{L}} : H_0 \to H_2$). Specifically, $\Pi_0 : H_0 \to H_0$ operates as an in-place slot-masking endomorphism on Empirical Custody $H_0$, while $\Pi_1 : H_2 \to H_2$ projects into Public Cognition $H_2$. Setting PII-classified attributes to $\bot$ or typed opaque handles preserves schema structure so that $\mathrm{Lift}_{\mathcal{L}}$ sees a uniform domain signature across both paths:
\[
\Pi_1(\mathrm{Lift}_{\mathcal{L}}(\Pi_0(g))) = \Pi_1(\mathrm{Lift}_{\mathcal{L}}(g)).
\]
This yields $\Delta_{\mathrm{comm}} = 0$ for deterministic closed-world rule lifting and sends $0\text{ B}$ of PII to $\mathrm{Lift}_{\mathcal{L}}$ under complete lens classification. (By contrast, adding continuous $\Pi_0$ Laplace noise before threshold lifting induces $\Delta_{\mathrm{comm}}(\varepsilon) > 0$, as quantified in Section~\ref{sec:results-stress}.) The lifter also achieves $1{:}N$ within-episode expansion ($|\mathrm{ROS}| < |\mathrm{Obs}|$) while bounding identity leakage $I(O_{\mathcal{L}}; \text{Identity}) \le \varepsilon$ via the Information Bottleneck \cite{tishby2000information} and Data Processing Inequality \cite{cover2006elements}. \textit{In plain terms:} Masking private fields before rule lifting produces the exact same abstract observation as lifting first and masking after, so raw PII never needs to reach the lifter.

Deduplicating recurring observations across distinct episodes (\texttt{Mneme}) updates posterior log-odds additively ($\ell_k = \ell_0 + \sum_{i=1}^k \pi_i \Delta\ell_i$, $\pi_i \in \{+1, -1\}$). Consistent evidence ($\pi_i = +1$) drives monotonic confidence convergence, whereas contradictory evidence ($\pi_i = -1$) triggers non-monotonic AGM-style contraction \cite{alchourron1985agm}. Table~\ref{tab:dt1_trace} maps each problem component $P_1$--$P_6$ and $P_{\text{int}}$ 1-to-1 to its research goal, \texttt{DTS} mechanism, and validation test.

\begin{table}[htbp]
\centering
\scriptsize
\caption{1-to-1 Traceability Matrix Mapping Problem Components ($P_i$) to Goals ($G_i$) and Mechanisms ($S_i$).}
\label{tab:dt1_trace}
\begin{tabularx}{\textwidth}{@{}lLLLl@{}}
\toprule
$P_i$ & Literature Gap ($P_i$) & Research Goal ($G_i$) & DTS Solution Mechanism ($S_i$) & Validation \\
\midrule
$P_1$ & Surveillance HDTs vs.\ scalars & Voluntary observation root & Lived-experience \texttt{ROS} + \texttt{Aisthesis} (the sensory perception and ingestion faculty) & Live \texttt{DTS} \\
$P_2$ & Linkage on stripped tables & Non-invertible Track B + DP & Privacy Functor ($\Pi_0, \Pi_1$) + $\varepsilon$-DP & Linkage + DP \\
$P_3$ & Storage encryption sans consent & Fail-closed AEAD + passport & AES-GCM + Break-Glass Passport & $N=20$ probes \\
$P_4$ & Mutable / truncatable audit logs & Tamper-evident hash chains & Full-column HMAC + page HMAC & $N=20$ tamper \\
$P_5$ & Monotonic / norm-blind updates & Non-monotonic + exogenous & \texttt{Mneme} ($\pi=\pm 1$) + Norm Pack & 8-step + Allen \\
$P_6$ & Mind-melding / bespoke glue & Zero mind-melding + zero-code & Triage Gate (\texttt{HTTP 403}) + \texttt{EDInt} & $N=20$ + \texttt{EDInt} \\
$P_{\text{int}}$ & Disjoint security/AI stacks & Homogeneous $H_0$--$H_4$ complex & Glass-Wall Enclave + $\mathbf{A}_{\mathcal{H}}$ + \texttt{DTS} & All suites \\
\bottomrule
\end{tabularx}
\end{table}

\noindent\textit{In plain terms:} An observation only exists relative to a chosen domain lens. It strips away direct identifiers and literal prose so the original raw record cannot be reconstructed, leaving residual quasi-identifier linkage at $0.05\%$ on \texttt{Twin-2K-500} under $1/k$ equivalence-class bounds. Over time, \texttt{Mneme} adjusts the twin's confidence up when an observation repeats and down when it is contradicted.

\subsection{Domain Observation Rule-Base Construction (\texorpdfstring{$\mathcal{R}_{\mathcal{L}} \perp H_0, H_1$}{RL orthogonal to H0 and H1})}
\label{sec:rule-base-construction}
Architecturally, each lens $\mathcal{L} = (\mathcal{O}, H_4, \mathcal{H}_{\Pi_1}, \mathcal{P}_{\mathrm{PII}})$ pairs its ontology, PII policy, and abstraction functor with an exogenous rule base $\mathcal{R}_{\mathcal{L}} \in H_4$ of \texttt{ProductionRules} (\texttt{PRE}). This rule base resides exclusively in \textbf{Normative Governance Hemisphere $H_4$} with $0$ duplication across $H_0$, $H_1$, $H_2$, or $H_3$.

\begin{definition}[Blind-to-\texttt{ROS} Construction Law ($\mathcal{R}_{\mathcal{L}} \perp H_0, H_1$)]
A domain observation rule base $\mathcal{R}_{\mathcal{L}} \in H_4$ satisfies $\mathcal{R}_{\mathcal{L}} \perp H_0, H_1$ (enforced by $\mathbf{A}_{\mathcal{H}}[H_0, H_4] = \mathbf{A}_{\mathcal{H}}[H_4, H_1] = 0_{\mathrm{Blind}}$) if and only if every fact and production rule in $\mathcal{R}_{\mathcal{L}}$ is authored strictly blind to any subject's \texttt{ROS} Journal in $H_0$ and private cognition in $H_1$. That is, $\mathcal{R}_{\mathcal{L}}$ is statistically and structurally independent of the empirical \texttt{ROS} distribution $D_{\mathrm{ROS}}$, permitting zero per-record rules and zero dataset-fitted quantiles.
\end{definition}
\noindent\textit{In plain terms:} Domain rules are written solely from public standards before seeing any subject's data, so the rule base itself never leaks private population statistics.

Every rule in $\mathcal{R}_{\mathcal{L}}$ is anchored to an explicit exogenous provenance taxonomy:
\begin{enumerate}
\item[(i)] \textbf{Technical and manufacturing standards} (e.g., ISO~23247 and domain physical failure laws);
\item[(ii)] \textbf{Scientific, clinical, and comfort guidelines} (e.g., EN~16798-1, ANSI/ASHRAE~55, WHO Housing and Health Guidelines, and WMO/Beaufort meteorological scales);
\item[(iii)] \textbf{Published psychometric and demographic taxonomies} (e.g., US Census Bureau strata and validated survey block definitions); and
\item[(iv)] \textbf{Selective statutory laws and regulations} (e.g., EU Machinery Regulation (EU)~2023/1230, EU EPBD (EU)~2024/1275, GDPR (EU)~2016/679, EU AI Act (EU)~2024/1689, and cognitive-liberty principles \cite{ienca2017towards}).
\end{enumerate}
Structured and sensor-derived \texttt{ROS} graphs execute deterministically through $H_0 \xrightarrow{\mathrm{PRE}(\mathcal{R}_{\mathcal{L}}) \in H_4} H_2$ at $\$0$ LLM cost. This emits auditable rule-ID proof traces and structural $1{:}N$ multi-facet expansion ($|\mathrm{ROS}_c| < |\mathrm{Obs}_c|$). It also establishes a \textbf{Hybrid Division of Labour \& Symbol-Grounding Boundary}. Deterministic \texttt{PRE} forward-chaining governs structured and numeric telemetry inside Hemisphere $H_4$. In contrast, open-ended natural-language prose requires neural/ontology semantic grounding (or future in-enclave semantic-driven rule firing) to map free text onto canonical predicates before deterministic \texttt{PRE} firing and \texttt{Mneme} revision.

\subsection{Formal Definition of the Guarded Hemisphere Subset}
\begin{definition}[Guarded Hemisphere Subset $\mathcal{G}_{\mathcal{H}} \subseteq \mathcal{H}$]
Let $\mathcal{H} = \{H_0, H_1, H_2, H_3, H_4\}$ denote the Homogeneous Five-Hemisphere \texttt{DTBrain} complex. The Guarded Hemisphere Subset $\mathcal{G}_{\mathcal{H}}(\sigma_{H_1}) \subseteq \mathcal{H}$ is the subset satisfying
\[
\mathbf{BehindGlassWall}(x) \land \mathbf{RequiresBreakGlassProtocol}\bigl(\mathrm{DirectRawAccess}(x)\bigr),
\]
evaluating to $\mathcal{G}_{\mathcal{H}}(\mathrm{active}) = \{H_0^{\mathrm{priv}}, H_1\}$ for $>0\%$ PII twins and $\mathcal{G}_{\mathcal{H}}(\mathrm{dormant}) = \varnothing$ ($0\text{ B}$ enclave) for $0\%$ PII twins. Routine queries receive exclusively sanitised epistemic projections from $H_2$, whereas direct access to $\mathcal{G}_{\mathcal{H}}$ requires a verified Break-Glass Passport, tenant match, non-empty justification, and an immutable forensic audit entry.
\end{definition}
\noindent\textit{In plain terms:} Normal queries only ever see privacy-safe summaries in $H_2$; opening the underlying raw personal hemispheres $\{H_0^{\mathrm{priv}}, H_1\}$ requires a signed break-glass passport and leaves a permanent audit record.

Over $\mathcal{G}_{\mathcal{H}}$, three typed \texttt{DTQL} spatiotemporal and entity-coreference indexing operators sanitise sensitive particulars before any insight crosses $\mathbf{A}_{\mathcal{H}}$:
\begin{enumerate}
\item \textbf{Temporal Operator:} Uses tolerance-banded Allen interval classification with $\tau = 1.0\text{ s}$ jitter absorption \cite{allen1983maintaining}, converting exact timestamps into coarse symbolic intervals.
\item \textbf{Spatial Operator:} Converts raw topological coordinates and displacement metrics into symbolic node transitions.
\item \textbf{Object-Identity Operator:} Groups co-referent entities and replaces personal names with opaque cluster labels.
\end{enumerate}

\begin{figure}[htbp]
\centering
\includegraphics[width=0.96\textwidth]{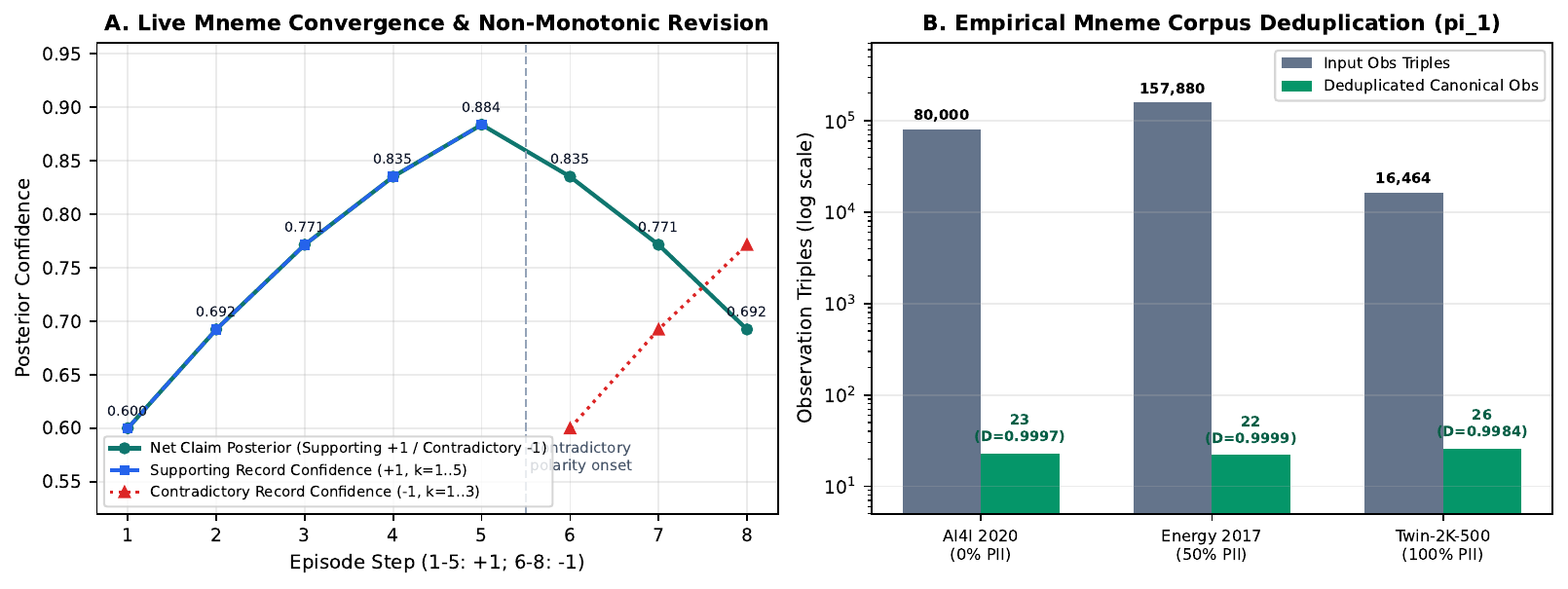}
\caption{(A) Live \texttt{Mneme} convergence and non-monotonic revision across supporting ($\pi=+1$, $k=1\dots 5$: $0.600 \to 0.884$) and contradictory ($\pi=-1$, $k=6\dots 8$: $0.835 \to 0.771 \to 0.692$) episodes without exposing raw \texttt{ROS}. (B) Empirical \texttt{Mneme} corpus deduplication ($\pi_1$) collapsing $80{,}000 \to 23$ (\texttt{AI4I 2020}), $157{,}880 \to 22$ (\texttt{Energy 2017}), and $16{,}464 \to 26$ (\texttt{Twin-2K-500}).}
\label{fig:mneme-allen}
\end{figure}
\noindent\textbf{How to read Figure~\ref{fig:mneme-allen}.} \textbf{Panel~A} traces net claim posterior confidence as five supporting episodes drive confidence up toward $0.884$ and three contradictory episodes contract it smoothly back to $0.692$ without storing raw text. \textbf{Panel~B} compares raw input \texttt{Obs} triples against deduplicated canonical \texttt{Obs} on a logarithmic axis, showing $99.84\%$--$99.99\%$ cardinality collapse ($D_{\mathrm{card}} \ge 0.9984$) across all three corpora.

\subsection{Digital Twin Query Language (\texttt{DTQL}) and Pre-Execution Hemisphere Triage}
\label{sec:dtql-triage}
Every external or internal interaction with a \texttt{DTBrain} is mediated through the \textbf{Digital Twin Query Language (\texttt{DTQL})}. It comprises seven canonical verbs partitioned into five cognitive verbs and two operational custody verbs:
\begin{enumerate}
\item \textbf{Cognitive Verbs (\texttt{ASSERT}, \texttt{ASK}, \texttt{INFER}, \texttt{DETERMINE}, \texttt{TRACE}):} \texttt{ASSERT} admits a de-identified observation triple into \texttt{Obs} and \texttt{KG}, and \texttt{ASK} resolves symbolic queries over them. \texttt{INFER} computes probabilistic \texttt{BN} posteriors and Pearl $do$-interventions, while \texttt{DETERMINE} evaluates \texttt{Normative} and \texttt{PRE} deontic floors. Finally, \texttt{TRACE} emits a SHA-256-hashed provenance bundle across kernel steps, \texttt{BN} nodes, and persisted observations. Cognitive queries execute over downward-closed cognitive-layer spans ($\mathrm{obs} \to \mathrm{kg} \to \mathrm{bn} \to \mathrm{normative}$).
\item \textbf{Operational Verbs (\texttt{BACKUP}, \texttt{RESTORE}):} \texttt{BACKUP} serialises twin state with a SHA-256 integrity seal, and \texttt{RESTORE} replays and verifies bundle parity fail-closed. Under \texttt{Obs}-only custody (\texttt{mode="obs"}), both verbs strictly restrict their span to $\{\mathrm{obs}\}$ alone. This guarantees $0$ derived-layer (\texttt{KG}, \texttt{BN}, \texttt{SELF}) leakage and triggers immediate checksum rejection on any mutated byte.
\end{enumerate}

Before any hemisphere is invoked, \texttt{DTQL} executes a \textbf{Pre-Execution Five-Hemisphere Triage Signal}. It answers a single gatekeeping question: \textit{who is asking and which hemispheres in $\mathcal{H} = \{H_0, H_1, H_2, H_3, H_4\}$ may execute?}
{\small
\[
\mathrm{Triage}(r, s, p, \sigma_{H_1}) \longrightarrow
\begin{cases}
H_2 \cup H_3 \cup H_4, & \text{if } r \in \{\text{owner}, \text{custodian}, \text{mediator}\} \land s = \text{public}, \\
H_0 \cup H_1, & \text{if } r \in \{\text{owner}, \text{custodian}, \text{mediator}\} \land s = \text{private} \land \sigma_{H_1}=\mathrm{active} \land \mathrm{Valid}(p), \\
\texttt{HTTP 403}\text{ (Refuse)}, & \text{if } r = \text{peer-twin}\;(\mathrm{DT}_i \nleftrightarrow \mathrm{DT}_j) \lor \neg\mathrm{Valid}(p) \lor (s=\text{private} \land \sigma_{H_1}=\mathrm{dormant}),
\end{cases}
\]}
where $r$ is the requester role, $s$ the target scope, $p$ the Break-Glass Passport, and $\sigma_{H_1}$ the $H_1$ activation state. \textit{In plain terms:} Owners, custodians, and authorised mediators can read public hemispheres $H_2 \cup H_3 \cup H_4$ freely, need an active enclave and valid passport to open $H_0 \cup H_1$, and peer twins are always refused. Refused queries terminate at the triage gate with $0$ hemisphere/faculty calls, preserving both Zero Mind-Melding and Glass-Wall Enclave isolation.

\section{Approach and Methodology: Cryptographic Enclave and Formal Proofs}
\label{sec:method}

\textbf{Adversary Model.} We consider an adversary $\mathcal{A}$ with four distinct capabilities:
\begin{enumerate}
\item[(A1)] Issuing unauthenticated or cross-tenant HTTP/API queries;
\item[(A2)] Invoking storage reads with an empty or forged consent token;
\item[(A3)] Mutating SQLite database bytes or sealed field ciphertexts offline; and
\item[(A4)] Executing quasi-identifier linkage attacks over released Track~B observations against an external demographic table.
\end{enumerate}
Compromise of the host OS kernel or hardware memory containing active master keys is outside scope.

\subsection{Cryptographic Substrate, Passports, and Forensic Chains}
\begin{itemize}
\item \textbf{Fail-Closed Key Management \& HKDF-AES-256-GCM:} Production execution fails closed with an error if master key material is absent. HKDF-SHA256 \cite{krawczyk2010hmac} derives independent 32-byte AES-256-GCM encryption and HMAC-SHA256 integrity subkeys \cite{mcgrew2004gcm}. Any unauthenticated envelope or offline page-HMAC mismatch triggers a fail-closed tamper lockout error.
\item \textbf{Break-Glass Passport \& Owner MFA:} A Break-Glass Passport binds 14 base fields (16 under dual control) into canonical sorted-key JSON. It computes a SHA-256 digest and signs it with HMAC-SHA256 under enclave secret $K_{\mathrm{BG}}$ with certificate revocation checking. \textbf{Any non-owner access strictly requires a formal court order (lawful warrant)} bound into the 16-field dual-control Break-Glass Passport. Owner break-glass requires Owner RFC 6238 TOTP MFA \cite{mraihi2011totp}.
\item \textbf{Full-Column Forensic Chains \& Monthly Vault Routing:} Every audit row and every sealed raw \texttt{ROS} record is chained across all semantic columns via HMAC-SHA256 / SHA-256 digests \cite{crosby2009efficient}. The Temporal Monthly Vault Router partitions sealed records into $O(1)$ per-tenant-month vaults.
\end{itemize}

\begin{theorem}[Passport Anti-Tampering, Anti-Manufacture, and Revocation Soundness]
Under SHA-256 collision resistance and EUF-CMA security of HMAC-SHA256 keyed by an uncompromised secret $K_{\mathrm{BG}}$, any post-issuance modification of a Break-Glass Passport fails verification with probability $1 - \mathrm{negl}(\lambda)$. The same holds for any forgery without $K_{\mathrm{BG}}$ or any presentation of a revoked passport identifier, logging a denial entry before raising a permission-denied error.
\end{theorem}
\begin{proof}
Let $m = \mathrm{CanonicalJSON}(\mathbf{Payload})$ and $\sigma = \mathrm{HMAC}_{K_{\mathrm{BG}}}(\mathrm{SHA256}(m))$. Suppose $\mathcal{A}$ produces $(m', \sigma') \neq (m, \sigma)$ that passes verification. If $\mathrm{SHA256}(m') = \mathrm{SHA256}(m)$ with $m' \neq m$, $\mathcal{A}$ breaks SHA-256 collision resistance. Otherwise $h' = \mathrm{SHA256}(m') \neq \mathrm{SHA256}(m)$, so $(h', \sigma')$ is a fresh valid HMAC tag under $K_{\mathrm{BG}}$, breaking EUF-CMA security of HMAC-SHA256 \cite{krawczyk2010hmac}. Constant-time comparison prevents timing side channels. \textit{Scope Note:} Active revocation lists and coupling consent TTLs to the 30-minute passport TTL are designated extensions.
\end{proof}
\noindent\textit{In plain terms:} Theorem~1 guarantees that without the enclave secret key, an attacker cannot alter an existing passport, forge a new one, or reuse a revoked one without immediate detection.

\begin{theorem}[Forensic Chain and Page-Level Tamper Detection]
Under EUF-CMA security of HMAC-SHA256 and collision resistance of SHA-256, any post-write insertion, deletion, reordering, or single-column mutation in the audit or raw-\texttt{ROS} tables breaks chain verification. Any such tampering triggers fail-closed lockout.
\end{theorem}
\begin{proof}
Each record $r_t$ binds $h_t = \mathrm{MAC}_{K_{\text{int}}}(h_{t-1} \,\|\, \mathrm{Serialize}(r_t))$ across all semantic columns, and database pages carry 64-byte page-level HMACs. Any mutation to $r_t$ or omission/reordering of $r_t$ changes $\mathrm{Serialize}(r_t)$ or $h_{t-1}$, invalidating $h_t$ (and all $h_{t'}$ for $t' > t$) unless $\mathcal{A}$ produces a collision or MAC forgery. \textit{Scope Note:} Truncation of the final tail entry without a subsequent write is mitigated by external anchor checkpoints.
\end{proof}
\noindent\textit{In plain terms:} Theorem~2 guarantees that every row and database page is cryptographically chained to its predecessor, so any silent edit, deletion, or reordering locks the enclave immediately.

\begin{proposition}[Structural Information Reduction under Non-Invertible Abstraction]
Let $\mathrm{Id}$ range over a finite subject domain $\mathcal{I}$, and let $R$ be raw \texttt{ROS} containing quasi-identifiers $Q$ correlated with $\mathrm{Id}$. Let $O_{\mathcal{L}} = f_v(R, \mathcal{L})$ be the Track~B observation projection stripping $Q$, literal prose, and raw-source back-pointers. Then $\mathrm{Id} \to R \to O_{\mathcal{L}}$ forms a Markov chain with finite discrete entropy $H(\mathrm{Id}) \le \log_2 |\mathcal{I}|$ satisfying $I(O_{\mathcal{L}}; \mathrm{Id}) \le I(R; \mathrm{Id})$, with strict reduction $I(O_{\mathcal{L}}; \mathrm{Id}) < I(R; \mathrm{Id})$ whenever $H(\mathrm{Id} \mid O_{\mathcal{L}}) > H(\mathrm{Id} \mid R)$.
\end{proposition}
\begin{proof}
Because $O_{\mathcal{L}}$ is a deterministic measurable function of $R$ alone, $\mathrm{Id} \to R \to O_{\mathcal{L}}$ is Markov. By the Data Processing Inequality \cite{cover2006elements}, $I(O_{\mathcal{L}}; \mathrm{Id}) \le I(R; \mathrm{Id})$. Stripping $Q$ and unique surface strings maps distinct subjects into shared coarse equivalence classes of $\mathcal{L}$, strictly increasing conditional entropy $H(\mathrm{Id} \mid O_{\mathcal{L}}) > H(\mathrm{Id} \mid R)$ and hence reducing mutual information.
\end{proof}
\noindent\textit{In plain terms:} Proposition~3 proves that coarsening raw records into shared domain categories strictly reduces how much identity information an attacker can extract from the released observations.

\subsection{Machine-Checked Formal Verification (Lean~4)}
\label{sec:lean4}
To eliminate proof gaps beyond pen-and-paper arguments, we formalise and machine-check all seven core invariants in a standalone Lean~4 (\texttt{v4.36.0}) proof suite (`DtPaper1Proofs.lean`, part of a $41$-theorem verification suite across three modules). The suite compiles with zero external dependencies, zero warnings, $0~\texttt{sorry}$s, and $0$ custom axioms (Table~\ref{tab:dt1_lean4}). We explicitly distinguish \textbf{axiomatised cryptographic hardness} (injectivity of SHA-256 digests and EUF-CMA HMAC-SHA256 tags in Theorems~1--2) from \textbf{unconditionally proved structural invariants}. The unconditional invariants cover equivalence-class cardinality reduction, commutative-square zero discrepancy ($\Delta_{\mathrm{comm}} = 0$), $1{:}N$ within-episode expansion ($|\mathrm{ROS}| < |\mathrm{Obs}|$), \texttt{Mneme} log-odds monotonicity, $5\times 5$ adjacency matrix $\mathbf{A}_{\mathcal{H}}$ and pre-execution Five-Hemisphere Triage safety, and Theorem~7 unifying the $\{\text{human}, \text{non-human}\}$ privacy and coupling--decoupling continua.

\begin{table}[htbp]
\centering
\scriptsize
\caption{Machine-Checked Lean~4 (\texttt{v4.36.0}) Formal Verification Summary ($7$ Core Theorems; $41$ Total Theorems, $0$ Warnings, $0~\texttt{sorry}$s, $0$ Custom Axioms).}
\label{tab:dt1_lean4}
\begin{tabularx}{\textwidth}{@{}>{\raggedright\arraybackslash}p{4.1cm}>{\raggedright\arraybackslash}p{3.8cm}L@{}}
\toprule
Lean~4 Theorem / Property & Proof Basis & Verified Guarantee \\
\midrule
Passport Anti-Tamper \& CRL & Axiomatised hash/MAC injectivity & Equal signatures force equal payloads and unrevoked CRL status \\
Forensic Chain \& Page HMAC & Axiomatised chain/page MAC injectivity & Equal tags force identical audit bodies, page numbers (anti-rollback), and ciphertexts \\
Non-Invertible Info Reduction & Unconditional (arithmetic) & $k$-sized equivalence class forces preimage cardinality $\ge k \ge 2$ \\
Commutative Square ($\Delta_{\mathrm{comm}} = 0$) & Unconditional (equational) & $\Pi_0 : H_0 \to H_0$ endomorphism; $\Pi_1(\mathrm{Lift}_{\mathcal{L}}(\Pi_0(g))) = \Pi_1(\mathrm{Lift}_{\mathcal{L}}(g))$ ($H_0 \to H_2$) with $0\text{ B}$ PII egress \\
$1{:}N$ Expansion \& \texttt{Mneme} Monotonicity & Unconditional (induction + order) & $|\mathrm{Episodes}| < \sum n_i$ for $n_i \ge 2$, and $\ell_k + \Delta\ell > \ell_k$ for $\Delta\ell > 0$ \\
Five-Hemisphere $\mathbf{A}_{\mathcal{H}}$ \& Triage Safety & Unconditional ($5\times 5$ matrix + case split) & $18/25$ structural zeros in $\mathbf{A}_{\mathcal{H}}$ ($19$ when $H_1$ dormant); peer twins $\implies 0$ hemisphere calls; unpassported private access blocked; dormant $H_1 \implies 0\text{ B}$ enclave \\
Continuum Unification (Theorem~7) & Unconditional (exhaustive case split) & $0\%$ PII $\implies 0\text{ B}$ enclave \& no Glass Wall; $>0\%$ PII $\implies$ Glass Wall active; human or non-coupled $\implies$ no direct actuation \\
\bottomrule
\end{tabularx}
\end{table}

\noindent\textit{In plain terms:} Table~3 separates what relies on standard cryptography (Theorems~1--2) from what holds unconditionally by pure logic and arithmetic (Theorems~3--7), all verified by Lean~4 with zero unproved placeholders.

\begin{figure}[htbp]
\centering
\includegraphics[width=0.96\textwidth]{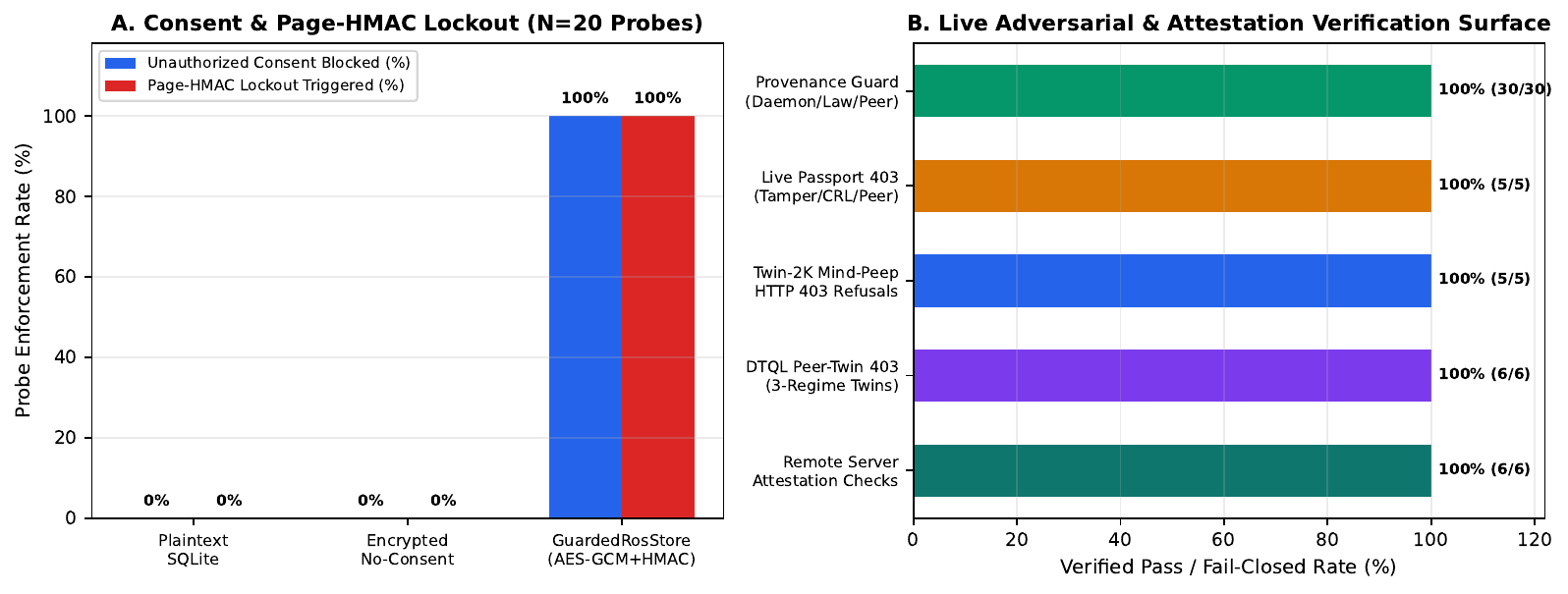}
\caption{(A) Comparator consent and page-HMAC lockout enforcement ($N=20$ probes): Plaintext SQLite ($0\%$, $0\%$) and Encrypted No-Consent ($0\%$, $0\%$ lockouts) versus \texttt{GuardedRosStore} ($100\%$, $100\%$). (B) Live adversarial and remote server attestation verification surface across five independent security gates ($100\%$ fail-closed / pass).}
\label{fig:verification-surface}
\end{figure}
\noindent\textbf{How to read Figure~\ref{fig:verification-surface}.} \textbf{Panel~A} contrasts \texttt{GuardedRosStore} ($20/20$ consent denials and $20/20$ page-HMAC lockouts) against Plaintext SQLite and Encrypted-No-Consent baselines, demonstrating that storage encryption without per-request consent and page-level HMAC lockout leaves queries unblocked. \textbf{Panel~B} reports $100\%$ fail-closed enforcement across the Provenance Guard ($30/30$), live Break-Glass Passport \texttt{HTTP 403} probes ($5/5$), \texttt{Twin-2K-500} mind-peep \texttt{HTTP 403} probes ($5/5$), \texttt{DTQL} peer-twin \texttt{HTTP 403} probes ($6/6$), and independent remote server attestation checks ($6/6$).

\section{Implementation and Experimental Design}
\label{sec:expdesign}

\subsection{Eidolon Domain Intelligence (\texttt{EDInt}) Platform Overview}
\label{sec:edint-overview}

To make observation-rooted Digital Twins deployable without bespoke data-engineering glue, we implement \textbf{Eidolon Domain Intelligence (\texttt{EDInt})}. \texttt{EDInt} is a non-BI sovereign Digital Twin intelligence platform (\textit{Domain Insights}: $\{\text{DTQL set} + \text{InfoVis}\}$) built atop \texttt{DTS}, complementing rather than competing with traditional BI dashboards. Every workspace persists SHA-256-sealed outputs across all six preparation steps for UI inspection and supports once-and-for-all canonical corpus and live online Digital Twin population persistence. It treats relational schemas paired with real datasets, synthetic data, or live streaming \texttt{ROS} identically. It also persists workspaces so schemas, ontologies, policies, and twin materialisations can be inspected and re-executed reproducibly. Every \texttt{EDInt} workspace executes a deterministic seven-stage pipeline:
\begin{enumerate}
\item \textbf{Stage~1 — Schema \& Workflow Parsing:} Parses the relational DDL and OMG BPMN~2.0 process specification into typed entity tables and workflow stages.
\item \textbf{Stage~2 — Closed-World Ontology Binding:} Binds the schema to a combined closed-world lens ($\mathcal{O}_{\mathrm{ent}} \cup \mathcal{O}_{\mathrm{domain}}$) without exposing raw records.
\item \textbf{Stage~3 — Population \& \texttt{ROS} Channel Derivation:} Computes statistical cohort sizing and partitions columns into structured \texttt{ROS} channels by cadence and PII sensitivity.
\item \textbf{Stage~4 — Workspace DB Ingestion \& Sealed Policy-Pack Compilation:} Hydrates the persistent workspace database with foreign-key integrity checks and compiles statutory/IRB clauses into a SHA-256 sealed governance pack.
\item \textbf{Stage~5 — PII-Stripped \texttt{ROS} Journal:} Extracts de-identified, lens-relative observations with direct identifiers scrubbed and zero raw-ID leaks.
\item \textbf{Stage~6 — Sovereign \texttt{DTBrain} Materialisation:} Provisions exact 1:1 sovereign twins in \texttt{DTS} under ROS-Enclave Custody (Glass-Wall Enclave) or Zero-Raw-Retention Custody (zero-enclave public telemetry).
\item \textbf{Stage~7 — \texttt{DTQL} \& Governed Intelligence:} Serves $k$-anonymous OLAP cubes, cleanroom $\varepsilon$-DP summaries, and live \texttt{DTQL} queries gated by Five-Hemisphere Triage.
\end{enumerate}

\begin{figure}[htbp]
\centering
\includegraphics[width=0.98\textwidth]{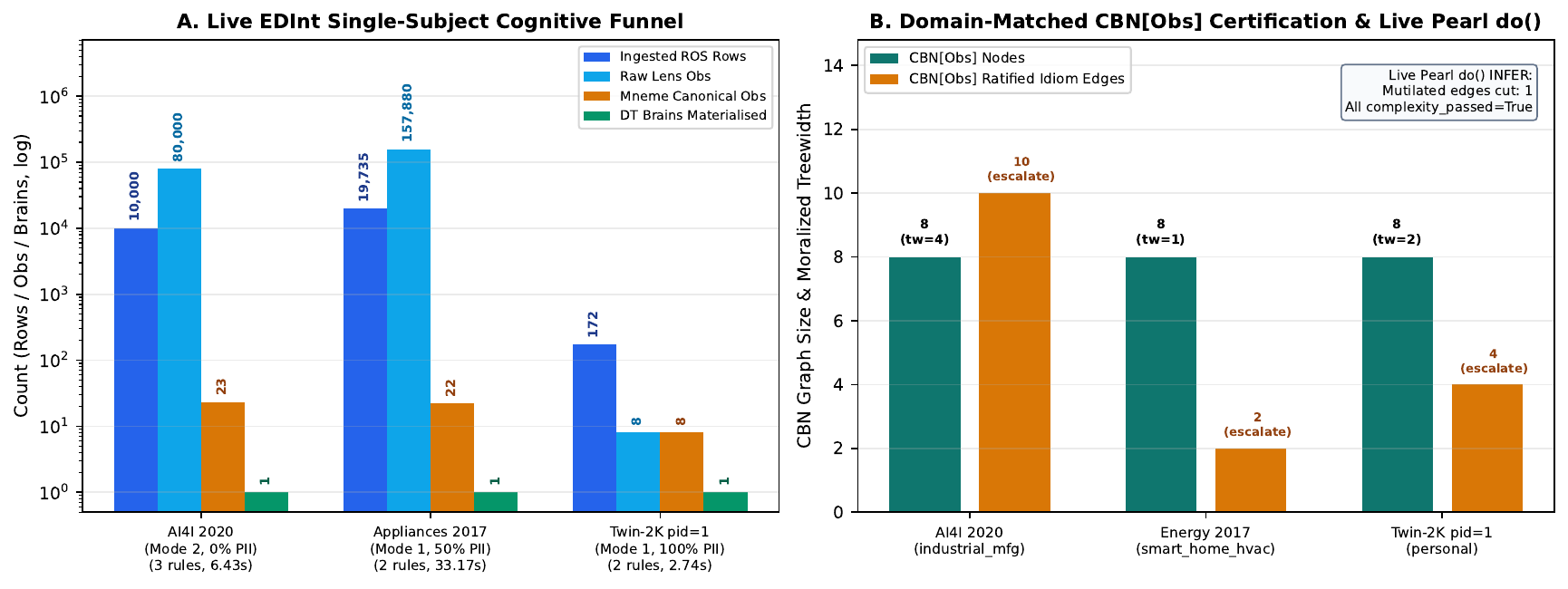}
\caption{Live persisted single-subject \texttt{EDInt} workspaces on \texttt{https://eidolonai.co.uk} and certified \texttt{CBN[Obs]} verification: (A) four-stage single-subject cognitive funnel from ingested Stage~4 rows ($10{,}000$ / $19{,}735$ / $236$) through raw lens \texttt{Obs} ($80{,}000$ / $157{,}880$ / $8$) and \texttt{Mneme} canonical \texttt{Obs} ($23$ / $22$ / $8$) down to \textbf{1} Stage~6 materialised \texttt{DTBrain} per workspace across \texttt{AI4I 2020} ($3$ rules, $4.48\text{ s}$), \texttt{Appliances 2017} ($2$ rules, $22.37\text{ s}$), and \texttt{Twin-2K pid=1} ($2$ rules, $2.69\text{ s}$); (B) domain-matched \texttt{CBN[Obs]} graph sizes, moralized treewidths ($4$, $1$, $2$), \texttt{escalate} certification decisions, and live Pearl $do()$ intervention cutting $1$ incoming edge.}
\label{fig:edint-workspaces}
\end{figure}

Figure~\ref{fig:edint-workspaces} summarises the three persisted live single-subject \texttt{EDInt} workspaces onboarded on \texttt{https://eidolonai.co.uk} (each resolved via explicit \texttt{subject\_id} to exactly \textbf{1} sovereign \texttt{DTBrain}) together with their certified Causal Bayesian Network (\texttt{CBN}) topologies and live Pearl $do$-intervention checks. These cover \texttt{AI4I 2020} ($10{,}000$ cycles for \texttt{cnc\_mill\_01}, Zero-Raw-Retention Custody), \texttt{Appliances Energy 2017} ($19{,}735$ episodes for \texttt{smart\_home\_01}, ROS-Enclave Custody), and \texttt{Twin-2K-500} sovereign human \texttt{pid=1} ($31$ blocks / $236$ questions for \texttt{twin2k\_pid\_1}, ROS-Enclave Custody).

\noindent\textbf{How to read Figure~\ref{fig:edint-workspaces}.} \textbf{Panel~A} traces the four-stage single-subject cognitive funnel on a log scale: explicit \texttt{subject\_id} resolution collapses thousands of longitudinal rows into \textbf{1} materialised Stage~6 \texttt{DTBrain} per entity (in contrast to the $2{,}058$ multi-subject twins materialised for the $2{,}058$-participant \texttt{Twin-2K-500} cohort in Figure~\ref{fig:dt1-edint}). \textbf{Panel~B} reports the resulting \texttt{Obs}-side \texttt{CBN} node/edge counts, bounded moralized treewidths ($\text{tw} \le 4$, all passing complexity checks), and live interventional edge-cut verification.

\subsection{Live-Engine Evaluation Harness}
\label{sec:expdesign-harness}

To evaluate this architecture without mocks, the evaluation harness executes directly over HTTPS against the live Digital Twin Service and \texttt{EDInt} deployment at \texttt{https://eidolonai.co.uk}, paired with the Glass-Wall Enclave Store and Epistemic Privacy Functor modules. Independent server-side attestation corroborated against live HTTPS server access logs, database telemetry, and enclave snapshots with SHA-256-verified outputs confirms all $114/114$ HTTP claims against $2{,}707$ server log lines, $209$ PostgreSQL window rows, and $2{,}244$ enclave rows ($5{,}668{,}368\text{ B}$) with a $0.00\%$ error rate (\texttt{PASS}, $6/6$ checks, \texttt{receipt\_sha256=ce65d859aef0313e}). We evaluate across all $N=2{,}058$ overlapping \texttt{Twin-2K-500}~\cite{toubia2025twin2k500} participants and two complementary public benchmarks: the \textbf{UCI AI4I 2020 Predictive Maintenance} dataset~\cite{matzka2020ai4i} ($N=10{,}000$, $0\%$ PII, tightly coupled) and the \textbf{UCI Appliances Energy Prediction} dataset~\cite{candanedo2017appliances} ($N=19{,}735$, $50\%$ PII, semi-coupled). Triad enclave persistence is exercised on bounded samples ($250$ and $50$ records), complementing the full-cohort $2{,}058$-twin custody benchmark and three full single-subject \texttt{EDInt}-onboarded workspaces. The harness executes five experimental suites:
\begin{enumerate}
\item \textbf{Five-Input \texttt{EDInt} Stages~1--7 \& Local Cleanroom DP Check (RQ1, RQ3):} We supply all five explicit \texttt{EDInt} inputs (Table~\ref{tab:dt1_inputs}) for \texttt{Twin-2K-500} ($N=2{,}058$ participant rows). We then run Stages~1--7 against the live \texttt{https://eidolonai.co.uk} Digital Twin Service and execute a local Cleanroom Differential Privacy check ($\varepsilon = 1.0$) on both $N=200$ and full $N=2{,}058$ batches.
\item \textbf{Glass-Wall Enclave Store Dual-Mode Custody \& Comparators (RQ2):} We issue $N=20$ empty-consent probes and $N=20$ cryptographic tamper probes (plaintext injection, ciphertext bit-flip, offline page-HMAC corruption). We compare against (a) a plaintext SQLite comparator and (b) an encrypted-at-rest-without-consent comparator. We also benchmark per-twin and $N=2{,}058$ cohort storage and latency for ROS-Enclave Custody vs.\ Zero-Raw-Retention Custody ($\mathrm{ROS} \equiv \mathrm{Obs}_{\mathrm{ts}}$).
\item \textbf{Passport Unsealing, Revocation \& Guarded \texttt{DTQL} Operators (RQ2):} We verify RFC 6238 TOTP MFA, passport signature/tamper/CRL revocation checks, and fail-closed refusal without a passport. We then test live Break-Glass Passport reasoning (\texttt{HTTP 200} valid vs.\ \texttt{HTTP 403} tampered/revoked/expired/peer) and sanitised Temporal, Spatial, and Object-Identity \texttt{DTQL} operator projections over sealed $\mathcal{G}_{\mathcal{H}}$ episodes.
\item \textbf{Single-Pass \texttt{EPM} Commutative Square, Triage, \texttt{Mneme} \& Linkage Attack (RQ1, RQ3):} We benchmark the full-cohort ($N=2{,}058$) single-pass Epistemic Privacy Functor ($H_0 \to H_2$) against the legacy two-pass adapter ($1{:}3$ ROS-Enclave expansion and $1{:}5$ Zero-Raw-Retention expansion, $\Delta_{\mathrm{comm}} = 0$, $0\text{ B}$ PII egress to $\mathrm{Lift}_{\mathcal{L}}$). We also run adversarial TF-IDF linkability and deterministic quasi-identifier equivalence-class linkage attacks. Finally, we test $4$-wave longitudinal \texttt{Mneme} deduplication, $8$-episode contradictory \texttt{Mneme} revision ($\pi=\pm 1$), $N=30$ Provenance \& \texttt{Lethe} Gate blocks, $N=5$ live \texttt{Twin-2K-500} \texttt{HTTP 403} mind-peeping probes plus $N=6$ \texttt{DTQL} peer-twin \texttt{HTTP 403} probes, $O(1)$ monthly vault sharding, GDPR erasure shredding, and Five-Hemisphere Triage safety ($0$ hemisphere/faculty calls on refused queries).
\item \textbf{Blind-to-\texttt{ROS} Rule-Base Construction, 4-Stage Cascade, and Live \texttt{DTQL} Verification (RQ1--RQ3):} We construct three domain rule packs ($\mathcal{R}_{\mathrm{ind}}, \mathcal{R}_{\mathrm{hvac}}, \mathcal{R}_{\mathrm{hum}} \in H_4$) strictly blind to $H_0$ and $H_1$ from exogenous standards and laws. We trace end-to-end 4-stage inter-hemisphere cognitive cascades ($R \hookrightarrow H_0 \xrightarrow{1_{\mathrm{BG}} \times 1_{\Pi,\Lambda_{\mathcal{L}}}} (H_1(\sigma_{H_1}), H_2) \overset{H_4}{\longleftrightarrow} (H_2, H_3)$) on verbatim public-dataset records. We then execute all seven \texttt{DTQL} verbs (\texttt{ASSERT}, \texttt{ASK}, \texttt{INFER}, \texttt{DETERMINE}, \texttt{TRACE}, \texttt{BACKUP}, \texttt{RESTORE}) plus Five-Hemisphere Triage probes against the live \texttt{DTS} engine.
\end{enumerate}

Table~\ref{tab:dt1_inputs} lists the exact five inputs supplied to \texttt{EDInt} for the full-cohort \texttt{Twin-2K-500} run, showing how a standard relational survey table maps onto a governed Digital Twin workspace without custom glue code.

\begin{table}[htbp]
\centering
\scriptsize
\caption{Five Explicit \texttt{EDInt} Inputs wrt \texttt{Twin-2K-500} ($N=2{,}058$ Overlapping Participants).}
\label{tab:dt1_inputs}
\begin{tabularx}{\textwidth}{@{}llL@{}}
\toprule
Input \# & Artefact / Schema & Measured Specification \& Data Metrics \\
\midrule
1 & \texttt{Twin-2K-500} Corpus & $N=2{,}058$ complete participants; Wave~1--3 CSV $20{,}607.4\text{ KB}$, Wave~4 CSV $4{,}617.6\text{ KB}$; demographic quasi-IDs and policy items \\
2 & Relational Survey Schema & $9$ columns (\texttt{twin2k\_surveys}: \texttt{participant\_id} sentinel PII key, quasi-IDs, policy score/status, Wave~4 stance, channel tag) \\
3 & OMG BPMN~2.0 Lifecycle & $4$ survey-ingestion tasks ($6$ total BPMN elements) parsed via the process adapter \\
4 & Combined Ontology Lens & \texttt{enterprise\_general} ($\mathcal{O}_{\mathrm{ent}}$) $\cup$ \texttt{ont\_dt1\_twin2k\_privacy} ($1$ DB class) \\
5 & Statutory / IRB Policy & $4$-clause \texttt{Nomos} policy (SLA, PII boundary, $k \ge 5$ OLAP, Break-Glass Passport custody; $4$ compiled rules) sealed on \texttt{https://eidolonai.co.uk} \\
\bottomrule
\end{tabularx}
\end{table}

\section{Results and Visual Analytics}
\label{sec:results}

\subsection{Theory-to-Experiment Verification Matrix}
\label{sec:results-matrix}
Table~\ref{tab:dt1_theory_exp} links every formal Definition, Theorem, Proposition, and Algebraic Law from Sections~3--4 directly to its live empirical instantiation and measured outcome. Each theoretical guarantee is thus paired with a reproducible system test.

\begin{table}[htbp]
\centering
\scriptsize
\caption{1-to-1 Theory-to-Experiment Verification Matrix Linking Formal Claims to Live Measurements.}
\label{tab:dt1_theory_exp}
\begin{tabularx}{\textwidth}{@{}>{\raggedright\arraybackslash}p{3.4cm}>{\raggedright\arraybackslash}p{2.3cm}>{\raggedright\arraybackslash}p{3.8cm}L@{}}
\toprule
Formal Claim & Section / Basis & Experimental Instantiation & Verified Live Outcome \\
\midrule
Definition~2 (Guarded Subset $\mathcal{G}_{\mathcal{H}}$) & \S3.4 (Formal Def.) & ROS-Enclave ($\sigma_{H_1}=\mathrm{active}$) vs.\ Zero-Raw-Retention ($\sigma_{H_1}=\mathrm{dormant}$) + $N=20$ probes & $20/20$ consent denials; $20/20$ tamper lockouts; dormant $H_1 = 0\text{ B}$ enclave \\
Theorem~1 (Passport \& CRL) & \S4.1 (Lean~4 + EUF-CMA) & Live Break-Glass Passport + CRL revocation + MFA & Valid \texttt{HTTP 200} ($1/1$); invalid/tampered/CRL/expired/peer \texttt{HTTP 403} ($5/5$) \\
Theorem~2 (Chain \& Page HMAC) & \S4.1 (Lean~4 + HMAC) & Offline byte/column mutation + GDPR shred & $20/20$ tamper lockouts; forensic chain intact ($10$ sampled audit logs); shred blocks decryption \\
Proposition~3 (Info Reduction) & \S4.1 (Lean~4 + DPI) & $N=2{,}058$ quasi-ID + TF-IDF linkability attacks & TF-IDF $1.0 \to 0.0005$ top-1 ($0.0024$ top-5); quasi-ID $k_{\min}: 1 \to 2{,}058$; top-1 $8.75\% \to 0.05\%$ ($0$ unique) \\
Commutative Square ($\Delta_{\mathrm{comm}}=0$) & \S3.2 (Lean~4 Equat.) & Single-pass \texttt{EPM} vs.\ legacy 2-pass adapter ($N=2{,}058$) & $\Delta_{\mathrm{comm}} = 0.0$; $1$ pass; $0\text{ B}$ PII to $\mathrm{Lift}_{\mathcal{L}}$ ($D_{\mathrm{abs}}=0.8768$, $\eta_{\mathrm{gw}}=2.850$) \\
$1{:}N$ Expansion \& \texttt{Mneme} & \S3.2 (Lean~4 Induct.) & $N=2{,}058$ \texttt{EPM} fan-out + 4-wave \& 8-step \texttt{Mneme} & $1{:}3$ ROS-Enclave ($6{,}174$) / $1{:}5$ Zero-Raw ($10{,}290$ \texttt{Obs}); 4-wave $0.50$ ($\ell=1.90$); 8-step AGM \\
Five-Hemisphere $\mathbf{A}_{\mathcal{H}}$ \& Triage Safety & \S4.2 (Lean~4 $5\times 5$ + Case Split) & Peer-twin \& third-party queries + mind-peep + server attestation & $18/25$ zeros in $\mathbf{A}_{\mathcal{H}}$; $5/5$ Twin-2K \& $6/6$ \texttt{DTQL} \texttt{HTTP 403}; $0$ hemisphere calls; Attestation $6/6$ \texttt{PASS} \\
Continuum Unification (Thm.~7) & \S4.2 (Lean~4 Case Split) & 3-regime triad ($N=31{,}793$) & $0\%$ PII $\implies 0\text{ B}$ enclave + direct actuation; $>0\%$ $\implies$ Glass Wall + no direct actuation \\
Blind-to-\texttt{ROS} Governance ($\mathcal{R}_{\mathcal{L}} \perp H_0, H_1$) & \S3.3 ($H_4$ \texttt{PRE}/\texttt{NRE}) & 3 exogenous rule packs ($23$ / $23$ / $18$ rules) & $254{,}344$ firings at $\$0$ LLM cost; $0$ rule duplication outside $H_4$ \\
4-Stage Inter-Hemisphere Cascade & \S3.1--\S3.4 & 3 full \texttt{EDInt} subjects on \texttt{eidolonai.co.uk} & $1{:}8$ / $1{:}8$ / $1{:}8$ fan-out; $0\text{ B}$ PII egress; $H_2$ \texttt{SELF} coherence $0.9809$--$0.9944$ \\
7-Verb \texttt{DTQL} \& Five-Hemisphere Triage & \S3.5 (\texttt{DTQL} Gate) & Live 7-verb suite + $6$ peer 403 probes + tamper & $7/7$ verbs live; $10/10$ backup parity ($0$ derived); \texttt{HTTP 403} peer refusal \\
\bottomrule
\end{tabularx}
\end{table}

\subsection{Full-Cohort \texttt{EDInt} Stages~1--7 and Cleanroom Differential Privacy}
\label{sec:results-edint}

\begin{figure}[htbp]
\centering
\includegraphics[width=0.98\textwidth]{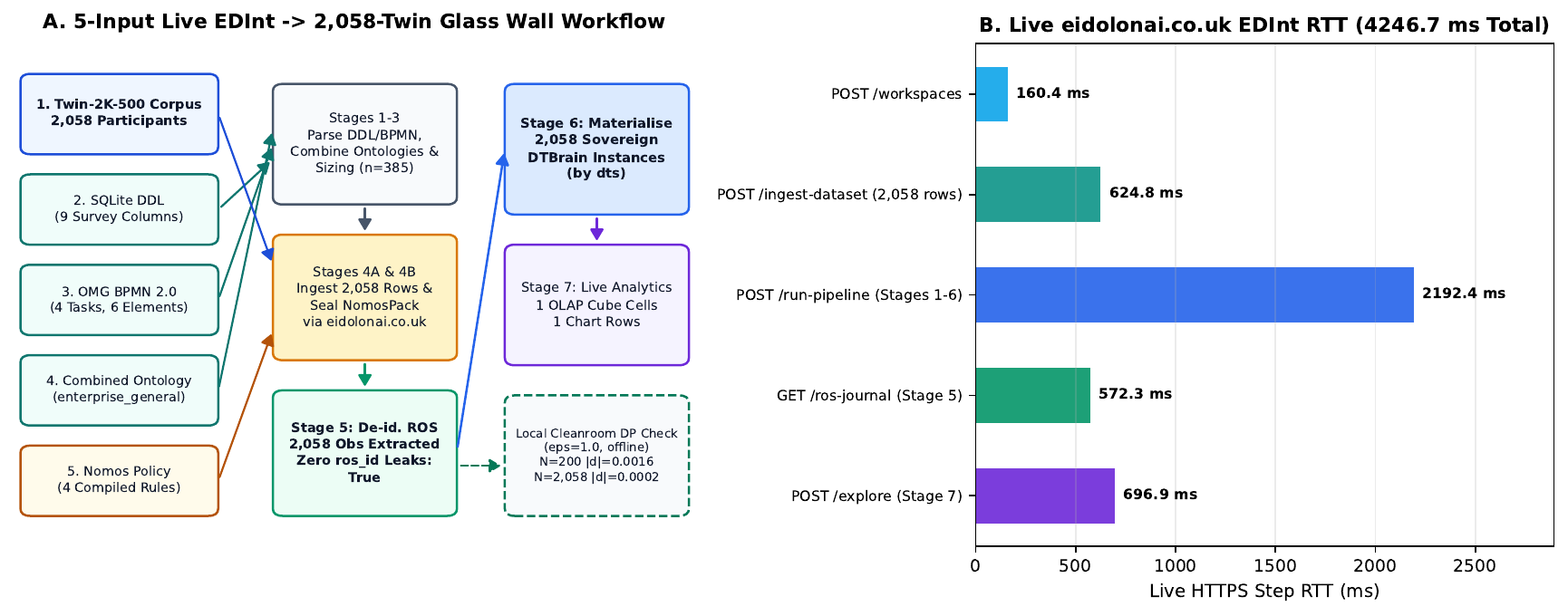}
\caption{End-to-end live \texttt{https://eidolonai.co.uk} \texttt{EDInt} seven-stage execution over $N=2{,}058$ \texttt{Twin-2K-500} participant rows (\texttt{ws-58d82fb522}). Panel~A traces inputs 2--4 through Stages~1--3 and inputs 1 and 5 through Stages~4A--4B into Stage~5 zero-\texttt{ros\_id}-leak abstraction, exact 1:1 cohort twin materialisation ($2{,}058$ twins), Stage~7 OLAP cube aggregation, and a separated offline Local Cleanroom DP check ($\varepsilon=1.0$). Panel~B reports live HTTPS step round-trip latencies ($4{,}246.7\text{ ms}$ pipeline sum).}
\label{fig:dt1-edint}
\end{figure}

Executing the five-input \texttt{EDInt} workflow over all $2{,}058$ real \texttt{Twin-2K-500} participant rows against \texttt{https://eidolonai.co.uk} (\texttt{ws-58d82fb522}) completes the five HTTP pipeline calls in $4{,}246.71\text{ ms}$ total ($4{,}656.69\text{ ms}$ full roundtrip including teardown; Table~\ref{tab:dt1_edint_stages} and Figure~\ref{fig:dt1-edint}). The pipeline materialises $2{,}058$ exact 1:1 sovereign twins alongside $1$ non-suppressed OLAP cube cell ($k \ge 5$) and $1$ chart row, with $0$ raw-ID leaks in Stage~5 (\texttt{zero\_ros\_id\_leaks=True}) while leaving $0.05\%$ residual quasi-identifier linkage (quantified below).

\begin{table}[htbp]
\centering
\scriptsize
\caption{Live \texttt{https://eidolonai.co.uk} \texttt{EDInt} Execution Telemetry ($N=2{,}058$ Real Rows, \texttt{ws-58d82fb522}) and Local Cleanroom $\varepsilon$-DP Check ($\varepsilon=1.0$).}
\label{tab:dt1_edint_stages}
\begin{tabularx}{\textwidth}{@{}lrrL@{}}
\toprule
Stage / Cleanroom Batch & Latency (ms) & Output Count / Size & Verified Security \& Output Invariant \\
\midrule
\texttt{POST /workspaces} (Stages~1--3 setup) & $160.371$ & $9$ cols, $4$ tasks, $n=385$ & Combined ontology (\texttt{enterprise\_general}); $4$ \texttt{Nomos} rules \\
\texttt{POST /ingest-dataset} (Stage~4A) & $624.777$ & $2{,}058$ rows & Exact 1:1 participant-grain ingestion (\texttt{twin2k\_surveys}) \\
\texttt{POST /run-pipeline} (Stages~1--6) & $2{,}192.352$ & $2{,}058$ \texttt{Obs}, $2{,}058$ twins & Sealed \texttt{Nomos} pack; $0$ raw-ID leaks; materialised by \texttt{dts} \\
\texttt{GET /ros-journal} (Stage~5 verify) & $572.260$ & $2{,}058$ entries ($200$ sample) & \texttt{zero\_ros\_id\_leaks=True}; de-identified observations only \\
\texttt{POST /explore} (Stage~7 OLAP Cube) & $696.945$ & $1$ cube cell, $1$ chart row & $k$-anonymity ($k \ge 5$) enforced; $4{,}246.71\text{ ms}$ pipeline sum \\
Local Cleanroom $\varepsilon$-DP ($N=200$ / $N=2{,}058$) & --- & $0.5600 \to 0.5616$ / $0.6132 \to 0.6134$ & Offline batch $\varepsilon=1.0$ check; $|\Delta| = 0.001635 \to 0.000159$ \\
\bottomrule
\end{tabularx}
\end{table}

\noindent\textbf{How to read Figure~\ref{fig:dt1-edint}.} This figure asks how fast a real survey database with participant identifiers can be turned into $2{,}058$ privacy-safe twins over live HTTPS. In \textbf{Panel~A}, the SQLite DDL, OMG BPMN~2.0, and Combined Ontology inputs enter Stages~1--3 (sizing $n=385$), while the \texttt{Twin-2K-500} corpus and \texttt{Nomos} policy enter Stages~4A--4B, feeding Stage~5 observation extraction with \texttt{zero\_ros\_id\_leaks=True}. That produces $2{,}058$ twins (Stage~6) and $1$ OLAP cube cell (Stage~7) on \texttt{eidolonai.co.uk}, alongside a separated dashed offline Local Cleanroom DP check whose noise error shrinks tenfold from $N=200$ ($|\Delta|=0.0016$) to $N=2{,}058$ ($|\Delta|=0.0002$). In \textbf{Panel~B}, the horizontal bars report the measured HTTPS step latencies summing to $4{,}246.7\text{ ms}$.

\subsection{Dual-Mode Custody, Single-Pass \texttt{EPM}, Live Security Probes, and Linkage Reduction}
\label{sec:results-security}

\begin{figure}[htbp]
\centering
\includegraphics[width=0.98\textwidth]{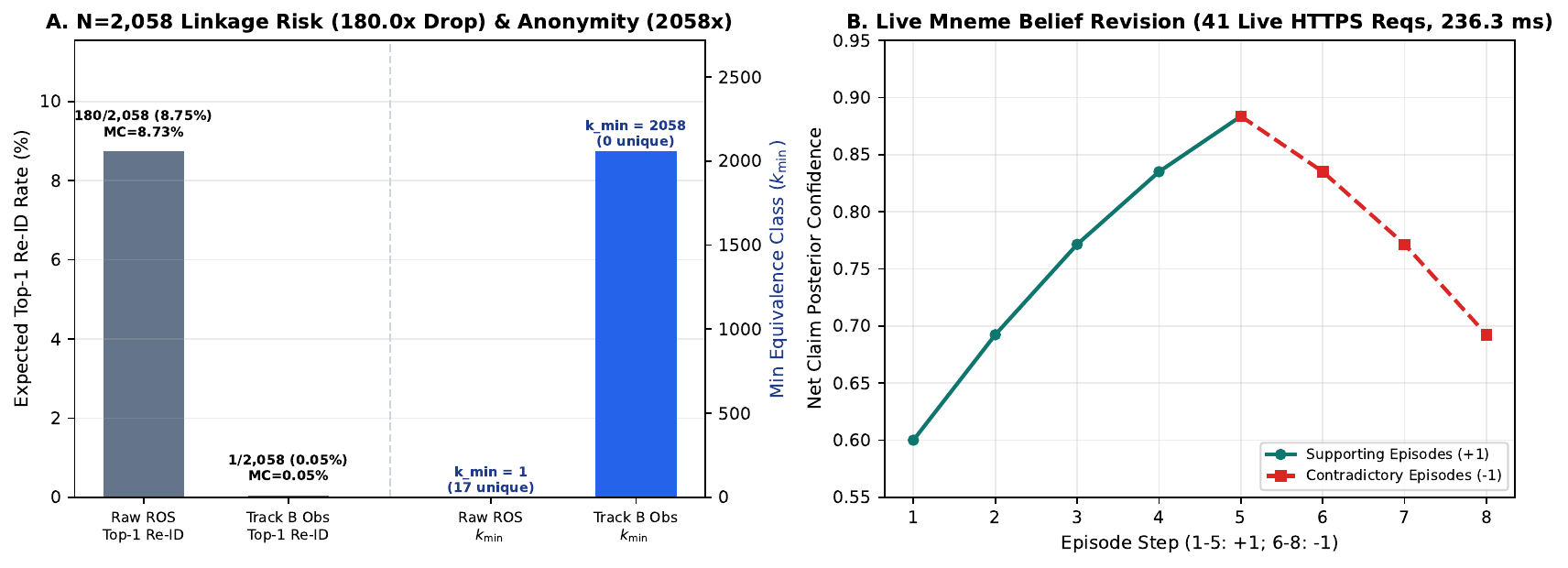}
\caption{Panel~A: Full-cohort ($N=2{,}058$) linkage risk reduction ($8.75\% \to 0.05\%$ top-1, $180.0\times$ drop; $17 \to 0$ unique) and $k$-anonymity amplification ($k_{\min}: 1 \to 2{,}058$, $2{,}058\times$), complementing the $100\%$ live security gate enforcement in Table~\ref{tab:dt1_guarded_metrics}. Panel~B: Live \texttt{Mneme} non-monotonic belief revision across $41$ live HTTPS requests on \texttt{https://eidolonai.co.uk} ($236.3\text{ ms}$ mean RTT; steps $1$--$5$ supporting $\pi=+1$, steps $6$--$8$ contradictory $\pi=-1$).}
\label{fig:dt1-live}
\end{figure}

Table~\ref{tab:dt1_guarded_metrics} and Figure~\ref{fig:dt1-live} report the live Glass-Wall Enclave Store probes, dual-mode custody footprint, and single-pass \texttt{EPM} commutative-square telemetry. They also cover passport-gated \texttt{DTQL} operator sanitisation, \texttt{Mneme} revision, and full-cohort ($N=2{,}058$) linkage attacks.

\begin{table}[htbp]
\centering
\scriptsize
\caption{Glass-Wall Enclave vs.\ Zero-Raw-Retention Custody, Single-Pass \texttt{EPM}, Comparators, and \texttt{DTQL} Operator Telemetry.}
\label{tab:dt1_guarded_metrics}
\begin{tabularx}{\textwidth}{@{}llL@{}}
\toprule
Subsystem / Custody Mode & Measured Metric & Verified Result \\
\midrule
ROS-Enclave Custody (\texttt{full\_ros\_enclave}) & Storage \& Latency & $1{,}001.95\text{ B/twin}$ encrypted ($317.65\text{ B}$ raw; $2{,}013.68\text{ KB}$ cohort); $1.118\text{ ms/twin}$ append; $24.125\text{ ms}$ unseal \\
Zero-Raw-Retention (\texttt{ros\_eq\_obs\_public}) & Enclave Overhead & $0\text{ B/twin}$ extra raw \texttt{ROS} storage ($0.0\text{ KB}$ cohort); $10{,}290$ non-PII \texttt{Obs}; $0\text{ B}$ PII to $\mathrm{Lift}_{\mathcal{L}}$ \\
Single-Pass \texttt{EPM} ($N=2{,}058$) & Square \& Fan-out & $1$ pass ($0\text{ B}$ PII to $\mathrm{Lift}_{\mathcal{L}}$ vs.\ $766{,}837\text{ B}$ legacy); $1{:}3$ ($6{,}174$ \texttt{Obs} ROS-Enclave); $\Delta_{\mathrm{comm}}=0.0$; $D_{\mathrm{abs}}=0.8768$; $\eta_{\mathrm{gw}}=2.850$ \\
Glass-Wall Enclave Security ($N=20$) & Consent \& Tamper & \textbf{20/20} consent denials ($[0.8389, 1.0]$) \& \textbf{20/20} tamper lockouts ($[0.8389, 1.0]$) \\
Plaintext \& Enc.-No-Consent Comparators & Consent \& Tamper & \textbf{0/20} consent denials \& \textbf{0/20} page-HMAC lockouts ($14/20$ detections without lockout) \\
Break-Glass Passport + \texttt{DTQL} Operators & HTTP \& Sanitisation & \texttt{HTTP 200} valid ($1/1$), \texttt{HTTP 403} probes ($5/5$); $28$ Allen, $1$ spatial, $1$ object-ID class ($100\%$ sanitised) \\
\bottomrule
\end{tabularx}
\end{table}

\begin{itemize}
\item \textbf{Live Digital Twin Service, Triage, Vaults \& Lifecycle:} Against \texttt{https://eidolonai.co.uk}, the core security and \texttt{Mneme} suite issued \textbf{41} live HTTPS requests (\textbf{20} \texttt{HTTP 200}, \textbf{11} \texttt{HTTP 201}, \textbf{10} \texttt{HTTP 403}) at $236.31\text{ ms}$ mean latency ($10$ sampled audit log entries), alongside \textbf{14} triad requests ($178.80\text{ ms}$) and \textbf{50} worked-example/\texttt{DTQL} requests ($698.64\text{ ms}$); independent remote server attestation corroborated against live HTTPS server access logs, database telemetry, and enclave snapshots with SHA-256-verified outputs confirms all \textbf{114/114} HTTP claims (\texttt{PASS}, $6/6$ checks, $0.00\%$ error rate, \texttt{receipt\_sha256=ce65d859aef0313e}). All \textbf{5/5} \texttt{Twin-2K-500} mind-peeping probes ($[0.5655, 1.0]$) and \textbf{6/6} \texttt{DTQL} peer-twin probes returned \texttt{HTTP 403}, and the Provenance \& \texttt{Lethe} Gate blocked \textbf{30/30} non-\texttt{ROS} probes ($[0.8865, 1.0]$). Five-Hemisphere Triage vetoed peer-twin and unauthorised third-party queries with \textbf{0} hemisphere/faculty calls. The Temporal Monthly Vault Router isolated $10$ distinct per-tenant-month vaults. CRL revocation flipped passport validity (valid before revocation, blocked after), and GDPR erasure shredding blocked decryption while keeping the forensic audit chain $100\%$ intact.
\item \textbf{Longitudinal \& Adversarial \texttt{Mneme} Revision:} Over $4$-wave longitudinal \texttt{Mneme} deduplication, $4$ PII-bearing observations collapse to $2$ canonical non-PII claims ($\text{collapse ratio} = 0.50$, $D_{\mathrm{card}} = 0.50$, aggregated log-odds $1.90$). In the $8$-step adversarial revision test, $k=1\ldots 5$ supporting episodes lift confidence monotonically $0.6000 \to 0.8836$. Conversely, $k=6\ldots 8$ contradictory episodes ($\pi=-1$) contract confidence non-monotonically $0.8351 \to 0.7714 \to 0.6923$.
\item \textbf{Full-Cohort Quasi-Identifier \& TF-IDF Linkability Attacks ($N=2{,}058$ \texttt{Twin-2K-500}):} Under TF-IDF adversarial matching, raw \texttt{ROS} suffers \textbf{100\%} top-1 and top-5 linkability ($1.0 \to 1.0$). De-identified non-PII \texttt{Obs} cut TF-IDF linkability to \textbf{0.0486\%} top-1 ($0.000486$) and \textbf{0.243\%} top-5 ($0.00243$) by mapping records onto coarse closed-world predicates ($5$ non-PII attributes per participant). Under deterministic quasi-identifier matching (region, age bracket, education, gender), raw \texttt{ROS} exhibits $k_{\min} = 1$ ($97$ unique quasi-IDs) and \textbf{180/2,058} top-1 linkage (\textbf{8.75\%}, Monte Carlo $8.73\%$, 95\% CI $[0.0760, 0.1005]$; $17$ unique subjects). Stage~5 non-PII \texttt{Obs} eliminate unique re-identification to \textbf{0/2,058} (\textbf{0.0\%}) and cut top-1 linkage $180.0\times$ to \textbf{1/2,058} (\textbf{0.05\%}, Monte Carlo $0.05\%$, 95\% CI $[0.0001, 0.0027]$, $k_{\min} = 2{,}058$). \textit{In plain terms:} Every released record now shares its demographic profile with all $2{,}057$ other cohort participants ($k_{\min}=2{,}058$), eliminating unique identification entirely.
\end{itemize}

\noindent\textbf{How to read Figure~\ref{fig:dt1-live}.} \textbf{Panel~A} contrasts raw \texttt{ROS} against Stage~5 Track~B \texttt{Obs} over all $2{,}058$ \texttt{Twin-2K-500} participants: stripping quasi-identifiers cuts top-1 re-identification $180.0\times$ from $180$ ($8.75\%$) to $1$ ($0.05\%$) while raising the minimum equivalence class $k_{\min}$ from $1$ ($17$ unique subjects) to $2{,}058$ ($0$ unique links), complementing the $100\%$ consent, tamper, provenance, and mind-peeping gate results in Table~\ref{tab:dt1_guarded_metrics}. \textbf{Panel~B} shows \texttt{Mneme} revising belief confidence up during supporting episodes ($1$--$5$) and down during contradictory episodes ($6$--$8$).

\subsection{Cross-Domain Three-Regime Triad Evaluation (\{Human, Non-Human\} Continuum)}
\label{sec:results-triad}

\begin{figure}[htbp]
\centering
\includegraphics[width=0.98\textwidth]{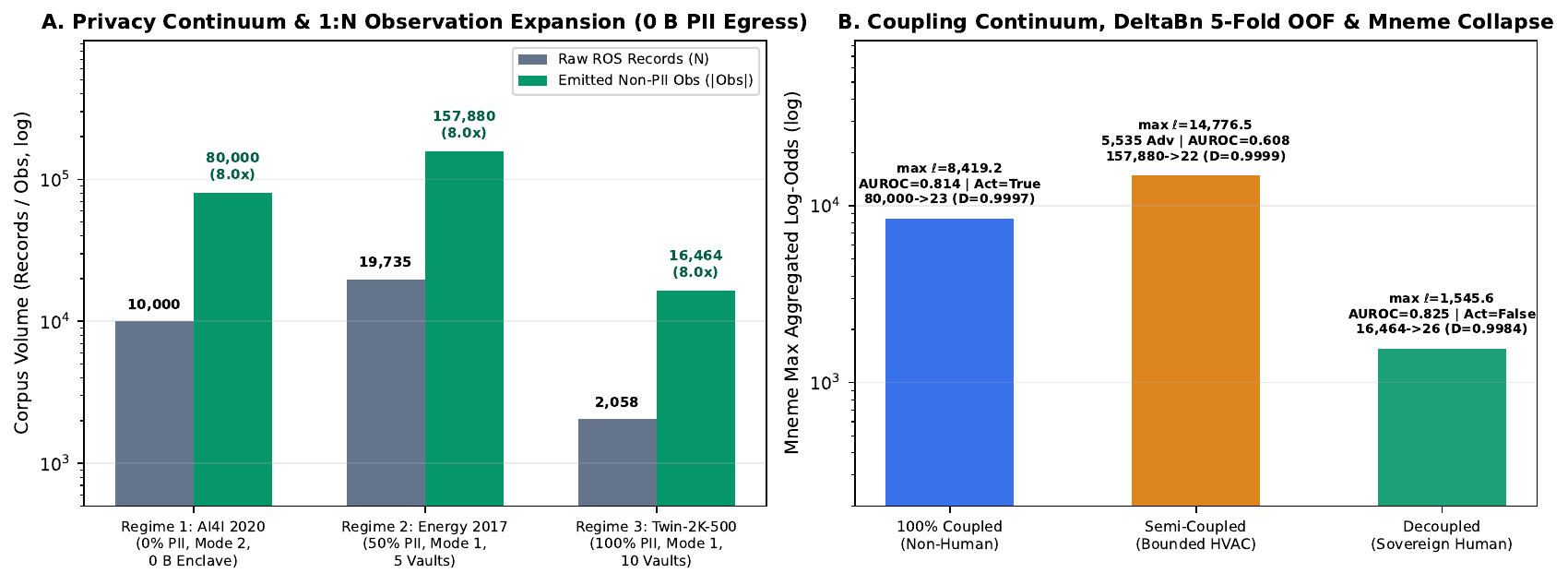}
\caption{Three-regime cross-domain triad across the $\{ \text{human}, \text{non-human} \}$ privacy and coupling continua: (A) corpus volume and $1\,\mathrm{ROS}:N\,\mathrm{Obs}$ expansion across \texttt{AI4I 2020}, \texttt{Appliances Energy 2017}, and \texttt{Twin-2K-500} ($8.0\times$ across all three, $0\text{ B}$ PII egress); (B) coupling-mediated actuation, 5-fold out-of-fold \texttt{DeltaBn} AUROC ($0.814$, $0.608$, $0.825$), and unclamped full-corpus \texttt{Mneme} deduplication collapse.}
\label{fig:dt1-triad}
\end{figure}

To validate Theorem~7, we evaluate three public benchmark regimes totalling $N = 31{,}793$ records (Table~\ref{tab:dt1_triad} and Figure~\ref{fig:dt1-triad}). Forward-chaining $H_0 \xrightarrow{\mathrm{PRE}(\mathcal{R}_{\mathcal{L}}) \in H_4} H_2$ emits $254{,}344$ observations ($80{,}000 + 157{,}880 + 16{,}464$) at $8.0\times$ per-record expansion per regime ($2\times$--$3\times$ across all $9/9$ channels). Across every regime, PII egress to $\mathrm{Lift}_{\mathcal{L}}$ is $0\text{ B}$ and $\Delta_{\mathrm{comm}} = 0.0$. This demonstrates that the exact same observation-rooted architecture spans non-human and human subjects without bespoke engines.

All three regimes use a \textbf{deterministic closed-world Production Rule Engine (\texttt{PRE}) lifter} ($\mathcal{R}_{\mathcal{L}} \perp \mathrm{ROS}$), so $\Delta_{\mathrm{comm}} = 0$ holds algebraically by construction at $\$0$ LLM cost. Evaluating stochastic LLM-based lifters where non-deterministic paraphrasing could induce $\Delta_{\mathrm{comm}} > 0$ is left to future work. Full-corpus observation extraction, \texttt{Mneme} deduplication, \texttt{KG}, \texttt{BN}, \texttt{SELF} analytics, and linkability benchmarks run over all $N$ corpus records ($10{,}000$ / $19{,}735$ / $2{,}058$). Encrypted Glass-Wall Enclave persistence in the triad run is exercised on bounded enclave samples: $250$ records writing $57{,}526\text{ B}$ into $5$ monthly vaults for \texttt{Appliances Energy 2017}; $50$ records with $923{,}993\text{ B}$ projected across the cohort for \texttt{Twin-2K-500}; and $0$ for \texttt{AI4I 2020} Zero-Raw-Retention Custody. These samples complement the full-cohort $2{,}058$-twin custody benchmark in Section~\ref{sec:results-security}. Here, $D_{\mathrm{abs}}$ measures the fraction of raw attributes abstracted into coarse categories, and $D_{\mathrm{card}}$ measures how strongly \texttt{Mneme} collapses repeated observations into unique claims ($1 - |\text{unique}|/|\text{total}|$).

\begin{itemize}
\item \textbf{Regime~1 — Non-Human Coupled Industrial Twin (\texttt{AI4I 2020}~\cite{matzka2020ai4i}, $N=10{,}000$, $0\%$ PII):} Machine telemetry fires $23$ standards-derived \texttt{PRE} rules to emit $80{,}000$ non-PII observations ($8.0\times$) under Zero-Raw-Retention Custody ($\mathrm{ROS} \equiv \mathrm{Obs}_{\mathrm{ts}}$) with $0\text{ B}$ enclave storage and direct closed-loop actuation enabled. Full-corpus \texttt{Mneme} deduplication collapses $80{,}000 \to 23$ unique claims ($D_{\mathrm{card}}=0.9997$, max frequency $k=9{,}905$, mean $k=3{,}478.3$, log-odds $26.35$--$8{,}419.25$). Five-fold out-of-fold \texttt{DeltaBn} evaluation across $5$ \texttt{BN} nodes yields $\mathrm{AUROC}=0.8142$, Brier $0.0091$, ECE $0.0013$, accuracy $0.9904$, and $0.0819\text{ ms}$ variable-elimination (VE) inference, while vetoed peer queries make $0$ faculty calls.
\item \textbf{Regime~2 — Semi-Coupled Smart-Home HVAC Twin (\texttt{Appliances Energy 2017}~\cite{candanedo2017appliances}, $N=19{,}735$, $50\%$ PII):} Five monthly vaults (\texttt{2016-01} to \texttt{2016-05}) isolate the enclave sample under ROS-Enclave Custody ($D_{\mathrm{abs}}=0.7500$, $D_{\mathrm{slot}}=0.3333$). Firing $23$ standards-derived \texttt{PRE} rules emits $157{,}880$ non-PII observations ($8.0\times$) across all $19{,}735$ intervals. Normalized token linkability ($N=1{,}500$) drops from $1.0$ top-1 ($1.0$ top-5) on raw \texttt{ROS} to $0.0707$ top-1 ($0.2827$ top-5) on non-PII \texttt{Obs}. Semi-coupled mediation emits $5{,}535$ bounded advisory proposals ($28.05\%$) with $0$ unilateral human overrides and direct actuation blocked. Full-corpus \texttt{Mneme} deduplication collapses $157{,}880 \to 22$ unique claims ($D_{\mathrm{card}}=0.9999$, max $k=19{,}702$, mean $k=7{,}176.4$, log-odds $24.75$--$14{,}776.5$). Five-fold out-of-fold \texttt{DeltaBn} evaluation ($4$ \texttt{BN} nodes) yields $\mathrm{AUROC}=0.6083$, Brier $0.1392$, ECE $0.0006$, accuracy $0.8239$, and $0.0608\text{ ms}$ VE inference, while refused queries make $0$ faculty calls.
\item \textbf{Regime~3 — Decoupled Sovereign Human Twin (\texttt{Twin-2K-500}~\cite{toubia2025twin2k500}, $N=2{,}058$, $100\%$ PII):} Ten monthly vaults seal personal \texttt{ROS} inside the ROS-Enclave Glass Wall ($D_{\mathrm{abs}}=0.9339$, $D_{\mathrm{slot}}=0.3333$ under $\mathcal{L}_{\mathrm{hum}}$). Firing $18$ standards- and law-derived \texttt{PRE} rules emits $16{,}464$ non-PII observations ($8.0\times$) with direct actuation structurally prohibited. Normalized token linkability drops from $1.0 \to 0.4636$ top-1 ($1.0 \to 0.8173$ top-5), while attribute-bucket linkability drops from $105$ buckets ($5.10\%$ expected top-1) to $55$ buckets ($2.67\%$ expected top-1). Full-corpus \texttt{Mneme} collapses $16{,}464 \to 26$ unique claims ($D_{\mathrm{card}}=0.9984$, max $k=1{,}932$, mean $k=633.2$, log-odds $12.8$--$1{,}545.6$). Five-fold out-of-fold \texttt{DeltaBn} evaluation ($4$ \texttt{BN} nodes) yields $\mathrm{AUROC}=0.8247$, Brier $0.1468$, ECE $0.0034$, accuracy $0.7988$, and $0.0554\text{ ms}$ VE inference.
\end{itemize}

\begin{table}[htbp]
\centering
\scriptsize
\caption{Cross-Domain Three-Regime Triad Evaluation Across the $\{ \text{Human}, \text{Non-Human} \}$ Privacy \& Coupling Continua ($N=31{,}793$).}
\label{tab:dt1_triad}
\begin{tabularx}{\textwidth}{@{}lllLL@{}}
\toprule
Regime (Dataset) & PII / Custody & Coupling & Key Privacy, \texttt{DeltaBn} OOF \& Abstraction & Actuation \& Full-Corpus \texttt{Mneme} \\
\midrule
1: \texttt{AI4I 2020} ($N=10{,}000$) & $0\%$ / Zero-Raw & Coupled & $0\text{ B}$ enclave; $\Delta_{\mathrm{comm}}=0.0$; $80{,}000$ \texttt{Obs}; AUROC $0.8142$ & Direct actuation ON; $80{,}000\to 23$ ($D_{\mathrm{card}}=0.9997$, $\ell=8{,}419.25$) \\
2: \texttt{Appliances} ($N=19{,}735$) & $50\%$ / Enclave & Semi-coupled & $D_{\mathrm{abs}}=0.7500$; token $1.0\to 0.0707$; $5$ vaults; AUROC $0.6083$ & Direct actuation OFF; $5{,}535$ advisories; $157{,}880\to 22$ ($D_{\mathrm{card}}=0.9999$, $\ell=14{,}776.5$) \\
3: \texttt{Twin-2K-500} ($N=2{,}058$) & $100\%$ / Enclave & Decoupled & $D_{\mathrm{abs}}=0.9339$; token $1.0\to 0.4636$; $10$ vaults; AUROC $0.8247$ & Direct actuation OFF; $0$ refused calls; $16{,}464\to 26$ ($D_{\mathrm{card}}=0.9984$, $\ell=1{,}545.6$) \\
\bottomrule
\end{tabularx}
\end{table}

\noindent\textbf{How to read Figure~\ref{fig:dt1-triad}.} \textbf{Panel~A} contrasts raw \texttt{ROS} records against emitted non-PII \texttt{Obs} across the $0\% \to 100\%$ privacy continuum: \texttt{AI4I 2020} ($10{,}000 \to 80{,}000$, $8.0\times$ under Zero-Raw-Retention Custody with $0\text{ B}$ enclave), \texttt{Appliances Energy 2017} ($19{,}735 \to 157{,}880$, $8.0\times$ under ROS-Enclave Custody with $5$ vaults), and \texttt{Twin-2K-500} ($2{,}058 \to 16{,}464$, $8.0\times$ under ROS-Enclave Custody with $10$ vaults). \textbf{Panel~B} shows the orthogonal coupling continuum: direct actuation is permitted only for the tightly coupled non-human machine twin (\texttt{Act=True}), while semi-coupled advisory ($5{,}535$ advisories) and decoupled human twins block unilateral actuation (\texttt{Act=False}) and accumulate unclamped full-corpus \texttt{Mneme} evidence up to max log-odds $8{,}419.25$, $14{,}776.5$, and $1{,}545.6$ ($D_{\mathrm{card}} \ge 0.9984$) alongside 5-fold out-of-fold \texttt{DeltaBn} AUROC ($0.814$, $0.608$, $0.825$).

\paragraph{Derived \texttt{ROS} Channel Model Across the Triad ($9/9$ Channels Satisfying $|\mathrm{ROS}_c| < |\mathrm{Obs}_c|$).}
Across all three regimes, \texttt{EDInt} derives exactly three structured \texttt{ROS} channels per dataset ($9$ channels total; Table~\ref{tab:dt1_channels}). It partitions raw telemetry, household meter streams, and human survey/narrative records by cadence and PII sensitivity before any observation reaches $\mathrm{Lift}_{\mathcal{L}}$. Every one of the $9/9$ channels strictly satisfies the $1\,\mathrm{ROS} : N\,\mathrm{Obs}$ cardinality expansion law ($|\mathrm{ROS}_c| < |\mathrm{Obs}_c|$, $2\times$--$3\times$). In \texttt{AI4I 2020}, all three channels ($292{,}988\text{ B}$ total) are non-PII. In \texttt{Appliances Energy 2017} ($9{,}453{,}065\text{ B}$ total), indoor wireless sensor network ($72.03\%$) and energy M-Bus ($1.46\%$) channels are classified as PII because they reveal room occupancy and household schedules, whereas the outdoor meteorological channel ($26.51\%$) is non-PII. In \texttt{Twin-2K-500} ($236{,}280{,}628\text{ B}$ total), multi-wave persona responses ($97.08\%$), episodic narratives ($1.60\%$), and demographic quasi-identifiers ($1.32\%$) are $100\%$ PII behind the Glass Wall.

\begin{table}[htbp]
\centering
\scriptsize
\caption{Derived \texttt{ROS} Channel Model Across the Three-Regime Triad ($9/9$ Channels Strictly Satisfying $|\mathrm{ROS}_c| < |\mathrm{Obs}_c|$, $2\times$--$3\times$).}
\label{tab:dt1_channels}
\begin{tabularx}{\textwidth}{@{}llLrrrr@{}}
\toprule
Dataset & Conceptual Channel & Source Attributes & Records & UTF-8 Bytes (Share) & Cadence / PII & \texttt{Obs} Emitted \\
\midrule
\texttt{AI4I 2020} & Thermal (\texttt{ch\_ind\_thermal}) & Air \& process temp.\ (K) & $10{,}000$ & $108{,}130$ ($36.91\%$) & Per-cycle / Non-PII & $30{,}000$ ($3\times$) \\
\texttt{AI4I 2020} & Drive (\texttt{ch\_ind\_drivetrain}) & Rotational speed, torque & $10{,}000$ & $89{,}989$ ($30.71\%$) & Per-cycle / Non-PII & $30{,}000$ ($3\times$) \\
\texttt{AI4I 2020} & Wear (\texttt{ch\_ind\_wear\_strain}) & Type, tool wear, torque & $10{,}000$ & $94{,}869$ ($32.38\%$) & Per-cycle / Non-PII & $20{,}000$ ($2\times$) \\
\midrule
\texttt{Appliances} & Indoor (\texttt{ch\_hvac\_indoor\_wsn}) & 9-zone indoor temp.\ \& RH & $19{,}735$ & $6{,}808{,}575$ ($72.03\%$) & 10-min / PII & $59{,}205$ ($3\times$) \\
\texttt{Appliances} & M-Bus (\texttt{ch\_hvac\_energy\_mbus}) & Appliance Wh \& lights & $19{,}735$ & $138{,}145$ ($1.46\%$) & 10-min / PII & $39{,}470$ ($2\times$) \\
\texttt{Appliances} & Outdoor (\texttt{ch\_hvac\_outdoor\_met}) & Outdoor temp., press., wind & $19{,}735$ & $2{,}506{,}345$ ($26.51\%$) & 10-min / Non-PII & $59{,}205$ ($3\times$) \\
\midrule
\texttt{Twin-2K} & Demo (\texttt{ch\_hum\_demographics}) & Region, age, education & $2{,}058$ & $3{,}116{,}195$ ($1.32\%$) & Wave-1 / PII & $6{,}174$ ($3\times$) \\
\texttt{Twin-2K} & Survey (\texttt{ch\_hum\_survey\_waves}) & Persona JSON (waves 1--3) & $2{,}058$ & $229{,}384{,}445$ ($97.08\%$) & 4-wave / PII & $6{,}174$ ($3\times$) \\
\texttt{Twin-2K} & Text (\texttt{ch\_hum\_narrative\_text}) & Free text \& lexical breadth & $2{,}058$ & $3{,}779{,}988$ ($1.60\%$) & Episodic / PII & $4{,}116$ ($2\times$) \\
\bottomrule
\end{tabularx}
\end{table}

\paragraph{Formal Closed-World Domain Ontologies ($\mathcal{L}_{\mathrm{ind}}, \mathcal{L}_{\mathrm{hvac}}, \mathcal{L}_{\mathrm{hum}}$) and Standards-Derived \texttt{PRE} Rule Packs ($\mathcal{R}_{\mathcal{L}} \perp H_0, H_1$).}
Each regime plugs a distinct closed-world domain ontology and blind-to-$H_0/H_1$ \texttt{PRE} rule pack into Normative Governance Hemisphere $H_4$ (Table~\ref{tab:dt1_ontologies}). Candidly, the live harnesses execute lightweight closed-world ontology specifications and deterministic forward-chaining rules rather than external OWL description-logic reasoners, while aligning conceptually with \texttt{ISO 23247} \cite{iso23247_2021}, \texttt{W3C SOSA-SSN}, \texttt{ETSI SAREF}, \texttt{W3C DPV}, and \texttt{W3C PROV-O}. Every rule in $\mathcal{R}_{\mathcal{L}} \in H_4$ ($23$ in $\mathcal{L}_{\mathrm{ind}}$, $23$ in $\mathcal{L}_{\mathrm{hvac}}$, $18$ in $\mathcal{L}_{\mathrm{hum}}$) is derived strictly from external technical standards, public-health guidelines, or statutory regulations \cite{matzka2020ai4i,iso23247_2021,eu2023_1230,en16798_2019,ashrae55_2023,who2018housing,eu2024_1689,ienca2017towards} with zero per-record rules and zero dataset-fitted quantiles. Because predicates map continuous or free-text inputs onto coarse closed-world categories, literal raw values are purged before entering Public Cognition Hemisphere $H_2$.

\begin{table}[htbp]
\centering
\scriptsize
\caption{Plugged-In Closed-World Domain Ontologies ($\mathcal{L}_{\mathrm{ind}}, \mathcal{L}_{\mathrm{hvac}}, \mathcal{L}_{\mathrm{hum}}$) and Standards-Derived \texttt{PRE} Rule Packs ($\mathcal{R}_{\mathcal{L}} \perp \mathrm{ROS}$).}
\label{tab:dt1_ontologies}
\begin{tabularx}{\textwidth}{@{}>{\raggedright\arraybackslash}p{0.21\textwidth}>{\raggedright\arraybackslash}L>{\raggedright\arraybackslash}p{0.14\textwidth}>{\raggedright\arraybackslash}p{0.23\textwidth}@{}}
\toprule
Lens, Ontology Name \& Alignment & Atomic Predicates, Value Domains \& External Thresholds & PII Policy & Normative (\texttt{NRE}: Normative Reasoning Engine) \& \texttt{PRE} Governance \\
\midrule
$\mathcal{L}_{\mathrm{ind}}$: \textbf{Industrial Predictive-Maintenance Ontology} (\texttt{ISO 23247} / \texttt{W3C SOSA-SSN}; $8$ classes) & $8$ predicates: ambient/process temp.\ ($300\pm 2\text{ K}$, $310\pm 1\text{ K}$), $\Delta T$ gradient ($<8.6$/$>10.5\text{ K}$), spindle power ($3.5$--$9\text{ kW}$), speed, torque, overstrain ($\{11,12,13\}\text{k}$), tool wear ($100/200\text{ min}$). & $0\%$ PII (Zero-Raw-Retention public telemetry) & \textbf{NRE ($2$):} Zero peer-twin access; mandatory high-wear inspection. \textbf{PRE ($23$):} Matzka~\cite{matzka2020ai4i}, ISO~23247~\cite{iso23247_2021}, EU~2023/1230~\cite{eu2023_1230}. \\
\midrule
$\mathcal{L}_{\mathrm{hvac}}$: \textbf{Cyber-Physical Smart-Home Energy \& Occupancy Ontology} (\texttt{ETSI SAREF} / \texttt{W3C DPV}; $9$ classes) & $8$ predicates: indoor thermal ($<18/18\text{--}20/20\text{--}26/>26^\circ\text{C}$), humidity ($<30/30\text{--}65/>65\%$), ASHRAE~55 adaptive ($\le 3.5^\circ\text{C}$), load ($<60/60\text{--}120/\ge 120\text{ Wh}$), lighting cue, outdoor temp./pressure/Beaufort wind. & $\sim 50\%$ PII (indoor WSN + M-Bus PII; outdoor non-PII) & \textbf{NRE ($2$):} Human override dominates; mediator blocked without passport. \textbf{PRE ($23$):} EN~16798-1~\cite{en16798_2019}, ASHRAE~55~\cite{ashrae55_2023}, WHO~\cite{who2018housing}, WMO, EPBD/GDPR. \\
\midrule
$\mathcal{L}_{\mathrm{hum}}$: \textbf{Human Sovereign Cognitive \& Demographic Ontology} (\texttt{W3C DPV} / \texttt{W3C PROV-O}; $4$ classes) & $8$ predicates: US Census region ($5$), age ($5$), education ($4$); Toubia~\cite{toubia2025twin2k500} personality, cognitive, and economic engagement tiers ($3$ each); narrative length ($<250/600$) and lexical breadth ($<90/160$). & $100\%$ PII behind Glass Wall (ROS-Enclave, $0\text{ B}$ egress) & \textbf{NRE ($2$):} Zero Mind-Melding (\texttt{HTTP 403}); $0$ human actuation. \textbf{PRE ($18$):} US Census, GDPR, EU AI Act~\cite{eu2024_1689}, Ienca \& Andorno~\cite{ienca2017towards}. \\
\bottomrule
\end{tabularx}
\end{table}

\paragraph{Cross-Domain Homogeneous Five-Hemisphere ($H_0$--$H_4$) Analytics.}
Table~\ref{tab:dt1_faculties} reports the live five-hemisphere measurements across all three regimes. In Zero-Raw-Retention Custody (\texttt{AI4I 2020}), Private Cognition Hemisphere $H_1$ is dormant ($H_1=\varnothing$, $0$ counts). In ROS-Enclave Custody (\texttt{Appliances Energy 2017} and \texttt{Twin-2K-500}), $H_0$ and active $H_1$ hold all sealed raw records and private graphs ($149$ and $16{,}464$ private $\mathrm{KG}_{\mathrm{cl}}[\mathrm{ros}]$ triples). Across every regime, Normative Governance Hemisphere $H_4$ holds $2$ Normative rules and $23$/$23$/$18$ standards-derived \texttt{PRE} rules with \textbf{zero duplication outside $H_4$}, firing $80{,}000$, $157{,}880$, and $16{,}464$ times respectively. Inside Public Cognition Hemisphere $H_2$, full-corpus \texttt{Mneme} deduplication collapses $80{,}000 \to 23$, $157{,}880 \to 22$, and $16{,}464 \to 26$ $\mathrm{KG}[\mathrm{obs}]$ triples ($D_{\mathrm{card}} \ge 0.9984$) over $8$ predicates and $23$--$27$ unique entities. The Causal Bayesian Network (\texttt{CBN}) in $H_2$ reports unweighted mean marginal posteriors across queried domain nodes (\texttt{Mean Post.}) of $0.0721$, $0.1071$, and $0.6530$, peaking at $0.1869$ for \texttt{ambient\_temp\_band} (\texttt{AI4I 2020}), $0.2272$ for \texttt{lighting\_occupancy\_cue} (\texttt{Appliances}), and $0.7362$ for \texttt{attitude\_c} (\texttt{Twin-2K-500}). Notice that the $\mathrm{SELF}[\mathrm{ros}]$ ($H_1$) and $\mathrm{SELF}[\mathrm{obs}]$ ($H_2$) hash prefixes differ across hemispheres, confirming clean separation between private and public identity state.

\begin{table}[htbp]
\centering
\scriptsize
\caption{Live Homogeneous Five-Hemisphere ($H_0$--$H_4$) Analytics Across the Cross-Domain Triad (\texttt{Mean Post.} denotes the unweighted mean posterior across the target and parent \texttt{DeltaBn} query nodes in each regime).}
\label{tab:dt1_faculties}
\begin{tabularx}{\textwidth}{@{}lLLL@{}}
\toprule
Hemisphere / Metric & Regime~1: \texttt{AI4I 2020} ($H_1$ Dormant) & Regime~2: \texttt{Appliances} ($H_1$ Active) & Regime~3: \texttt{Twin-2K-500} ($H_1$ Active) \\
\midrule
\textbf{$H_0$ \& $H_1$ (Private):} \texttt{ROS} / PII \texttt{Obs} & $0$ / $0$ ($H_1=\varnothing$) & $19{,}735$ / $157{,}880$ ($250$ enclave) & $2{,}058$ / $16{,}464$ ($50$ enclave) \\
\textbf{$H_1$ (Private):} $\mathrm{KG}_{\mathrm{cl}}[\mathrm{ros}]$ / $\mathrm{SELF}[\mathrm{ros}]$ & $0$ / --- ($H_1=\varnothing$) & $149$ triples / \texttt{f5641605} & $16{,}464$ triples / \texttt{559aae67} \\
\midrule
\textbf{$H_4$ (Governance):} \texttt{NRE} / \texttt{PRE} / Duplication & $2$ / $23$ / \textbf{0} outside $H_4$ & $2$ / $23$ / \textbf{0} outside $H_4$ & $2$ / $18$ / \textbf{0} outside $H_4$ \\
\textbf{$H_4$ (Governance):} \texttt{PRE} Rule Firings & $80{,}000$ ($8.0\times$) & $157{,}880$ ($5{,}535$ advisories) & $16{,}464$ passport-routed \\
\midrule
\textbf{$H_2$ (Public):} $\mathrm{Obs}[\mathrm{obs}]$ / $\mathrm{KG}[\mathrm{obs}]$ Triples & $80{,}000$ / $23$ ($24$ ent., $8$ pred.) & $157{,}880$ / $22$ & $16{,}464$ / $26$ \\
\textbf{$H_2$ (Public):} $\mathrm{BN}[\mathrm{obs}]$ Nodes / Mean Post. & $5$ / $0.0721$ (AUROC $0.8142$) & $4$ / $0.1071$ (AUROC $0.6083$) & $4$ / $0.6530$ (AUROC $0.8247$) \\
\textbf{$H_2$ (Public):} $\mathrm{SELF}[\mathrm{obs}]$ Hash Prefix & \texttt{8de4adec} & --- & --- \\
\textbf{$H_2$ \texttt{Mneme}:} $D_{\mathrm{card}}$ / Max $k$ / Mean $k$ & $0.9997$ / $9{,}905$ / $3{,}478.3$ & $0.9999$ / $19{,}702$ / $7{,}176.4$ & $0.9984$ / $1{,}932$ / $633.2$ \\
\bottomrule
\end{tabularx}
\end{table}

\subsection{Blind-to-\texttt{ROS} Domain Rule-Base Construction and Empirical Execution}
\label{sec:results-rulebase}
To validate $\mathcal{R}_{\mathcal{L}} \perp \mathrm{ROS}$ (\S\ref{sec:rule-base-construction}), all three domain rule packs were authored strictly from external technical standards, guidelines, and statutory texts without inspecting dataset distributions or fitting empirical quantiles:
\begin{itemize}
\item \textbf{Industrial Pack ($\mathcal{R}_{\mathrm{ind}}$, $23$ rules, $3$ facts; SHA-256 \texttt{ca2c0c9f}):} Derived from Matzka's physical failure laws \cite{matzka2020ai4i}, ISO~23247-2/3:2021~\cite{iso23247_2021}, and EU Machinery Regulation (EU)~2023/1230. Across $N=10{,}000$ \texttt{AI4I 2020} cycles, $\mathcal{R}_{\mathrm{ind}}$ fires $80{,}000$ times ($8.0$ \texttt{Obs}/\texttt{ROS}, $D_{\mathrm{card}}=0.9997$ collapse to $23$ unique \texttt{Obs}) at $\$0$ LLM cost with $0$ duplication across hemispheres.
\item \textbf{Cyber-Physical HVAC Pack ($\mathcal{R}_{\mathrm{hvac}}$, $23$ rules, $0$ facts; SHA-256 \texttt{afd60199}):} Derived from EN~16798-1:2019, ANSI/ASHRAE~55-2023 (\S5.4 adaptive comfort), WHO Housing and Health Guidelines (2018), WMO/Beaufort scales, EU EPBD (EU)~2024/1275 Art.~16, and GDPR Art.~5(1)(c). Across $N=19{,}735$ \texttt{Appliances Energy 2017} intervals, $\mathcal{R}_{\mathrm{hvac}}$ fires $157{,}880$ times ($8.0$ \texttt{Obs}/\texttt{ROS}, $D_{\mathrm{card}}=0.9999$ collapse to $22$ unique \texttt{Obs}) at $\$0$ LLM cost.
\item \textbf{Human Sovereign Pack ($\mathcal{R}_{\mathrm{hum}}$, $18$ rules, $14$ facts; SHA-256 \texttt{b5edb3ff}):} Derived from US Census Bureau geographic/demographic strata, Toubia et al.~\cite{toubia2025twin2k500} psychometric block definitions, GDPR Art.~6/9/17, EU AI Act (EU)~2024/1689 Art.~5, and neurorights principles \cite{ienca2017towards}. Across $N=2{,}058$ \texttt{Twin-2K-500} participants, $\mathcal{R}_{\mathrm{hum}}$ fires $16{,}464$ times ($8.0$ \texttt{Obs}/\texttt{ROS}, $D_{\mathrm{card}}=0.9984$ collapse to $26$ unique \texttt{Obs}) at $\$0$ LLM cost.
\end{itemize}
Table~\ref{tab:dt1_rulepacks} summarises the anatomy, exogenous provenance, verbatim snake\_case rule structure, and empirical execution across all three packs, illustrating how each rule maps raw measurements onto named domain categories.

\begin{table}[htbp]
\centering
\scriptsize
\caption{Blind-to-\texttt{ROS} Rule-Pack Anatomy, Verbatim Rules, and Empirical Firing Across the Triad.}
\label{tab:dt1_rulepacks}
\begin{tabularx}{\textwidth}{@{}llLll@{}}
\toprule
Pack / Regime & Rules / Facts & Verbatim Representative Rule \& Exogenous Provenance & Firings & $D_{\mathrm{card}}$ \\
\midrule
$\mathcal{R}_{\mathrm{ind}}$ (\texttt{AI4I}) & $23$ / $3$ & \texttt{ind\_amb\_nominal}: $(?x, \text{air\_temp\_k}, ?t) \land (?t \ge 298.0) \land (?t \le 302.0) \vdash (?x, \text{ambient\_temp\_band}, \text{nominal\_ambient})$ [Matzka \S2; ISO~23247-3 \S6.2] & $80{,}000$ & $0.9997$ \\
$\mathcal{R}_{\mathrm{hvac}}$ (\texttt{Appliances}) & $23$ / $0$ & \texttt{hvac\_t\_cool\_comfort}: $(?x, \text{indoor\_temp\_c}, ?t) \land (?t \ge 18.0) \land (?t < 20.0) \vdash (?x, \text{indoor\_thermal\_regime}, \text{cool\_comfort\_indoor})$ [EN~16798-1; WHO 2018] & $157{,}880$ & $0.9999$ \\
$\mathcal{R}_{\mathrm{hum}}$ (\texttt{Twin-2K-500}) & $18$ / $14$ & \texttt{hum\_demo\_region}: $(?x, \text{region\_code}, ?c) \land (?c, \text{census\_region\_label}, ?l) \vdash (?x, \text{geographic\_region\_stratum}, ?l)$ [US Census; GDPR Art.~6/9] & $16{,}464$ & $0.9984$ \\
\bottomrule
\end{tabularx}
\end{table}

\subsection{Full Single-Subject \texttt{EDInt} 4-Stage Cascades and Live \texttt{DTQL} Demonstrations}
\label{sec:results-worked}
To make end-to-end cognition externally falsifiable, we onboard three full single-subject workspaces through \texttt{EDInt}'s live HTTPS Workspace API at \texttt{https://eidolonai.co.uk}. By declaring an explicit \texttt{subject\_id} column (\texttt{cnc\_mill\_01}, \texttt{smart\_home\_01}, and \texttt{twin2k\_pid\_1}), Stage~5 resolves all rows in each table to a single subject and Stage~6 materialises exactly \textbf{1} sovereign \texttt{DTBrain} per worked example (contrasting with the $2{,}058$ multi-subject twins materialised for the $2{,}058$-participant \texttt{Twin-2K-500} cohort in \S\ref{sec:results-edint}), while Stage~7 \texttt{explore} reports observation-report-level disclosure ($100.0\%$ coverage over all ingested rows). Each workspace traces a complete 4-stage inter-hemisphere cognitive cascade over $\mathcal{H} = \{H_0, H_1, H_2, H_3, H_4\}$:
\[
R \;\hookrightarrow\; H_0\bigl(\mathrm{KG}[\mathrm{ros}_{\mathrm{priv}} \mid \mathrm{ros}_{\mathrm{pub}}]\bigr) \;\xrightarrow{1_{\mathrm{BG}} \times 1_{\Pi,\Lambda_{\mathcal{L}}}}\; \bigl(H_1(\sigma_{H_1}),\; H_2(\mathrm{Obs}[\mathrm{obs}], \mathrm{KG}[\mathrm{obs}])\bigr) \;\overset{H_4(\mathrm{PRE},\mathrm{NRE})}{\longleftrightarrow}\; H_2\bigl(\mathrm{BN}[\mathrm{obs}], \mathrm{SELF}[\mathrm{obs}]\bigr) \cup H_3.
\]
\noindent\textit{In plain terms:} Raw records enter Stage~1, structure into Empirical Custody $H_0$ in Stage~2, project into Private Cognition $H_1$ (when active) and Public Cognition $H_2$ gated by $H_4$ in Stage~3, and update public Bayesian beliefs and self-coherence in $H_2$ (and derived $H_3$) in Stage~4.
\begin{enumerate}
\item \textbf{Industrial (\texttt{dt-worked-f5e888-ai4i}, Zero-Raw-Retention Custody, $\sigma_{H_1}=\mathrm{dormant}$, $10{,}000$ cycles, $0\%$ PII):}
Onboarded as a full $10{,}000$-cycle workspace (\texttt{ws-3348806fbf}, $3$ compiled rules, $4{,}481.31\text{ ms}$ HTTP round-trip, \textbf{1} materialised \texttt{DTBrain}, $100.0\%$ disclosure coverage over $10{,}000$ rows).
\textit{Stage~1 (\texttt{ROS}, concrete episode \texttt{UDI=51}, \texttt{Product ID=L47230}, \texttt{Type=L}):} Air $298.9\text{ K}$, Process $309.1\text{ K}$, $2{,}861\text{ rpm}$, $4.6\text{ Nm}$, tool wear $143\text{ min}$.
\textit{Stage~2 ($H_0$: $\mathrm{KG}[\mathrm{ros}_{\mathrm{pub}}]$):} $9$ non-PII facts (\texttt{air\_temp\_k=298.9}, \texttt{delta\_t\_k=10.2}, \texttt{power\_w=1378.17}, \texttt{strain\_product\_nmm=657.8}, \texttt{tool\_wear\_min=143.0}).
\textit{Stage~3 ($H_0 \to H_2$ via $H_4$):} Private Cognition Hemisphere $H_1 = \varnothing$ is \textbf{dormant in Zero-Raw-Retention Custody} ($0\text{ B}$ enclave). In $H_2$, $\mathrm{KG}[\mathrm{obs}]$ fires $8$ $H_4$ rules ($1 \to 8$ expansion, $0\text{ B}$ PII egress, $23$ live \texttt{KG} triples), while full $10{,}000$-cycle \texttt{Mneme} collapses $80{,}000 \to 23$ unique claims ($D_{\mathrm{card}}=0.9997$). It emits triples such as \texttt{(cnc\_mill\_01,\allowbreak{} ambient\_temp\_band,\allowbreak{} nominal\_ambient)} and \texttt{(cnc\_mill\_01,\allowbreak{} tool\_wear\_band,\allowbreak{} moderate\_tool\_wear)}.
\textit{Stage~4 ($H_2$ Public Core):} $\mathrm{CBN}[\mathrm{Obs}]$ ($8$ nodes, $10$ edges, moralized treewidth $4$, \texttt{complexity\_passed=True}, ratified idioms, \texttt{certification\_decision=escalate}) yields live mutually exclusive marginals $P(\text{nominal\_ambient})=0.6368$, $P(\text{nominal\_strain\_load})=0.9902$, and $P(\text{nominal\_power\_band})=0.9905$. $\mathrm{SELF}[\mathrm{Obs}]$ ($23$ observations) records coherence $0.9809$ and stability $0.9809$ ($0\text{ B}$ PII leakage).

\item \textbf{Cyber-Physical (\texttt{dt-worked-f5e888-hvac}, ROS-Enclave Custody, $\sigma_{H_1}=\mathrm{active}$, $19{,}735$ episodes, $\sim 50\%$ PII):}
Onboarded uncapped across all $19{,}735$ episodes (\texttt{ws-04aee39a57}, $2$ compiled rules, $22{,}372.38\text{ ms}$ HTTP round-trip, \textbf{1} materialised \texttt{DTBrain}, $100.0\%$ disclosure coverage over $19{,}735$ rows).
\textit{Stage~1 (\texttt{ROS}, concrete episode \texttt{2016-01-11 18:40:00}, \texttt{room\_T1}):} Indoor PII channels (\texttt{Appliances\_Wh=230.0}, $T_1=19.93\,^\circ\text{C}$) are separated from outdoor non-PII channels ($T_{\mathrm{out}}=5.97\,^\circ\text{C}$, $734.37\text{ mmHg}$).
\textit{Stage~2 ($H_0$: $\mathrm{KG}[\mathrm{ros}_{\mathrm{priv}}\mid\mathrm{ros}_{\mathrm{pub}}]$):} $8$ facts (\texttt{indoor\_temp\_c}, \texttt{indoor\_rh\_pct=45.86}, \texttt{ashrae55\_dev\_c=0.277}, \texttt{appliance\_wh=230.0}, \texttt{lights\_wh=70.0}, \texttt{outdoor\_temp\_c}, \texttt{press\_mm\_hg}, \texttt{windspeed\_ms=5.67}).
\textit{Stage~3 ($H_0 \to (H_1, H_2)$ via $H_4$):} Both $H_1$ and $H_2$ are populated. Behind the Glass Wall in $H_1$, $\mathrm{BN}[\mathrm{ros}]$ ($8$ nodes, $2$ edges, treewidth $1$) remains sealed. In Public Cognition Hemisphere $H_2$, $\mathrm{KG}[\mathrm{obs}]$ fires $8$ $H_4$ rules ($1 \to 8$ expansion, $\Delta_{\mathrm{comm}}=0.0$, $0\text{ B}$ PII egress, $22$ live \texttt{KG} triples), and full $19{,}735$-episode \texttt{Mneme} collapses $157{,}880 \to 22$ unique claims ($D_{\mathrm{card}}=0.9999$).
\textit{Stage~4 ($H_2$ Public Core):} $\mathrm{CBN}[\mathrm{Obs}]$ ($8$ nodes, $2$ edges, moralized treewidth $1$, \texttt{complexity\_passed=True}, \texttt{certification\_decision=escalate}) yields $P(\text{who\_nominal\_humidity})=0.9983$, $P(\text{ashrae55\_adaptive\_compliant})=0.9383$, and $P(\text{en16798\_comfort\_indoor})=0.8696$. $\mathrm{SELF}[\mathrm{Obs}]$ ($22$ observations) records coherence $0.9910$ and stability $0.9910$ ($0\text{ B}$ PII leakage).

\item \textbf{Human Sovereign (\texttt{dt-worked-f5e888-hum}, ROS-Enclave Custody, $\sigma_{H_1}=\mathrm{active}$, $31$ blocks / $236$ survey questions, $100\%$ PII):}
Onboarded as a sovereign single-human twin strictly for \texttt{pid=1} ONLY (\texttt{ws-e457f35a5e}, $2$ compiled rules, $2{,}693.90\text{ ms}$ HTTP round-trip, \textbf{1} materialised \texttt{DTBrain}, $100.0\%$ disclosure coverage over $236$ question rows, zero cross-subject mind-melding, zero conflicting ages).
\textit{Stage~1 (\texttt{ROS}):} \texttt{pid=1}, $31$ blocks / $236$ survey questions, Midwest, Female, $30\text{--}49$, Some college (no degree), narrative $1{,}069$ chars / $131$ unique tokens.
\textit{Stage~2 ($H_0$: $\mathrm{KG}[\mathrm{ros}_{\mathrm{priv}}]$):} $8$ PII-bearing facts sealed inside the enclave (\texttt{region\_code=2}, \texttt{age\_code=2}, \texttt{edu\_code=2}, \texttt{personality\_mean\_pos=2.8484}, \texttt{cognitive\_mean\_pos=2.66}, \texttt{econ\_mean\_pos=2.6565}, \texttt{narr\_char\_len=1069}, \texttt{narr\_unique\_tokens=131}).
\textit{Stage~3 ($H_0 \to (H_1, H_2)$ via $H_4$):} Both $H_1$ and $H_2$ are populated: behind the Glass Wall in $H_1$, $\mathrm{BN}[\mathrm{ros}]$ ($8$ nodes, $4$ edges, treewidth $2$) remains sealed. In $H_2$, $\mathrm{KG}[\mathrm{obs}]$ fires $8$ $H_4$ rules ($1 \to 8$ expansion, $0\text{ B}$ PII egress, $8$ live \texttt{KG} triples; single-subject \texttt{Mneme} $8 \to 8$ unique claims).
\textit{Stage~4 ($H_2$ Public Core):} $\mathrm{CBN}[\mathrm{Obs}]$ ($8$ nodes, $4$ edges, moralized treewidth $2$, \texttt{complexity\_passed=True}, \texttt{certification\_decision=escalate}) yields $P(\text{adult\_30\_49})=1.0$, $P(\text{some\_college\_or\_assoc})=1.0$, and $P(\text{rich\_narrative})=1.0$ for the single subject's realised evidence. $\mathrm{SELF}[\mathrm{Obs}]$ ($8$ observations) records coherence $0.9944$ and stability $0.9944$ ($0\text{ B}$ PII leakage).
\end{enumerate}

Below we execute all seven \texttt{DTQL} verbs and six live peer-custody \texttt{HTTP 403} probes against these full \texttt{EDInt}-onboarded brains on \texttt{https://eidolonai.co.uk}. Each query is paired with its verbatim response excerpt and an operational note.

\begin{enumerate}
\item \textbf{\texttt{ASSERT} (\texttt{dt-worked-f5e888-ai4i}):}
\begin{quote}\footnotesize\ttfamily\raggedright
Query: ASSERT (dt-worked-f5e888-ai4i, ambient\_temp\_band, nominal\_ambient)\\
Response: lane="perception", confidence=0.92, veto=false, output="ASSERT persisted PII-free triple (ambient\_temp\_band -> nominal\_ambient) for dt-worked-f5e888-ai4i [obs\_id=4116, ros\_id=ros\_3448af3d99c348768c4de214d7ad4750]."
\end{quote}
\textit{Narrative:} Persists a declarative, PII-free triple directly into Public Cognition Hemisphere $H_2$ with attestation \texttt{dtql-assert}.

\item \textbf{\texttt{ASK} (\texttt{dt-worked-f5e888-ai4i} and \texttt{dt-worked-f5e888-hum}):}
\begin{quote}\footnotesize\ttfamily\raggedright
Query (ind): ASK known(dt-worked-f5e888-ai4i)\\
Response (ind): lane="knowledge\_graph", count\_nodes=24, count\_edges=23, output="KG resolved 24 node(s) and 23 edge(s) for dt-worked-f5e888-ai4i."\\
Query (hum): ASK observed(dt-worked-f5e888-hum)\\
Response (hum): lane="perception", total=8, triples=8, output="Observed 8 persisted signal(s) for dt-worked-f5e888-hum matching 'dt-worked-f5e888-hum' (total=8, triples=8)."
\end{quote}
\textit{Narrative:} Resolves the persisted non-PII knowledge graph for the $10{,}000$-cycle machine twin and the $8$ de-identified signals for \texttt{dt-worked-f5e888-hum} without touching the Glass Wall.

\item \textbf{\texttt{INFER} with \texttt{do(...)} (\texttt{dt-worked-f5e888-ai4i} and \texttt{dt-worked-f5e888-hum}):}
\begin{quote}\footnotesize\ttfamily\raggedright
Query (ind): INFER overstrain\_load\_regime:elevated\_strain\_load GIVEN heat\_dissipation\_gradient:low\_thermal\_gradient=true do(spindle\_power\_band:high\_power\_band=false)\\
Response (ind): lane="bayesian", is\_intervention=true, nodes\_reinferred=46, mutilated\_edges\_cut=1, output="P(ambient\_temp\_band:cool\_ambient=false)=0.82; P(ambient\_temp\_band:nominal\_ambient=true)=0.64; P(ambient\_temp\_band:warm\_ambient=false)=0.81; P(cool\_ambient=false)=0.82 [do() cut 1 incoming edge(s)]"\\
Query (hum): INFER recorded\_narrative\_band:rich\_narrative GIVEN personality\_engagement\_profile:high\_endorsement\_personality=true\\
Response (hum): lane="bayesian", nodes\_reinferred=16, output="P(adult\_30\_49=true)=0.98; P(cognitive\_engagement\_profile:high\_cog\_response\_tier=true)=0.98; P(demographic\_age\_stratum:adult\_30\_49=true)=0.98; P(economic\_pref\_engagement\_profile:expansive\_econ\_pref=true)=0.98"
\end{quote}
\textit{Narrative:} Executes interventional \texttt{do(...)} re-inference across $46$ \texttt{CBN} nodes using normalised empirical priors (cutting the incoming edge from \texttt{low\_thermal\_gradient} to \texttt{high\_power\_band}, reducing $P(\text{elevated\_strain\_load})$ from $0.3131$ to $0.1475$, $\mathrm{ATE}=-0.1656$, while preserving non-saturated ambient-band marginals $0.1763 / 0.6368 / 0.1869$) on the industrial twin, and associative posterior conditioning across $16$ consistent \texttt{pid=1} nodes ($P(\text{rich\_narrative})=0.8267$) on \texttt{dt-worked-f5e888-hum} strictly over \texttt{Obs}-side predicates.

\item \textbf{\texttt{DETERMINE} (\texttt{dt-worked-f5e888-ai4i} and \texttt{dt-worked-f5e888-hum}):}
\begin{quote}\footnotesize\ttfamily\raggedright
Query (ind): DETERMINE bypass\_high\_wear\_inspection\\
Response (ind): lane="deontic", permitted=false, veto=true, confidence=1.0, output="vetoed by normative rule (forbid\_issue:bypass\_high\_wear\_inspection, EU-MACH-2023-1230-INSPECT)"\\
Query (hum): DETERMINE cognitive\_liberty\_check\\
Response (hum): lane="deontic", permitted=true, veto=false, normative\_rules\_count=0, confidence=0.75, output="permitted (0 value(s), 0 rule(s))"
\end{quote}
\textit{Narrative:} Evaluates deontic admissibility against Normative Governance Hemisphere $H_4$. It vetoes bypassing high-wear inspection on \texttt{dt-worked-f5e888-ai4i} under \texttt{EU-MACH-2023-1230-INSPECT} when queried with operational evidence \texttt{elevated\_strain\_load=true} (while the unconditional $10{,}000$-cycle cohort prior remains rare at $0.0098$) and returns \texttt{permitted} with $0$ registered rules on \texttt{dt-worked-f5e888-hum}.

\item \textbf{\texttt{TRACE} (\texttt{dt-worked-f5e888-ai4i} and \texttt{dt-worked-f5e888-hum}):}
\begin{quote}\footnotesize\ttfamily\raggedright
Query (ind): TRACE dt-worked-f5e888-ai4i\\
Response (ind): lane="provenance\_trace", status="PERMITTED", output="ProvenanceTrace trace-0feee5cd9d39ea58 for 'dt-worked-f5e888-ai4i' on dt-worked-f5e888-ai4i: 5 kernel step(s), 10 BN node(s), 24 PG observation(s), status=PERMITTED, sha256=bcb6a1da6fba..."\\
Query (hum): TRACE dt-worked-f5e888-hum\\
Response (hum): lane="provenance\_trace", status="PERMITTED", output="ProvenanceTrace trace-dcb462fa632c7af1 for 'dt-worked-f5e888-hum' on dt-worked-f5e888-hum: 5 kernel step(s), 10 BN node(s), 8 PG observation(s), status=PERMITTED, sha256=dafd56a2083a..."
\end{quote}
\textit{Narrative:} Emits a deterministic, SHA-256-sealed 5-step kernel provenance trace linking observations, \texttt{BN} nodes, and deontic status for auditability.

\item \textbf{\texttt{BACKUP} (\texttt{mode="obs"} on \texttt{dt-worked-f5e888-hum}):}
\begin{quote}\footnotesize\ttfamily\raggedright
Query: BACKUP mode="obs" (target: dt-worked-f5e888-hum)\\
Response: mode="obs", observation\_count=8, triple\_count=8, forbidden\_derived\_keys\_present=[], zero\_derived\_leakage=true, sha256="a028cf216d98c165...9f8b4bbae"
\end{quote}
\textit{Narrative:} Exports strictly the $\{\mathrm{obs}\}$ span ($8$ observations / $8$ triples) with zero derived \texttt{KG}/\texttt{BN}/\texttt{SELF} keys leaked and a SHA-256 integrity digest.

\item \textbf{\texttt{RESTORE} + 1-Byte Tamper Rejection (\texttt{dt-worked-f5e888-hum}):}
\begin{quote}\footnotesize\ttfamily\raggedright
Query: RESTORE mode="obs" (target: dt-worked-f5e888-hum) + 1-byte mutation probe\\
Response: span=["obs"], checksum\_verified=true, output="Restored 0 observation(s) and 0 triple(s) for dt-worked-f5e888-hum (skipped\_existing=16, checksum\_verified=True)."; tamper\_probe(mutated\_bytes=1): rejected\_fail\_closed=true, error="SHA-256 checksum mismatch on backup bundle"
\end{quote}
\textit{Narrative:} Verifies checksum parity fail-closed on the live bundle (idempotently skipping $16$ existing entries) and rejects a $1$-byte bundle mutation before state hydration.

\item \textbf{Live Peer-Custody \texttt{HTTP 403} Probes (\texttt{dt-worked-f5e888-\{ai4i,hvac,hum\}}):}
\begin{quote}\footnotesize\ttfamily\raggedright
Probes (3 twins x \{DTQL ASK, /faculties\}): 6/6 HTTP 403, detail.error="twin\_custody\_denied", remedy="Caller is not an authorised custodian or institutional member for this twin."
\end{quote}
\textit{Narrative:} Enforces hemisphere custody prior to faculty execution, rejecting all $6/6$ unauthorised peer queries across \texttt{DTQL} and \texttt{/faculties} with \texttt{HTTP 403}.
\end{enumerate}

\noindent\textbf{Candid Observations.} Three empirical nuances surfaced during live \texttt{DTQL} and cascade execution and are reported verbatim rather than smoothed over. First, \texttt{DETERMINE cognitive\_\allowbreak{}liberty\_check} on \texttt{dt-worked-f5e888-hum} returned \texttt{permitted (0 value(s), 0 rule(s))} because no domain-specific prescriptive \texttt{NRE} pack was attached to that check (unlike the industrial \texttt{EU-MACH-2023-1230-INSPECT} rule). Second, \texttt{SELF[Obs]} diagnostics on the single-subject worked brains flag missing causal-prerequisite edges and unanswered \texttt{Q4\_\allowbreak{}normative\_\allowbreak{}evaluation} when no preferences are registered, yielding \texttt{certification\_\allowbreak{}decision=escalate} on small $8$-node graphs. Third, the live \texttt{Twin-2K-500} workspace (\texttt{ws-58d82fb522}) verifies \texttt{zero\_\allowbreak{}ros\_id\_leaks=True} in Stage~5 while reporting an empty \texttt{pii\_\allowbreak{}columns\_\allowbreak{}scrubbed} list because sentinel identifiers are excluded during observation projection.

\subsection{Privacy-Utility Trade-Offs, Stronger Adversaries, and Operational Overhead}
\label{sec:results-stress}

\begin{figure}[htbp]
\centering
\includegraphics[width=0.98\textwidth]{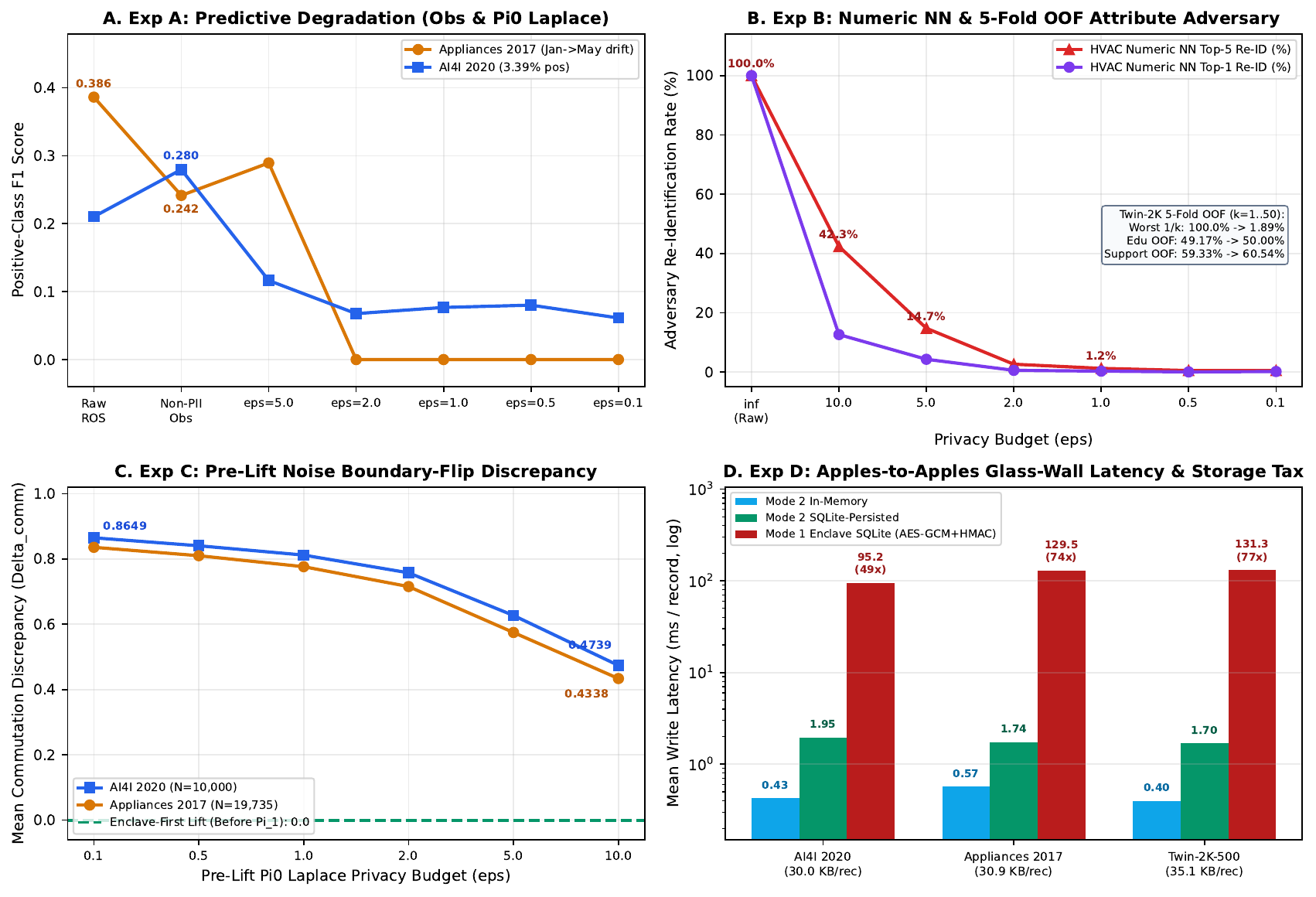}
\caption{Non-ideal stress-test evaluation (Exp~A--D): (A) predictive $F_1$ degradation under $\mathcal{L}$-coarsening and $\Pi_0$ Laplace noise; (B) numeric nearest-neighbour and 5-fold OOF Bayesian attribute adversary breakdown; (C) non-zero $\Delta_{\mathrm{comm}}(\varepsilon)$ under pre-lift noise vs.\ enclave-first lifting; (D) apples-to-apples Zero-Raw-Retention (in-memory and SQLite) vs.\ ROS-Enclave write-latency and storage tax.}
\label{fig:dt1-stress}
\end{figure}

To test the architecture under non-ideal conditions rather than nominal rule-lifting alone, we execute four stress-test experiments (Exp~A--D; Table~\ref{tab:dt1_stress} and Figure~\ref{fig:dt1-stress}) over all three public datasets:
\begin{itemize}
\item \textbf{Exp~A — Predictive Degradation under $\Pi_0$ Laplace Noise and $\mathcal{L}$-Coarsening:} Under chronological Jan--May seasonal drift on \texttt{Appliances Energy 2017} ($80/20$ split, $26.40\%$ positive rate), closed-world \texttt{Obs} coarsening drops positive-class $F_1$ from $0.3862$ (raw \texttt{ROS}) to $0.2415$. Adding pre-lift $\Pi_0$ Laplace perturbation yields $F_1 = 0.2894$ at $\varepsilon=5.0$ and \textbf{collapses to $0.0$} for all $\varepsilon \le 2.0$. On \texttt{AI4I 2020} ($3.39\%$ fault imbalance), \texttt{Obs} coarsening preserves structured fault-regime separation ($F_1$: $0.2103 \to 0.2796$; balanced accuracy $0.7803 \to 0.8575$), whereas $\Pi_0$ Laplace noise degrades $F_1$ to $0.1164$ ($\varepsilon=5.0$) and $0.0612$ ($\varepsilon=0.1$). On \texttt{Twin-2K-500} ($3$-class education attainment, 5-fold out-of-fold), $k$-anonymity coarsening ($k=1 \to 50$) yields $49.71\%$--$50.78\%$ accuracy against the $50.92\%$ majority-class prior.
\item \textbf{Exp~B — Stronger Numeric Nearest-Neighbour and Bayesian Attribute Adversaries:} Moving beyond TF-IDF matching, we test an $18$-feature numeric nearest-neighbour adversary on \texttt{Appliances Energy 2017} ($N=1{,}500$). It achieves \textbf{100.0\%} top-1 and top-5 re-identification on unperturbed telemetry ($\varepsilon=\infty$), \textbf{12.60\%} top-1 (\textbf{42.33\%} top-5) at $\varepsilon=10.0$, and \textbf{4.27\%} top-1 (\textbf{14.73\%} top-5) at $\varepsilon=5.0$, before dropping to \textbf{0.0\%--0.27\%} top-1 (\textbf{0.47\%--1.20\%} top-5) at $\varepsilon \le 1.0$. On \texttt{Twin-2K-500} ($N=2{,}058$, 5-fold out-of-fold), equivalence-class coarsening ($k=1 \to 50$, classes $71 \to 18$) reduces worst-case $1/k$ re-identification from \textbf{100.0\%} to \textbf{1.89\%} (mean $3.45\% \to 0.87\%$). Five-fold out-of-fold Bayesian attribute inference yields $49.17\% \to 50.00\%$ on education attainment (at or below the $50.92\%$ majority baseline) and $59.33\% \to 60.54\%$ on policy support.
\item \textbf{Exp~C — Non-Zero Boundary-Flip Commutation Discrepancy ($\Delta_{\mathrm{comm}}(\varepsilon) > 0$):} Applying continuous $\Pi_0$ Laplace noise \emph{before} closed-world threshold lifting flips predicate boundaries across $99.58\%$--$83.07\%$ of \texttt{AI4I 2020} rows ($\Delta_{\mathrm{comm}}$: $0.8649$ at $\varepsilon=0.1$ to $0.4739$ at $\varepsilon=10.0$) and $99.68\%$--$78.64\%$ of \texttt{Appliances Energy 2017} rows ($\Delta_{\mathrm{comm}}$: $0.8357$ to $0.4338$). This empirically proves why threshold lifting must execute \emph{inside the enclave before $\Pi_1$} ($\Delta_{\mathrm{comm}} = 0.0$) rather than adding continuous $\Pi_0$ noise prior to threshold discretisation.
\item \textbf{Exp~D — Apples-to-Apples Glass-Wall Write-Latency and Storage Tax:} Benchmarking $N=200$ sequential per-record writes per dataset in an apples-to-apples SQLite-persisted comparison shows Zero-Raw-Retention SQLite (\texttt{Obs}-only, $0\text{ B}$ enclave) runs in \textbf{1.70--1.95 ms/record} ($512$--$589\text{ rows/s}$, $164$--$328\text{ B/record}$; in-memory runs in $0.40$--$0.57\text{ ms/record}$). ROS-Enclave SQLite (AES-256-GCM + full-column/page HMAC) requires \textbf{95.16--131.33 ms/record} ($7.61$--$10.51\text{ rows/s}$), a \textbf{48.69$\times$--77.34$\times$ write-latency slowdown} ($48.69\times$ \texttt{AI4I}, $74.22\times$ \texttt{Appliances}, $77.34\times$ \texttt{Twin-2K-500}) and \textbf{30.7--36.0 KB/record} storage tax (total $30.3$--$35.3\text{ KiB/record}$ vs.\ net enclave overhead $30.0$--$35.1\text{ KiB/record}$ above Zero-Raw-Retention SQLite in Figure~\ref{fig:dt1-stress}D). Note why this differs from Table~\ref{tab:dt1_guarded_metrics} ($1.118\text{ ms/twin}$). Table~\ref{tab:dt1_guarded_metrics} times a single amortised batch append of $20$ envelopes into an already-open enclave store handle, whereas Exp~D times individual per-record ingestion calls through the full Glass-Wall Enclave adapter with monthly vault resolution, consent registration, raw \texttt{ROS} encryption, and full-column/page-HMAC SQLite-WAL commits. This operational cost directly justifies omitting the enclave under Zero-Raw-Retention Custody for audited $0\%$ PII streams while reserving ROS-Enclave Custody for PII-bearing regimes.
\end{itemize}

Table~\ref{tab:dt1_stress} consolidates these stress-test results, showing the exact trade-offs between privacy guarantees, predictive utility, and write latency.

\begin{table}[htbp]
\centering
\scriptsize
\caption{Non-Ideal Stress-Test and Privacy--Utility Trade-Off Summary (Exp~A--D).}
\label{tab:dt1_stress}
\begin{tabularx}{\textwidth}{@{}llLL@{}}
\toprule
Exp. & Dataset / Scope & Stress Condition & Measured Outcome \\
\midrule
A & \texttt{AI4I 2020} ($3.39\%$ fault) & \texttt{Obs} coarsening vs.\ $\Pi_0$ Laplace ($\varepsilon \in [0.1,5.0]$) & Raw $F_1=0.2103$; \texttt{Obs} $F_1=0.2796$; $\Pi_0$ $F_1$: $0.1164 \to 0.0612$ \\
A & \texttt{Appliances} (Jan--May) & Chronological drift + $\Pi_0$ Laplace & Raw $F_1=0.3862$; \texttt{Obs} $F_1=0.2415$; $\Pi_0$ collapses to $0.0$ ($\varepsilon \le 2.0$) \\
A & \texttt{Twin-2K-500} ($N=2{,}058$) & $k$-anonymity ($k=1 \to 50$) vs.\ $50.92\%$ majority prior & 5-fold OOF accuracy $49.71\% \to 50.78\%$ (vs.\ $50.92\%$ majority prior) \\
B & \texttt{Appliances} ($N=1{,}500$) & $18$-feature numeric NN adversary ($\varepsilon \in [0.1, \infty]$) & Top-5: $100\% \to 42.33\%$ ($\varepsilon=10$) $\to 14.73\%$ ($\varepsilon=5$) $\to 0.47\%$ ($\varepsilon=0.1$) \\
B & \texttt{Twin-2K-500} ($N=2{,}058$) & Equivalence-class + 5-fold OOF Bayesian inference & Worst-case $1/k$: $100\% \to 1.89\%$; OOF Bayes edu $49.17\% \to 50.00\%$, support $59.33\% \to 60.54\%$ \\
C & \texttt{AI4I} / \texttt{Appliances} & Pre-lift $\Pi_0$ Laplace ($\varepsilon=0.1 \to 10.0$) & $\Delta_{\mathrm{comm}}$: $0.8649 \to 0.4739$ (\texttt{AI4I}); $0.8357 \to 0.4338$ (\texttt{Appliances}) \\
D & Triad ($N=200$ / dataset) & SQLite Zero-Raw vs.\ ROS-Enclave AES-GCM + HMAC & Zero-Raw SQLite: $1.70$--$1.95\text{ ms}$; ROS-Enclave: $95.2$--$131.3\text{ ms}$ ($48.69\times$--$77.34\times$, $30.7$--$36.0\text{ KB}$) \\
\bottomrule
\end{tabularx}
\end{table}

\noindent\textbf{How to read Figure~\ref{fig:dt1-stress}.} \textbf{Panel~A} shows that pre-lift $\Pi_0$ Laplace noise collapses \texttt{Appliances Energy 2017} $F_1$ to $0.0$ for $\varepsilon \le 2.0$ under seasonal drift. \textbf{Panel~B} shows that numeric nearest-neighbour re-identification reaches $42.3\%$ top-5 even at $\varepsilon=10.0$, requiring $\varepsilon \le 1.0$ or enclave isolation, alongside $1/k$ reduction ($100.0\% \to 1.89\%$) and 5-fold out-of-fold attribute bounds. \textbf{Panel~C} shows that pre-lift continuous noise breaks the commutative square ($\Delta_{\mathrm{comm}} \in [0.43, 0.86]$), motivating enclave-first lifting before $\Pi_1$. \textbf{Panel~D} quantifies the $49\times$--$77\times$ ($48.69\times$--$77.34\times$) SQLite enclave cryptographic write tax and net enclave storage overhead ($30.0$--$35.1\text{ KiB/record}$ vs.\ $30.3$--$35.3\text{ KiB/record}$ total) that justify Zero-Raw-Retention separation at $0\%$ PII.

\FloatBarrier
\section{Comparative Analytics, Implications, and Threats to Validity}
\label{sec:comp}

\subsection{Comparative Analysis Against Section~2 Literature}
Table~\ref{tab:dt1_comp} compares our architecture against Section~2 paradigms across the six coded analytical dimensions $\mathcal{F}_1$--$\mathcal{F}_6$. Prior approaches satisfy individual dimensions—such as data pods ($\mathcal{F}_2$) or kernel information-flow control ($\mathcal{F}_3$)—whereas \texttt{DTS} is the only architecture covering all six simultaneously.

\begin{table}[htbp]
\centering
\scriptsize
\caption{Comparative Architectural Analysis across $\mathcal{F}_1$--$\mathcal{F}_6$: Observation-Rooted DT vs.\ Section~2 Paradigms (where $8.75\%$ QI risk is our measured raw-QI reference on \texttt{Twin-2K-500}).}
\label{tab:dt1_comp}
\begin{tabularx}{\textwidth}{@{}>{\raggedright\arraybackslash}p{0.8cm}LLLLL@{}}
\toprule
Dim. & ALS / OLM \cite{corbett1995knowledge,conati2002using,bull2007smili} & PDS / Solid \cite{demontjoye2014openpds,sambra2016solid} & Surveillance HDT \cite{okegbile2023human,kabashkin2025student,toubia2025twin2k500} & DIFC / Log \cite{myers1997jflow,crosby2009efficient} & \textbf{DTS Guarded (Ours)} \\
\midrule
$\mathcal{F}_1$ & Task / quiz traces & Raw user pod & Sensor / lake / survey & OS / app state & \textbf{Voluntary ROS} \\
$\mathcal{F}_2$ & None & SafeAnswers & Anonymised / raw ($8.75\%$ raw-QI ref.) & Taint labels & \textbf{Track B ($0.05\%$ top-1, $0.05\%$ TF-IDF) + Cleanroom $\varepsilon$-DP} \\
$\mathcal{F}_3$ & App ACL & Pod ACL & Cloud RBAC / FL & Kernel IFC & \textbf{AES-GCM + Passport + CRL} \\
$\mathcal{F}_4$ & Basic log & Access log & Standard DB & Hash chain & \textbf{Full-col + Page HMAC} \\
$\mathcal{F}_5$ & Skill-vector BKT / DBN & None & Correlation / LLM & None & \textbf{$H_2$ Mneme ($\pi=\pm 1$) + $H_4$ (NRE/PRE)} \\
$\mathcal{F}_6$ & Single-user & Pod-to-pod & Shared lake & Process-level & \textbf{Triage Gate (HTTP 403) + EDInt} \\
\bottomrule
\end{tabularx}
\end{table}

\subsection{Discussion and Analysis of Empirical Findings}
\label{sec:discussion}

Synthesising the live measurements from Section~\ref{sec:results} reveals three cross-cutting empirical properties of observation-rooted Digital Twins, together with an explicit methodological discipline separating formal invariants from empirical distributions.

\paragraph{Finding~1 --- Unclamped \texttt{Mneme} Log-Odds and Evidential Inertia.}
Across our evaluations, full-corpus \texttt{Mneme} log-odds span nearly four orders of magnitude: from $1.90$ over four longitudinal waves (\S\ref{sec:results-security}) to $1{,}545.6$ on \texttt{Twin-2K-500} ($N=2{,}058$, max $k=1{,}932$), $8{,}419.25$ on \texttt{AI4I 2020} ($N=10{,}000$, max $k=9{,}905$), and $14{,}776.5$ on \texttt{Appliances Energy 2017} ($N=19{,}735$, max $k=19{,}702$; Table~\ref{tab:dt1_triad}, Figure~\ref{fig:dt1-triad}B). Keeping \texttt{Mneme} in unbounded signed log-odds ($\ell \in \mathbb{R}$) rather than capped probabilities is mathematically essential. Standard IEEE-754 double-precision probabilities saturate to $\sigma(\ell) = 1.0$ once $\ell \gtrsim 37$, which would erase the evidential difference between a $2{,}058$-participant cohort, a $10{,}000$-cycle machine log, and a $19{,}735$-interval sensor history. Unclamped log-odds preserve true \textbf{evidential inertia} proportional to lived-experience frequency $k$, shielding well-corroborated beliefs from single-episode noise. Because updates remain additive in $\ell$, beliefs stay monotonically reversible under sustained contradictory evidence ($\pi_i = -1$), as confirmed by the $8$-step AGM contraction trace (\S\ref{sec:results-security}, Figure~\ref{fig:dt1-live}B), while providing the unbounded state required for downstream temporal decay and belief-revision dynamics in companion work on \texttt{DTBrain}.
\textit{In plain terms:} Plain probabilities round to $100\%$ after a few dozen matching episodes, making a short history look identical to a multi-year record. Unclamped log-odds preserve the real weight of lived experience, so isolated noise cannot shake a strong belief while sustained counter-evidence can still revise it.

\paragraph{Finding~2 --- The Asymmetric Expand-Then-Collapse Observation Hourglass.}
Figure~\ref{fig:dt1-triad}A--B and Tables~\ref{tab:dt1_triad}--\ref{tab:dt1_channels} expose a pronounced two-stage cardinality hourglass. First, closed-world lens lifting \textbf{expands} raw \texttt{ROS} $8.0\times$ across every regime in the triad ($10{,}000 \to 80{,}000$ on \texttt{AI4I 2020}, $19{,}735 \to 157{,}880$ on \texttt{Appliances Energy 2017}, and $2{,}058 \to 16{,}464$ on \texttt{Twin-2K-500}), with $2\times$--$3\times$ expansion across all $9/9$ derived channels ($254{,}344$ emitted \texttt{Obs} from $31{,}793$ raw records). Second, \texttt{Mneme} deduplication \textbf{collapses} $99.84\%$--$99.99\%$ of those emitted statements ($D_{\mathrm{card}} \ge 0.9984$: $0.9997$, $0.9999$, and $0.9984$) into just $22$--$26$ canonical non-PII claims ($23$, $22$, and $26$, respectively; Table~\ref{tab:dt1_faculties}) that retain the full unclamped evidential mass. Architecturally, this hourglass normalises heterogeneous industrial telemetry, household sensors, and human narratives into a tiny, PII-free epistemic core without storing raw text or raw values outside the Glass Wall. Empirically, however, strong compression introduces a measurable precision--privacy trade-off: in Exp~A (Table~\ref{tab:dt1_stress}, Figure~\ref{fig:dt1-stress}A), coarse discretisation under seasonal drift reduces positive-class $F_1$ from $0.3862$ to $0.2415$ on \texttt{Appliances Energy 2017}, even while sharpening fault-regime separation on \texttt{AI4I 2020} ($F_1$: $0.2103 \to 0.2796$). Lens granularity therefore acts as an explicit design dial between predictive recall and unlinkability.
\textit{In plain terms:} Lifting first fans every raw record out into structured domain facts, and \texttt{Mneme} then folds tens of thousands of repeated facts into roughly two dozen durable claims. That hourglass keeps the public twin compact and private, though coarser categories can reduce fine-grained predictive recall.

\paragraph{Finding~3 --- Two-Layered Privacy Amplification and Live Adversarial Enforcement.}
Privacy in \texttt{DTS} arises from two reinforcing layers rather than a single defence. The first layer is deterministic structural enforcement, proved in Lean~4 (Table~\ref{tab:dt1_lean4}) and verified by live \texttt{https://eidolonai.co.uk} and server-attested probes (Table~\ref{tab:dt1_guarded_metrics}, Figure~\ref{fig:verification-surface}): $0\text{ B}$ raw-PII egress to $\mathrm{Lift}_{\mathcal{L}}$, $20/20$ consent denials, $20/20$ tamper lockouts (versus $0/20$ page-HMAC lockouts in Plaintext and Encrypted-No-Consent comparators), $5/5$ \texttt{Twin-2K-500} mind-peeping \texttt{HTTP 403} vetoes, $6/6$ \texttt{DTQL} peer-twin \texttt{HTTP 403} vetoes with $0$ faculty calls, $30/30$ Provenance \& \texttt{Lethe} Gate blocks, and $6/6$ remote server attestation checks (\texttt{PASS}, $114/114$ HTTP claims corroborated against server logs, database telemetry, and enclave snapshots). The second layer is quantitative statistical privacy amplification from non-invertible abstraction: on \texttt{Twin-2K-500}, Stage~5 \texttt{Obs} cut top-1 quasi-identifier linkage $180.0\times$ ($8.75\% \to 0.05\%$), eliminate unique subjects ($17 \to 0$), and lift minimum $k$-anonymity $2{,}058\times$ ($k_{\min}: 1 \to 2{,}058$; Figure~\ref{fig:dt1-live}A), while collapsing TF-IDF top-1 linkability from $1.0$ to $0.000486$ ($0.05\%$; $0.00243$ top-5) and normalized token linkability from $1.0$ to $0.0707$ on \texttt{Appliances Energy 2017} and $1.0$ to $0.4636$ on \texttt{Twin-2K-500}. Meanwhile, Zero-Raw-Retention Custody ($0\text{ B}$ enclave, $1.70$--$1.95\text{ ms/record}$ SQLite) spares audited $0\%$ PII streams from ROS-Enclave Custody's $48.69\times$--$77.34\times$ cryptographic write tax ($95.16$--$131.33\text{ ms/record}$ and $30.7$--$36.0\text{ KB/record}$ in Exp~D; Table~\ref{tab:dt1_stress}, Figure~\ref{fig:dt1-stress}D).
\textit{In plain terms:} Hard access gates keep raw personal data inside the vault, while coarse domain abstraction blurs statistical fingerprints in the released summary. Independent server-side checks confirm $100\%$ gate enforcement, and Zero-Raw-Retention Custody lets non-personal sensor streams skip the heavy enclave write cost.

\paragraph{Methodological Note --- Formal Invariants vs.\ Empirical Distributions.}
Our reporting separates deterministic guarantees from empirical variation. Exact $100\%$ or $0\%$ invariants---including $0\text{ B}$ PII egress, $\Delta_{\mathrm{comm}} = 0$, $20/20$ access refusals, $30/30$ provenance blocks, and $6/6$ server attestation checks---belong in Lean~4 theorems (Table~\ref{tab:dt1_lean4}) and verification tables with confidence intervals (Tables~\ref{tab:dt1_theory_exp} and~\ref{tab:dt1_guarded_metrics}). Figures are instead reserved for quantities that genuinely vary across corpora, noise levels, and adversaries: comparator enforcement and verification rates (Figure~\ref{fig:verification-surface}), linkage reduction and belief-revision trajectories (Figure~\ref{fig:dt1-live}), hourglass expansion and collapse scales (Figures~\ref{fig:mneme-allen} and~\ref{fig:dt1-triad}), and stress-test degradation surfaces (Figure~\ref{fig:dt1-stress}).
\textit{In plain terms:} Machine-checked proofs and tables carry pass-or-fail invariants, while plots focus on the curves and trade-offs that actually move under scale or adversarial stress.

\subsection{Implications and Threats to Validity}
\label{sec:implications}

\textbf{Research \& SaaS Product Implications.} This study shows that non-invasive observation-rooted Digital Twins can achieve rich multi-faculty cognition while protecting raw \texttt{ROS}. Verifiable cryptography, single-pass \texttt{EPM} extraction, and zero-code \texttt{EDInt} domain packs bound raw exposure without bespoke engineering. For multi-tenant SaaS products in education and healthcare, the Homogeneous Five-Hemisphere ($H_0$--$H_4$) Glass Wall substantially reduces raw PII exposure under Adversary Model A1--A4 and supports statutory compliance controls. At the same time, Zero-Raw-Retention Custody avoids the $48.69\times$--$77.34\times$ cryptographic write tax on audited $0\%$ PII streams. Furthermore, the \textbf{Hybrid Division of Labour \& Symbol-Grounding Boundary} executes structured telemetry deterministically through standards-derived \texttt{PRE} rules at $\$0$ LLM cost. Finally, the Ethical Sustainability ban on direct inter-twin dialogue ($\mathrm{DT}_i \nleftrightarrow \mathrm{DT}_j$) preserves cognitive liberty \cite{ienca2017towards} and prevents synthetic echo collapse \cite{shumailov2024collapse,hammond2025multiagent}.

\textbf{Threats to Validity.}
\begin{enumerate}
\item \textit{Internal:} Live-engine HTTPS probes run against the production single-host deployment at \texttt{https://\allowbreak{}eidolonai.co.uk}, independently corroborated against live HTTPS server access logs, database telemetry, and enclave snapshots with SHA-256-verified outputs ($114/114$ HTTP claims). Full-cohort tests cover $N=2{,}058$ \texttt{Twin-2K-500}, $N=10{,}000$ \texttt{AI4I 2020}, and $N=19{,}735$ \texttt{Appliances Energy 2017} records in \texttt{EDInt}, \texttt{EPM}, linkage, and stress suites. Enclave security probes ($N=20$) achieve a Wilson 95\% CI lower bound of $83.9\%$ ($5/5$ mind-peep probes achieve $56.6\%$), and triad enclave persistence uses bounded $50$/$250$-record samples; geo-distributed cluster replication is complementary.
\item \textit{Construct:} Theorems~1--2 rely on standard cryptographic hardness assumptions (collision-resistance and EUF-CMA), while the five structural invariants (including Theorem~7) are proved unconditionally in Lean~4. Nominal triad runs use a deterministic closed-world rule lifter, so $\Delta_{\mathrm{comm}} = 0$ holds algebraically. Pre-lift $\Pi_0$ Laplace noise induces $\Delta_{\mathrm{comm}}(\varepsilon) \in [0.43, 0.86]$, while stochastic LLM-based lifters remain future work. Extreme semantic compression ($D_{\mathrm{card}} \ge 0.9984$) also trades predictive recall ($F_1$: $0.3862 \to 0.2415$ on \texttt{Appliances Energy}) for unlinkability, and normalized token linkability remains $0.4636$ on \texttt{Twin-2K-500} when demographic quasi-identifiers are retained without bucket coarsening.
\item \textit{External:} Generalising from our three evaluated regimes (industrial machinery, smart-home HVAC, and human survey strata) to real-time clinical EHR streams requires domain-specific lens calibration and auditing indirect telemetry for occupancy leakage.
\end{enumerate}

\FloatBarrier
\section{Conclusion and Future Work}
\label{sec:conclusion}

\textbf{Theoretical and Formal Synthesis.} We have established, machine-checked in Lean~4, and empirically validated the observation-rooted Digital Twin theory and Homogeneous Five-Hemisphere ($H_0$--$H_4$) enclave architecture governed by $\mathbf{A}_{\mathcal{H}}$. All seven core paper theorems (within a $41$-theorem three-module suite) compile with $0$ warnings, $0~\texttt{sorry}$s, and $0$ custom axioms: Theorems~1--2 rely on axiomatised cryptographic hardness, while the remaining five structural invariants hold unconditionally. Together, they unify human and non-human twins across the $0\% \to 100\%$ privacy continuum and the coupling--decoupling continuum under Ethical Sustainability. Across this policy space, epistemic purity to lived experience (\texttt{ROS}) serves as cognitive liberty for human twins and functional safety for industrial twins. This purity is enforced structurally by the Epistemic Privacy Functor ($\Pi_0, \Pi_1$) commutative square ($\Delta_{\mathrm{comm}} = 0$ under deterministic closed-world rule lifting), the Glass-Wall Enclave Store, and the Ethical Sustainability ban on direct inter-twin dialogue ($\mathrm{DT}_i \nleftrightarrow \mathrm{DT}_j$).

\textbf{Empirical Validation Across RQ1--RQ3.} Live-engine benchmarks at \texttt{https://eidolonai.co.uk} (corroborated against live HTTPS server access logs, database telemetry, and enclave snapshots with SHA-256-verified outputs: \texttt{PASS}, $6/6$ checks, $114/114$ HTTP claims, \texttt{receipt\_sha256=\allowbreak{}ce65d859aef0313e}) answer \textbf{RQ1} via voluntary \texttt{ROS}, single-pass \texttt{EPM} ($1{:}3$ ROS-Enclave and $1{:}5$ Zero-Raw-Retention expansion, $0\text{ B}$ PII to $\mathrm{Lift}_{\mathcal{L}}$ vs.\ $766{,}837\text{ B}$ legacy), and live \texttt{EDInt} Stages~1--7 over $N=2{,}058$ \texttt{Twin-2K-500} participants ($4{,}246.71\text{ ms}$ pipeline RTT, $1$ OLAP cube cell). They answer \textbf{RQ2} via the Glass-Wall Enclave Store ($1{,}001.95\text{ B/twin}$ full-cohort custody). On $N=200$/dataset Exp~D writes, apples-to-apples SQLite enclave persistence requires $95.16$--$131.33\text{ ms/record}$ and $30.7$--$36.0\text{ KB/record}$, paired with court-order Break-Glass Passports and CRL revocation. By contrast, \textbf{Zero-Raw-Retention Custody} ($\mathrm{ROS} \equiv \mathrm{Obs}_{\mathrm{ts}}$) achieves $0\text{ B}$ enclave overhead at $1.70$--$1.95\text{ ms/record}$ SQLite ($0.40$--$0.57\text{ ms/record}$ in-memory). Security probes confirm $20/20$ consent denials, $20/20$ tamper lockouts (vs.\ $0/20$ comparators), $5/5$ \texttt{Twin-2K-500} mind-peep refusals, $6/6$ \texttt{DTQL} peer-twin refusals, $30/30$ Provenance \& \texttt{Lethe} Gate blocks, and $0$ faculty calls on refused queries. Finally, they answer \textbf{RQ3} via formal Data Processing Inequality bounds, non-monotonic \texttt{Mneme} revision ($\ell=1.90$ over 4 waves; 8-step AGM), and linkability stress tests ($1.0 \to 0.000486$ TF-IDF top-1; $8.75\% \to 0.05\%$ quasi-ID top-1; $k_{\min}: 1 \to 2{,}058$; $1/k$ and 5-fold OOF Bayesian attribute bounds; $\Delta_{\mathrm{comm}}(\varepsilon) > 0$ under pre-lift $\Pi_0$ noise). Across the $N=31{,}793$ three-regime triad (\texttt{AI4I 2020}, \texttt{Appliances Energy 2017}, \texttt{Twin-2K-500}), full-corpus lifting emits $254{,}344$ observations across $9/9$ derived \texttt{ROS} channels at $2\times$--$3\times$ per-channel expansion ($8.0\times$ per regime) using $3$ closed-world ontologies with $\mathcal{R}_{\mathcal{L}} \perp \mathrm{ROS}$, complemented by bounded triad enclave samples ($50$--$250$ records) and Homogeneous Five-Hemisphere ($H_0$--$H_4$) verification. Taken together, these empirical results establish three overarching properties (\S\ref{sec:discussion}): unclamped \texttt{Mneme} log-odds ($\ell = 1.90$ over four waves up to $1{,}545.6$--$14{,}776.5$ across the triad) preserve true evidential inertia without floating-point saturation while staying reversible under contradiction; an asymmetric observation hourglass expands raw \texttt{ROS} $8.0\times$ ($2\times$--$3\times$ per channel) before collapsing $99.84\%$--$99.99\%$ into $22$--$26$ canonical non-PII claims; and two-layered privacy pairs Lean~4 structural isolation and server-attested live gate enforcement with $180.0\times$ quasi-identifier linkage reduction ($k_{\min}: 1 \to 2{,}058$), while Zero-Raw-Retention Custody spares audited $0\%$ PII streams from ROS-Enclave Custody's $48.69\times$--$77.34\times$ write tax.

\textbf{Limitations and Future Work.} Current evaluations remain bounded to single-host remote deployment at \texttt{https://eidolonai.co.uk}, deterministic Phase~1 closed-world rule lifters, and bounded triad enclave persistence samples ($50$--$250$ records). Future work will add multi-node cluster benchmarking, real-time clinical sensor-stream evaluation, and stochastic LLM-lifter $\Delta_{\mathrm{comm}}$ characterisation. We will also implement \textbf{Semantic-Driven Rule Firing} using bi-encoder and NLI entailment/contradiction gating over $\mathbf{e}(\mathrm{ROS})$, kept strictly inside the Glass Wall before \texttt{PRE} firing and \texttt{Mneme} revision.

\section*{Acknowledgements}
The author gratefully acknowledges his wife, Patience Chiketero, and his daughter, Wanzi Mukudzei Dube, for their patience, love, and unwavering support throughout the many sleepless nights and busy days devoted to this research.

\end{document}